\documentclass[11pt,letterpaper]{article}
\usepackage[margin=1in]{geometry}
\usepackage[T1]{fontenc}
\usepackage{times}
\usepackage{amsmath,amssymb,amsthm}
\usepackage{graphicx,xcolor,placeins,etoolbox}
\newcommand{\signedgap}{{d_{\mathrm{sgn}}}}
\newcommand{\foldscalar}{\operatorname{fold}_{M_{\mathcal C}}}
\usepackage[round,authoryear]{natbib}
\usepackage{booktabs,microtype,xurl,longtable,array,float}
\usepackage[ruled]{algorithm2e}
\usepackage[font=small,skip=6pt,justification=raggedright,singlelinecheck=true]{caption}
\makeatletter
\let\svi@main@addtocurcol\@addtocurcol
\makeatother
\usepackage{flafter}
\makeatletter
\let\svi@supp@addtocurcol\@addtocurcol
\let\@addtocurcol\svi@main@addtocurcol
\makeatother
\usepackage{hyperref}
\hypersetup{
  colorlinks=true,linkcolor=blue,citecolor=blue,urlcolor=blue,
  pdftitle={Interpretable Models for Reinforcement Learning in Constrained Control},
  pdfauthor={Ning Ning},
  pdfsubject={Interpretable dynamics and model-based reinforcement learning}
}
\bibpunct{(}{)}{;}{a}{,}{,}
\newtheorem{theorem}{Theorem}
\newtheorem{lemma}[theorem]{Lemma}
\newtheorem{proposition}[theorem]{Proposition}
\newenvironment{keywords}
  {\par\smallskip\noindent\small\textbf{Keywords:}\enspace\ignorespaces}
  {\par\smallskip}
\makeatletter
\pretocmd{\NAT@citex}{\begingroup\color{blue}}{}{}
\apptocmd{\NAT@citex}{\endgroup}{}{}
\makeatother
\makeatletter
\renewcommand*{\l@section}[2]{%
  \ifnum\c@tocdepth>\z@
    \addpenalty\@secpenalty\addvspace{0.4em}%
    \begingroup\bfseries
      \@dottedtocline{1}{0em}{3em}{#1}{#2}%
    \endgroup
  \fi}
\renewcommand*{\l@subsection}{\@dottedtocline{2}{3em}{3.5em}}
\makeatother
\newcommand{\R}{\mathbb R}
\newcommand{\E}{\mathbb E}

\newcommand{\prox}{\operatorname{prox}}
\newtheorem*{dpprestate}{Theorem~\ref{thm:fixed-clock-dpp}
(Fixed-clock DPP and optimal Markov policy, restated)}
\newtheorem*{policyboundrestate}{Theorem~\ref{thm:policy-error}
(Conditional transition-to-policy bound, restated)}

\title{Interpretable Models for Reinforcement Learning\\in Constrained Control}
\author{Ning Ning\\[0.5em]
  \normalsize Department of Statistics\\
  \normalsize Texas A\&M University\\
  \normalsize\href{mailto:patning@tamu.edu}{\texttt{patning@tamu.edu}}}
\date{}
\begin{document}

\maketitle
\begin{abstract}
Model-based reinforcement learning for constrained control requires interpretable models of how actions and physical mechanisms determine state evolution. We study model-based reinforcement learning for systems with known convex state constraints, nonsmooth dissipative interactions, and actions held between observations. We make structural interpretability a primary modeling requirement: the dynamics distinguish applied forcing, stochastic disturbances, interior resistance, and boundary reactions. We introduce differential-form stochastic variational inequalities (SVIs) with nonsmooth interior interactions and convex state constraints as an interpretable dynamics framework for model-based reinforcement learning. A feedback policy selects the actions. We develop joint proximal SVI (Joint) and splitting SVI (Split) planners that turn this structure into held-action transition models and accumulated costs for feedback policy construction at prescribed observation times. A fixed-clock dynamic programming principle establishes policy construction in arbitrary finite dimension, and a conditional error bound relates model approximation to policy loss. A remapping identity identifies artificial covariance introduced by interpolation. Numerical experiments assess the computational usefulness of this interpretable model: in a strong-noise benchmark, Joint and Split construct policies 3.82 and 3.28 times faster than finite-volume dynamic programming while meeting a $\pm1\%$ mean-cost equivalence criterion at two rollout resolutions. Simulated control using an electromechanical positioning model calibrated from real data gives 2.38--2.97-fold speedups. The contribution is a physically interpretable transition model with practical planning methods. 
\end{abstract}

\section{Introduction}
\label{sec:introduction}
\subsection{Background and motivation}
Model-based reinforcement learning (RL) constructs policies by planning
with supplied or learned state dynamics \citep{suttonbarto2018,moerland2023}.
For constrained control, those models should explicitly represent how
actions, disturbances, dissipative interactions, and boundaries determine
state evolution. Their interpretability rests on meaningful states,
interaction laws, and admissible configurations. The controller is the
feedback policy constructed from this model: it selects actions from the
observed state.

This motivation extends beyond mechanical control. In mobile health,
\citet{tewarimurphy2017} emphasize communicating learned intervention policies
to behavioral scientists so that they can interpret them in relation to
behavioral theories. \citet{trella2022} develop guidelines for domain-informed
RL algorithm design and simulation-based assessment in digital
interventions. Our focus is the dynamics used for planning. Related motivations include
explicit equation discovery \citep{brunton2016}, data-efficient model-based robot learning \citep{kober2013,deisenroth2011}, and constraint handling
\citep{brunke2022}.

\begin{figure}[tbp]\centering
\includegraphics[width=\linewidth]{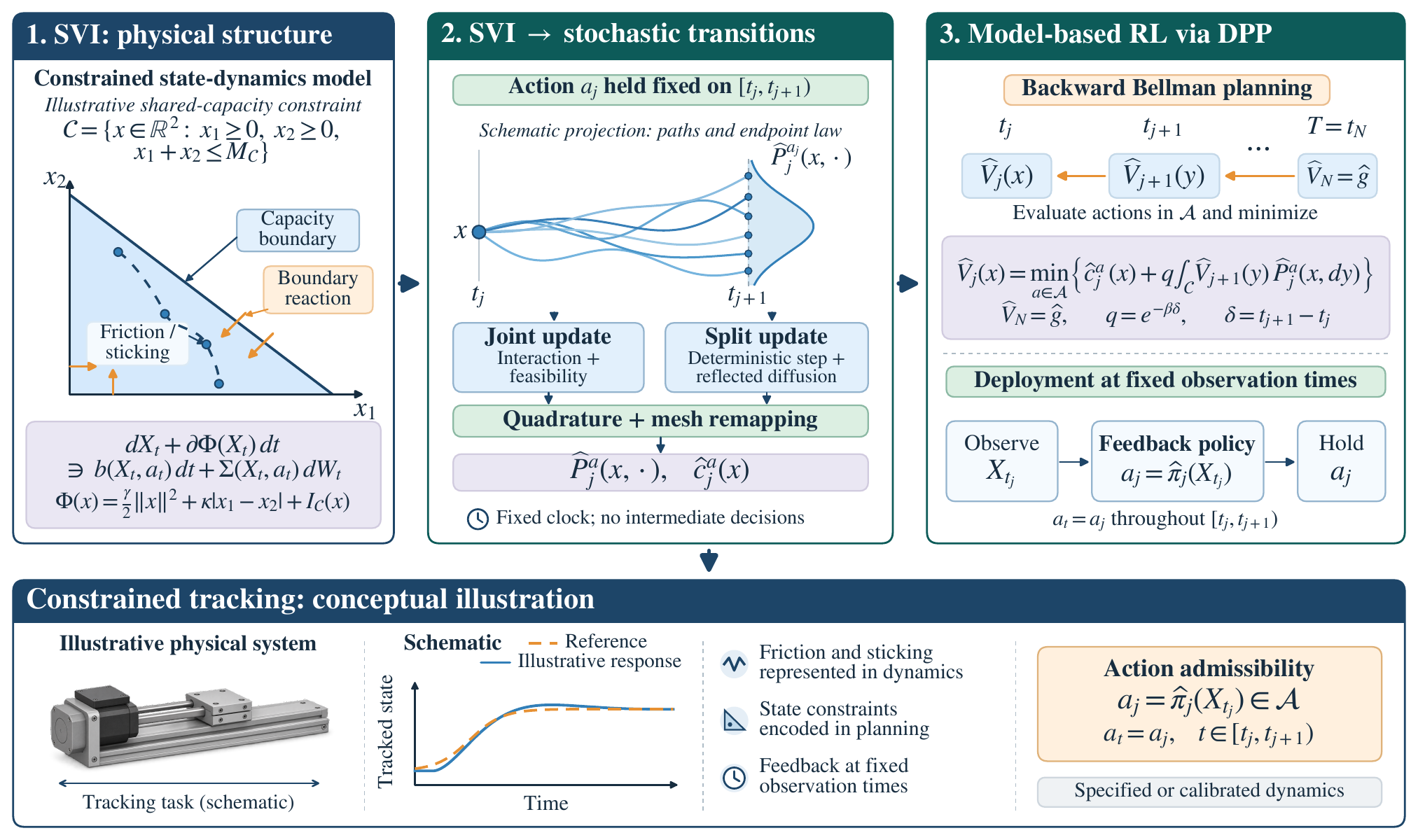}
\caption{From specified physical interactions and constraints to held-action
planning and policy assessment, illustrated with the coupled benchmark.}
\label{fig:overview}
\end{figure}

We study finite-horizon tracking when commands are held between observations,
state constraints are convex, and dissipative interactions may be nonsmooth.
Friction can balance an applied force without motion, and a shared capacity
can become active during a held action. Real data from the Electro-Mechanical
Positioning System (EMPS) of \citet*{emps} motivate interpretable damping
and friction; the coupled benchmark illustrates shared state capacity.
Implicit contact models also address impact and stiction in learned dynamics
\citep{pfrommer2021}. The question is
\emph{how to construct policies while keeping the assumed interaction laws
and feasibility mechanisms explicit in the planning model}.
Figure~\ref{fig:overview} summarizes how these physical assumptions become
held-action transitions and a feedback policy. The construction keeps the
interaction laws and constraints explicit while preserving the prescribed
observation clock.

\subsection{Interpretable dynamics and policy construction}
Stochastic differential equations (SDEs) describe controlled drift and random
disturbances \citep{kushner2001} and support continuous-time RL
\citep{jiazhou2023}. Stochastic variational inequalities (SVIs) in differential
form generalize SDEs by adding a possibly set-valued convex subdifferential
\citep{cepa1995,ningwu2021,ningwu2023}. The decomposition
\eqref{eq:general-potential} separates a finite interaction potential from
hard convex feasibility. Its regulator form \eqref{eq:regulator} assigns
separate roles to applied forcing, noise, dissipative resistance, and boundary
reaction. We call this \emph{structural interpretability}: the physical
assumptions behind predicted state evolution remain explicit in the model.
This interpretation depends on physically meaningful coordinates and
appropriate constitutive assumptions.

We introduce differential-form SVIs with nonsmooth interior interactions
and convex state constraints as an interpretable dynamics framework for
model-based RL. We develop joint proximal SVI (Joint) and splitting SVI
(Split) planners that turn this structure into held-action transition
models and accumulated costs for feedback policy construction at
prescribed observation times.
 Joint treats the interaction
law and feasibility in one proximal minimization. Split separates deterministic
evolution from reflected diffusion. Both approximate held-action transitions
and accumulated costs for Bellman policy construction, using established
resolvents and SVI discretizations
\citep{bauschke2017,asiminoaei1997,bernardin2003}. Isotonic-projection ideas
\citep{best1990} yield explicit updates for the benchmark geometry.
This model interpretation complements the policy interpretability emphasized
by \citet{tewarimurphy2017}.

Related RL work uses variational-inequality optimization for policy evaluation
\citep{kotsalislanli2022} and reflected diffusions as controlled state dynamics
\citep{bohuangyu2025}.
Our SVI formulation governs the physical state equation,
combining nonsmooth interior forces with convex boundary constraints
in the model used for policy planning.
\citet{zalinescu2012} establishes a dynamic programming
principle (DPP) using stopping times for multidimensional controlled stochastic
inclusions. Our Bellman recursion \eqref{eq:rl-planning}--\eqref{eq:policy-construction}
constructs policies with a prescribed observation clock. Internal numerical
refinement leaves that clock fixed \citep{tallec2019}.

Model interpretation and computational evaluation have different roles.
The fitted finite-volume dynamic programming (FV-DP) comparator shares the
physical model and its interpretation. The numerical question is
\emph{whether Joint and Split reduce planning cost at comparable policy quality}.
Controlled-chain approximation \citep{kushner2001}, Wasserstein model-error
analysis \citep{asadi2018}, and approximate-planning bounds
\citep{subramanian2022} connect numerical fidelity to decision quality.

\subsection{Contributions and principal findings}
First, SVI modeling keeps friction, coupled interactions, and hard state
constraints explicit in the dynamics. It represents why motion can stick
or encounter a boundary without requiring smooth interaction laws.
This gives the planner an interpretable model whose physical assumptions
can be inspected (Section~\ref{sec:model}).

Second, we connect this model to policy construction and decision quality.
Theorem~\ref{thm:fixed-clock-dpp} shows that optimal decisions for this model
can use the current state and decision time while actions remain fixed
between observations.
Theorem~\ref{thm:policy-error} conditionally bounds a policy's
additional expected cost in terms of errors in transitions, costs, and
action selection.  A state-growth weight allows these errors to grow on
unbounded domains, accommodating quadratic tracking costs.
 Proposition~\ref{prop:general-value}
shows that small state changes produce controlled changes in the optimal
remaining cost under its stated assumptions. These results connect model
accuracy to control performance.

Third, we provide practical planning methods and identify a numerical pitfall.
For the triangular benchmark, explicit local updates make feasibility
and boundary behavior inexpensive to compute
(Propositions~\ref{prop:joint-resolvent} and~\ref{prop:heat-fold}).
However, interpolation can add artificial noise
(Lemma~\ref{lem:remapping-covariance}), and reducing the time step alone
can amplify it in the scalar example \eqref{eq:remapping-small-step}.
This motivates checking spatial and temporal resolution together.

Finally, the numerical results show when planning with this model can be
computationally attractive. Joint and Split are $3.821$ and $3.276$ times
faster than the fitted FV-DP comparator in the strong-noise case, with
$\pm1\%$ mean-cost equivalence at two rollout resolutions
(Figures~\ref{fig:performance-suite} and~\ref{fig:performance-refinement}).
In the archived shared-capacity benchmark with strong frictional coupling
and a switching target, Joint and Split construct policies $38.13\times$
and $32.49\times$ faster than the aligned FV-DP comparator, respectively.
These ratios use 1,225-state SVI planners and a 4,225-state FV-DP comparator,
with timings from separate historical batches (Table~\ref{tab:adv-control}).
The EMPS study evaluates simulated control
using a model calibrated from real data (Section~\ref{sec:emps}).

\section{Policy construction for sampled-feedback tracking}
\label{sec:rl-task}
The SVI specifies state evolution under a supplied action. A planner
approximates the held-action transitions and costs, then constructs a
feedback policy by solving the finite-horizon Bellman problem. The deployed
policy is the controller: it selects an action at each observation time.
This section specifies its objective and construction rule.

\subsection{The policy and its objective}
Let $\mathcal C\subseteq\R^d$ be the feasible state set and
$\mathcal A$ a nonempty finite action set. Observations occur at $t_j=j\delta$,
where $\delta>0$ and $T=N\delta$ for a positive integer $N$.
Write $X_t$ for the fully observed state. A policy is a sequence
$\pi=(\pi_0,\ldots,\pi_{N-1})$ of measurable maps
$\pi_j:\mathcal C\to\mathcal A$. Its command is held between observations:
\begin{equation}
 a_t=\pi_j(X_{t_j}),\qquad t\in[t_j,t_{j+1}).
 \label{eq:held-action-policy}
\end{equation}
Let $\Pi$ denote this policy class. The state and decision index contain
the information needed to describe the next transition and the supplied
reference trajectory.
Let $P_{\star,j}^a(x,B)$ be the real environment's probability of reaching
a Borel set $B\subseteq\mathcal C$ at $t_{j+1}$ from $x$ with action $a$
held throughout the interval. 
Let $c_{\star,j}^a(x)$ be the expected cost
of that interval, discounted from $t_j$, and $g(x)$ the terminal cost.
The star distinguishes the environment from the planning model.

For discount rate $\beta\geq0$, set $q=e^{-\beta\delta}$. The episode cost
of a policy started at $x$ is
\begin{equation}
 J_\star^\pi(x)=\E_x^\pi\!\left[
 \sum_{j=0}^{N-1}q^j c_{\star,j}^{\pi_j(X_{t_j})}(X_{t_j})
 +q^N g(X_T)\right],
 \label{eq:rl-episode-cost}
\end{equation}
where $\E_x^\pi$ denotes expectation under that environment and policy.
For a prescribed bounded reference $r:[0,T]\to\R^d$, let
$L,G:\R^d\times\R^d\to[0,\infty)$ be measurable running and terminal
tracking losses, and let $c_{\mathrm{act}}:\mathcal A\to[0,\infty)$
measure control effort. With weights $\lambda,\eta\geq0$, define
$\ell(t,x,a)=L(x,r(t))+\lambda c_{\mathrm{act}}(a)$ and
$g(x)=\eta G(x,r(T))$. The tracking objective is
\begin{equation}
 \inf_{\pi\in\Pi}\E_x^\pi\!\left[
 \int_0^T e^{-\beta t}
 \bigl(L(X_t,r(t))+\lambda c_{\mathrm{act}}(a_t)\bigr)\,dt
 +e^{-\beta T}\eta G(X_T,r(T))\right].
 \label{eq:rl-tracking-objective}
\end{equation}
Here $c_{\star,j}^a$ is the expected discounted running integral over one
interval. Section~\ref{sec:model} gives sufficient integrability conditions
on $\ell$ and $g$. Costs are minimized throughout.

\subsection{Backward construction of the feedback policy}
Let $\theta$ denote the dynamics parameters and $\widehat\theta$ a supplied
or offline-fitted parameter vector. Its exact held-action transition and
interval cost are $P_{\widehat\theta,j}^a$ and $c_{\widehat\theta,j}^a$.
The planner constructs numerical approximations
$\widehat P_j^a,\widehat c_j^a$ and a terminal approximation $\widehat g$.
For a function $f$, define kernel action by
$\widehat P_j^a f(x)=\int f(y)\widehat P_j^a(x,dy)$.
Starting from $\widehat V_N=\widehat g$, work backward through
$j=N-1,\ldots,0$:
\begin{equation}
 \widehat{\mathcal Q}_j(x,a)=\widehat c_j^a(x)
       +q\widehat P_j^a\widehat V_{j+1}(x)
 \quad\text{and}\quad
 \widehat V_j(x)=\min_{a\in\mathcal A}\widehat{\mathcal Q}_j(x,a).
 \label{eq:rl-planning}
\end{equation}
The action value $\widehat{\mathcal Q}_j(x,a)$ is the cost of taking $a$
now and continuing optimally in the numerical model. The value
$\widehat V_j(x)$ also optimizes the current action. Fix an ordering
$\prec$ of $\mathcal A$, and let $\min_\prec$ select the first element
of a nonempty set in that ordering. The policy itself is constructed by
\begin{equation}
\displaystyle
 \widehat\pi_j(x)=\min_{\prec}\arg\min_{a\in\mathcal A}
 \left\{\widehat c_j^a(x)+q\widehat P_j^a\widehat V_{j+1}(x)\right\}.
 \label{eq:policy-construction}
\end{equation}
These are the Bellman backup and policy-selection operations of the
model-based RL planner: \eqref{eq:rl-planning} evaluates each action
through its interval cost and continuation value, and
\eqref{eq:policy-construction} selects a minimizing action. The implemented
command is $a_t=\widehat\pi_j(X_{t_j})$ on $[t_j,t_{j+1})$.

Let $\widehat J^\pi(x)$ be the episode cost \eqref{eq:rl-episode-cost}
computed under $(\widehat P,\widehat c,\widehat g)$, and let
$\widehat V_j^\pi(x)$ be that policy's expected remaining cost,
discounted from $t_j$. Backward minimization gives
\begin{equation}
 \widehat J^\pi(x)=\widehat V_0^\pi(x)
 \quad\text{and}\quad
 \widehat J^{\widehat\pi}(x)=\inf_{\pi\in\Pi}\widehat J^\pi(x)
                         =\widehat V_0(x).
 \label{eq:qvj-relations}
\end{equation}
This identifies the roles of the three quantities: $J^\pi$ evaluates an
entire policy, $V_j$ is the optimal remaining cost, and $\mathcal Q_j$
is the action-by-action quantity minimized to construct that policy.
The Bellman minimizer
\eqref{eq:policy-construction} supplies $\widehat\pi$.
The identity in \eqref{eq:qvj-relations} applies to exact greedy selection
in the numerical model. Theorem~\ref{thm:policy-error}
accounts for a nonzero greedy residual when deployment approximates this
minimization.

The construction returns $\widehat\pi$, together with its numerical
$\widehat{\mathcal Q}$ and $\widehat V$. These hats distinguish planning
approximations from the exact supplied-model quantities used below.
Policy quality is assessed separately from the numerical planning prediction
by evaluating the frozen policy with a specified reference evaluator
(Section~\ref{sec:protocol}). Algorithm~\ref{alg:policy-planning}
summarizes policy construction and assessment.

\begin{algorithm}[t!]
\SetAlgoCaptionSeparator{:\ }

\caption{Policy construction through planning}
\label{alg:policy-planning}
\smallskip
\textbf{Inputs.} Supplied or calibrated dynamics; $\mathcal C,\mathcal A$;
tracking costs and reference from \eqref{eq:rl-tracking-objective};
$N,\delta,\beta$; numerical resolution; and, for assessment, an evaluator
and initial-state distribution.
\par\smallskip
\textbf{Goal.} Construct $\widehat\pi$ attaining the numerical-model
minimum in \eqref{eq:qvj-relations}.
\begin{enumerate}
\setlength{\itemsep}{2pt}\setlength{\parskip}{0pt}
\item \textbf{Build transitions and costs.} Construct
$\widehat P_j^a,\widehat c_j^a,\widehat g$ for the held-action intervals.
For SVI dynamics, assemble the Joint or Split transitions and costs as
specified in Section~\ref{sec:main-method}.
\item \textbf{Construct the policy backward.} Initialize
$\widehat V_N=\widehat g$. For $j=N-1,\ldots,0$, compute
$\widehat{\mathcal Q}_j,\widehat V_j$ by \eqref{eq:rl-planning} and
select $\widehat\pi_j$ by \eqref{eq:policy-construction}.
\item \textbf{Deploy.} Observe $X_{t_j}$, apply
$\widehat\pi_j(X_{t_j})$, and hold it until $t_{j+1}$.
\item \textbf{Assess separately.} Freeze the policy and evaluate its
expected episode cost using the supplied evaluator and initial-state distribution.
\end{enumerate}
\textbf{Outputs.} The policy $\widehat\pi$ and numerical values
$(\widehat{\mathcal Q},\widehat V)$; after assessment, the evaluated
expected episode cost.
\par\smallskip
\end{algorithm}

\section{Controlled stochastic variational inequalities on general convex domains}
\label{sec:model}
We formulate the dynamics in arbitrary finite dimension $d$. The policy
construction of Section~\ref{sec:rl-task} applies to this general model.
Unhatted $P_j^a,c_j^a,V_j$ denote exact quantities in the supplied model,
whose parameters remain fixed during planning.

\subsection{State constraints and the convex potential}
Let $\mathcal C\subseteq\R^d$ be a nonempty closed convex set with
nonempty interior. It may be unbounded, and its constraints may couple
all coordinates. Write $\langle x,y\rangle=x^\top y$ and
$\|x\|_2=\sqrt{\langle x,x\rangle}$; an unadorned norm is Euclidean.
Let $\psi:\R^d\to\R$ be finite and convex, with
$\psi(x)-\gamma\|x\|_2^2/2$ convex for some $\gamma\geq0$.
Define the $0$--$\infty$ indicator $I_{\mathcal C}$ to be zero on
$\mathcal C$ and $+\infty$ elsewhere,
and set
\begin{equation}
 \Phi(x)=\psi(x)+I_{\mathcal C}(x),\qquad x\in\R^d.
 \label{eq:general-potential}
\end{equation}
The finite potential $\psi$ models dissipative interactions, while the
$0$--$\infty$ indicator $I_{\mathcal C}$ imposes hard state constraints. Neither $\psi$ nor the boundary must be
smooth. For $x\in\mathcal C$, define the convex subdifferential
$\partial\Phi(x)$ and the outward normal cone $N_{\mathcal C}(x)$ by
\[
\begin{aligned}
 \partial\Phi(x)&=\Bigl\{v\in\R^d:\Phi(y)\geq\Phi(x)+\langle v,y-x\rangle
                  \text{ for every }y\in\R^d\Bigr\},\\
 N_{\mathcal C}(x)&=\Bigl\{n\in\R^d:\langle n,y-x\rangle\leq0
                  \text{ for every }y\in\mathcal C\Bigr\}.
\end{aligned}
\]
Since $\psi$ is finite and continuous, the convex sum rule gives
$\partial\Phi=\partial\psi+N_{\mathcal C}$. No separability is assumed.

\subsection{Controlled state equation and assumptions}
Let $\mathcal A\subset\R^{d_a}$ be a nonempty finite action set, where $d_a$ is
the control dimension. The drift $b:\R^d\times\mathcal A\to\R^d$ and
diffusion $\Sigma:\R^d\times\mathcal A\to\R^{d\times d_W}$ are globally
Lipschitz in the state, uniformly over actions:
\[
 \|b(x,a)-b(y,a)\|_2\leq L_b\|x-y\|_2
 \quad\text{and}\quad
 \|\Sigma(x,a)-\Sigma(y,a)\|_{\mathrm F}\leq L_\Sigma\|x-y\|_2.
\]
Here $L_b,L_\Sigma\geq0$, $d_W$ is the noise dimension, and
$\|\cdot\|_{\mathrm F}$ is the Frobenius matrix norm. Finiteness of
$\mathcal A$ gives uniform linear growth. On a filtered probability
space satisfying the usual conditions, let $W$ be a standard
$d_W$-dimensional Brownian motion. The initial state is
$\mathcal F_0$-measurable, supported on $\mathcal C$, with
$\E\|X_0\|_2^2<\infty$. Actions are selected at the decision times and
held as in \eqref{eq:held-action-policy}.

An SVI extends an SDE with reflection by allowing the dissipative force to be set-valued. The controlled state equation is
\begin{equation}
	dX_t+\partial\Phi(X_t)\,dt
	\ni b(X_t,a_t)\,dt+\Sigma(X_t,a_t)\,dW_t.
	\label{eq:adv-svi}
\end{equation}
Here ``controlled'' means that the dynamics depend on the action $a_t$,
selected by the policy in \eqref{eq:held-action-policy}. To interpret the
inclusion, use $\partial\Phi=\partial\psi+N_{\mathcal C}$ to separate two forces.
The interior contribution has a selection $U_s\in\partial\psi(X_s)$
and accumulates as $\int_0^t U_s\,ds$. The boundary contribution enforces
$X_t\in\mathcal C$. 
If $\mathcal C=\R^d$ and $\psi$ is differentiable, then
$\partial\Phi(x)=\{\nabla\psi(x)\}$ and the drift is simply
$b(x,a)-\nabla\psi(x)$. At a nonsmooth point, the subdifferential can
contain several vectors: for example, $\partial|\cdot|(0)=[-1,1]$.
The dynamics must select an admissible force from this set. This is the reason for the
inclusion symbol $\ni$ in the differential-form SVI above.

The boundary contribution associated with $N_{\mathcal C}$ can be described
by a finite-variation regulator $K$. With our outward-normal convention,
$K_t$ accumulates the normal constraint term, and $-dK_t$ is the inward
correction that keeps $X_t$ in $\mathcal C$. This correction can accumulate
at boundary-contact times of zero Lebesgue measure, so $dK_t$ need not
have a density with respect to $dt$.
Moving these forces to the right-hand side and integrating gives the
following equality, with the subgradient condition retained separately:
\begin{equation}
 X_t=X_0+\int_0^t[b(X_s,a_s)-U_s]\,ds
       +\int_0^t\Sigma(X_s,a_s)\,dW_s-K_t
 \quad\text{and}\quad U_s\in\partial\psi(X_s)\quad ds\text{-a.e.}
 \label{eq:regulator}
\end{equation}
The state is continuous, adapted and $\mathcal C$-valued. The selection $U$
is progressively measurable with $\int_0^T\|U_s\|_2ds<\infty$ almost surely.
The process $K$ is adapted and continuous with finite variation and $K_0=0$.
Its total-variation measure $|K|$ is supported on boundary times, with
$dK/d|K|\in N_{\mathcal C}(X)$ for $|K|$-almost every time. Thus $-dK$ is the
inward normal reaction, which need not have a time density.
For the multivalued state equation and its finite-variation formulation,
see \citet{cepa1995,ningwu2023}. Related extensions include
McKean--Vlasov models \citep{ningwuzheng2024,ningwu2026} and
infinite-dimensional models with delay and path dependence
\citep{ningwuxu2026}.

Structural interpretability concerns the correspondence between model terms
and specified physical mechanisms. In \eqref{eq:regulator}, $b$ describes
applied drift, $\Sigma$ describes stochastic forcing, $U\in\partial\psi(X)$
describes dissipative resistance, and $-dK$ describes the reaction enforcing
$\mathcal C$. The sum rule following \eqref{eq:general-potential} keeps
interior interactions distinct from boundary reactions. The resistance $U$
and regulator $K$ describe the modeled state response, while the policy
selects $a_t$. This decomposition makes the assumed sticking and boundary
mechanisms explicit when constructing the policy.

\subsection{Costs and the dynamic programming principle}
Let $\ell:[0,T]\times\mathcal C\times\mathcal A\to\R$ and
$g:\mathcal C\to\R$ be Borel measurable costs satisfying
$|\ell(t,x,a)|\leq k(t)(1+\|x\|_2^2)$ and
$|g(x)|\leq C_g(1+\|x\|_2^2)$, where $k\geq0$ is integrable and
$C_g<\infty$. The moment bounds make expected costs finite.
Global state-Lipschitz assumptions are imposed separately for the
value-regularity estimate.

Let $\Pi_j$ be the class of policies from $t_j$ onward whose actions are
Borel measurable functions of the observation history and are held
between decisions. Write $\E_{t_j,x}^{\pi}$ for expectation under the
supplied SVI model started at $x$ at time $t_j$ and controlled by $\pi$.
Let $V_j^\pi(x)$ be its expected remaining cost, discounted from $t_j$.
The optimal remaining cost is
\begin{equation}
 V_j(x)=\inf_{\pi\in\Pi_j}V_j^\pi(x)
 =\inf_{\pi\in\Pi_j}\E_{t_j,x}^{\pi}\!\left[
 \int_{t_j}^T e^{-\beta(t-t_j)}\ell(t,X_t,a_t)\,dt
 +e^{-\beta(T-t_j)}g(X_T)\right].
 \label{eq:value-definition}
\end{equation}
Set $J^\pi(x)=V_0^\pi(x)$. Let $P_j^a(x,\cdot)$ and $c_j^a(x)$ be
the endpoint law and expected discounted interval cost for action $a$
held from $t_j$ to $t_{j+1}$. For an integrable function $f$, write
$P_j^af(x)=\int_{\mathcal C}f(y)P_j^a(x,dy)$.

\begin{theorem}[Fixed-clock DPP and optimal Markov policy]
\label{thm:fixed-clock-dpp}
Under the assumptions of Section~\ref{sec:model}, the exact supplied-model values
$V_j$ are finite and Borel measurable, and satisfy
\begin{equation}
 V_j(x)=\min_{a\in\mathcal A}\underbrace{\bigl\{c_j^a(x)+qP_j^aV_{j+1}(x)\bigr\}}_{\mathcal Q_j(x,a)}
 \quad\text{and}\quad V_N=g.
 \label{eq:adv-bellman}
\end{equation}
Using the fixed action ordering from Section~\ref{sec:rl-task}, define
\begin{equation}
 \pi_j^*(x)=\min_{\prec}\arg\min_{a\in\mathcal A}\mathcal Q_j(x,a).
 \label{eq:exact-policy-construction}
\end{equation}
Then $\pi^*=(\pi_j^*)_{j=0}^{N-1}$ is a measurable Markov policy and
$V_j^{\pi^*}(x)=V_j(x)$ for every $j$ and $x\in\mathcal C$.
In particular, $J^{\pi^*}(x)=V_0(x)=\inf_{\pi\in\Pi_0}J^\pi(x)$.
\end{theorem}
Starting from $V_N=g$, \eqref{eq:adv-bellman} computes action values
backward in time by adding each held action's interval cost to its
discounted expected continuation value. The selector
\eqref{eq:exact-policy-construction} then chooses a minimizing action at
each observed state. The resulting policy is optimal for the supplied
SVI model within the prescribed observation schedule. For model-based
RL, the construction therefore requires held-action transition kernels
and interval costs, whose numerical approximations enter the Bellman
backups and policy selection in
\eqref{eq:rl-planning}--\eqref{eq:policy-construction}.

\section{Planning with constrained stochastic transitions}
\label{sec:main-method}
Joint and Split are planners that approximate the SVI state dynamics and construct a feedback policy using
Algorithm~\ref{alg:policy-planning}. Their local updates retain the specified
interaction potential and feasible set when assembling transitions and costs. Fix $h=\delta/m$ with integer $m\geq1$.
The action $a$ remains fixed during all $m$ substeps of a decision interval.

\subsection{Joint proximal stochastic variational inequality planner}
Define the proximal map $\prox_{h\Phi}:\R^d\to\mathcal C$ by
\begin{equation}
 \prox_{h\Phi}(z)=\arg\min_{y\in\mathcal C}
 \Big\{\tfrac12\|y-z\|_2^2+h\psi(y)\Big\}.
 \label{eq:general-resolvent-definition}
\end{equation}
The quadratic term makes the objective strongly convex, giving a unique
minimizer for each input $z$. This map is the resolvent of $h\partial\Phi$:
its output $y$ satisfies $z-y\in h\partial\Phi(y)$.
From a current state $x\in\mathcal C$, Joint first forms an explicit
controlled drift-and-noise proposal and then applies one proximal solve:
\begin{equation}
 X^+=\prox_{h\Phi}\bigl(x+h b(x,a)+\sqrt h\,\Sigma(x,a)\xi\bigr)
 \quad\text{and}\quad \xi\sim N(0,\mathbb{I}_{d_W}).
 \label{eq:general-prox}
\end{equation}
Here $\mathbb{I}_k$ is the $k\times k$ identity matrix, and successive
increments are independent. The name \emph{Joint} refers to treating the
nonsmooth force from $\psi$ and the constraint $X^+\in\mathcal C$ together
in this minimization. The proposal may leave $\mathcal C$, but the
proximal output is feasible.

\subsection{Splitting stochastic variational inequality planner}
Split separates controlled dissipative motion from reflected diffusion.
For a duration $s>0$, define the deterministic approximation
$D_s^a(x)=\prox_{s\Phi}(x+s b(x,a))$.
An available exact constrained deterministic flow may replace this map.
Let $\mathsf R_h^a(z,\cdot)$ be the time-$h$ law of the noise-only
reflected process
$dY_t+N_{\mathcal C}(Y_t)dt\ni\Sigma(Y_t,a)dW_t$, started at $z$.
The split update has three stages:
\begin{equation}
 z=D_{h/2}^a(x),\quad
 Y\sim\mathsf R_h^a(z,\cdot)
 \quad\text{and}\quad
 X^+=D_{h/2}^a(Y).
 \label{eq:general-split}
\end{equation}
Two deterministic half-steps surround one reflected-diffusion step of
length $h$. Each stage preserves feasibility. Thus \emph{Split} refers
to the separation of deterministic and stochastic evolution.
Write $\widehat{\mathsf R}_h^a$ for the implemented reflected-diffusion
kernel, equal to $\mathsf R_h^a$ when an exact solver is available and
otherwise approximated with support in $\mathcal C$.

For accuracy, the approximation must also control its discrepancy from
$\mathsf R_h^a$. Feasible support alone is insufficient: the identity
kernel $\delta_z$ stays in $\mathcal C$ but suppresses diffusion.
Section~\ref{sec:consistency-budget} states sufficient local error
conditions for a consistent held-action construction.

Algorithm~\ref{alg:local-svi-update} specifies the two local constructions.

\begin{algorithm}[htbp]
\SetAlgoCaptionSeparator{:\ }
\DontPrintSemicolon

\caption{Local transition for Joint or Split}
\label{alg:local-svi-update}
\smallskip
\KwIn{State $x\in\mathcal C$, held action $a$, step $h$, method,
model $(\Phi,b,\Sigma)$; for Split, $D_{h/2}^a$ and
$\widehat{\mathsf R}_h^a$.}
\KwOut{Feasible next state $X^+$ defining one local transition.}
\eIf{method is Joint}{
 Draw $\xi\sim N(0,\mathbb{I}_{d_W})$\par
 Form $z=x+h b(x,a)+\sqrt h\,\Sigma(x,a)\xi$\par
 Set $X^+=\prox_{h\Phi}(z)$\par
}{
 Set $z=D_{h/2}^a(x)$\par
 Draw $Y\sim\widehat{\mathsf R}_h^a(z,\cdot)$\par
 Set $X^+=D_{h/2}^a(Y)$\par
}
\par\smallskip
\end{algorithm}

\subsection{From local transitions to policy construction}
Positive quadrature or analytic integration, followed by state interpolation,
turns the local laws of Algorithm~\ref{alg:local-svi-update} into a stochastic
substep matrix $H^a$. Section~\ref{sec:general-transition-assembly} gives
the construction. Let $q_h=e^{-\beta h}$, and let $\mathbf r_{j,k}^a$ be
the vector of numerical expected running costs over substep $k$ of
interval $j$, discounted from that substep's start. Composing the $m$
substeps while holding the action fixed gives
\begin{equation}
 \mathbf P^a=(H^a)^m
 \quad\text{and}\quad
 \mathbf c_j^a=\sum_{k=0}^{m-1}q_h^k(H^a)^k\mathbf r_{j,k}^a.
 \label{eq:main-held-action-assembly}
\end{equation}
These arrays supply $\widehat P_j^a$ and $\widehat c_j^a$ to the
Bellman recursion \eqref{eq:rl-planning} and policy rule
\eqref{eq:policy-construction}. Joint and Split therefore share the policy
objective and decision clock, while using different local dynamics
approximations. Explicit benchmark solvers and implementation details
appear in Sections~\ref{sec:method} and~\ref{sec:implementation}.

\section{Policy accuracy and the role of remapping}
\label{sec:main-analysis}
The following theorem connects errors in the planning model to the loss
of its deployed policy. Write $W_1$ for the 1-Wasserstein distance,
$\|f\|_\infty=\sup_{x\in\mathcal C}|f(x)|$ for the supremum norm, and
$\operatorname{Lip}(f)$ for the global Lipschitz constant of $f$ on
$\mathcal C$.

\begin{theorem}[Conditional transition-to-policy bound]
\label{thm:policy-error}\label{prop:conditional-policy}
Compare the exact and numerical models on the same state domain
$\mathcal C\subseteq\R^d$ and deployment action set, in any finite dimension.
Assume all displayed expectations are finite and the kernels have finite
first moments. Let $w:\mathcal C\to[1,\infty)$ be a finite measurable
state-growth weight and define
\[
 \|f\|_w=\sup_{x\in\mathcal C}\frac{|f(x)|}{w(x)}.
\]
Suppose finite constants $M_j\geq1$ satisfy
$P_j^a w(x)\leq M_jw(x)$ for every state and action.
Let $e_g,\varepsilon_{c,j},\varepsilon_{P,j}\geq0$ be finite error bounds
such that, uniformly in states and actions,
\[
\begin{aligned}
 \|g-\widehat g\|_w&\leq e_g,
 \quad\quad |c_j^a(x)-\widehat c_j^a(x)|\leq\varepsilon_{c,j}w(x),\\
 W_1(P_j^a(x,\cdot),\widehat P_j^a(x,\cdot))&\leq\varepsilon_{P,j}w(x)
 \quad\text{and}\quad \operatorname{Lip}(\widehat V_{j+1})\leq\widehat L_{j+1}.
\end{aligned}
\]
Put $b_j=\varepsilon_{c,j}+q\varepsilon_{P,j}\widehat L_{j+1}$ and define
\[
 \Lambda_{j,k}=\prod_{\ell=j}^{k-1}(qM_\ell),\qquad
 \Lambda_{j,j}=1,\qquad j\leq k\leq N.
\]
Then, with
\begin{equation}
 E_j=\Lambda_{j,N}e_g+\sum_{k=j}^{N-1}\Lambda_{j,k}b_k,
 \label{eq:conditional-error}
\end{equation}
we have $\|V_j-\widehat V_j\|_w\leq E_j$.
For a deployed admissible Markov policy $\widehat\pi$, let
$\widehat\pi_j(x)$ be its selected action and let
$V_j^{\widehat\pi}(x)$ be its remaining expected discounted cost in the
exact model. If its numerical greedy residual satisfies
\[
 0\leq\widehat c_j^{\widehat\pi_j(x)}(x)
 +q\widehat P_j^{\widehat\pi_j(x)}\widehat V_{j+1}(x)
 -\widehat V_j(x)\leq\zeta_jw(x)
\]
for finite constants $\zeta_j\geq0$, then
\begin{equation}
 0\leq V_j^{\widehat\pi}(x)-V_j(x)
 \leq\left(2E_j+\sum_{k=j}^{N-1}\Lambda_{j,k}\zeta_k\right)w(x).
 \label{eq:policy-loss}
\end{equation}
For exact greediness, $\zeta_j=0$. The uniform version is recovered by
$w\equiv1$ and $M_j=1$, which give $\Lambda_{j,k}=q^{k-j}$.
\end{theorem}

For EMPS, the common action set in this theorem is the 81-action
deployment grid. Section~\ref{sec:deployment-model} extends the 21-action
planning model to that grid and preserves its nodal Bellman minima.
Equation~\eqref{eq:deployment-residual-bound} bounds the residual of the
deployed policy, including parabolic reconstruction, state interpolation,
and action quantization.

\begin{table}[!b]\centering\small

\setlength{\tabcolsep}{3pt}
\begin{tabular}{>{\raggedright\arraybackslash}p{.22\linewidth}>{\raggedright\arraybackslash}p{.38\linewidth}>{\raggedright\arraybackslash}p{.34\linewidth}}\toprule
Experiment & Frozen comparison & Construction result\\\midrule
Original coupled & FV-DP: $n=65$; Joint/Split: $n=49$ & $38.24/32.85\times$ raw ratios\\
Zero friction & FV-DP: $n=33$; Joint/Split: $n=49$ &  Ratios $0.418/0.420$; FV-DP faster\\
Weak friction & Same sizes, $\kappa=1$ & Ratios $0.519/0.500$; FV-DP faster\\
Strong noise & Same sizes, $\kappa=6$, $\sigma=.5$ & $3.821/3.276\times$ faster\\
Boundary case & $M_{\mathcal{C}}=.9$, $\beta=.2$ & $5.489/4.559\times$ raw ratios\\
EMPS & Same calibrated model and frozen policies & $2.38/2.97\times$ faster\\
\bottomrule
\end{tabular}
\caption{Policy-construction time comparisons. Ratios divide the FV-DP construction
time by the Joint and Split construction times, respectively. For the coupled
meshes, $n$ denotes grid resolution, with $n^2$ FV-DP states and
$n(n+1)/2$ Joint or Split states.}
\label{tab:final-evidence}
\end{table}

Setting $j=0$ gives a bound scaled by $w(x_0)$ for a fixed initial state.
For an initial law $\mu_0$ with finite $\int w\,d\mu_0$, the same bound
is averaged by replacing $w(x_0)$ with that integral. The uniform case
$w\equiv1$ is suitable for compact-domain benchmarks. For unbounded
quadratic-cost models, Section~\ref{sec:emps-weighted-errors} verifies
finite weighted discrepancies for finite-grid approximations using
$w(x)=1+x^4$.
 The proof in
Section~\ref{sec:policy-bound-proof} applies discounted approximate-model
analysis \citep{subramanian2022} to the held-action transitions.
Regularity of the exact value functions is established separately in
Proposition~\ref{prop:general-value}; Section~\ref{sec:rl-model-error}
distinguishes fitted-model error from numerical planning error.

Theorem~\ref{thm:policy-error} is a conditional perturbation result.
Section~\ref{sec:consistency-budget} derives a sufficient convergence
criterion and separates local dynamics, integration, remapping, and
deployment errors.

\section{Numerical policy quality and construction time}
\label{sec:main-numerics}
Table~\ref{tab:final-evidence} summarizes the comparison configurations
and construction-time ratios for the coupled benchmarks and the EMPS study.
The recorded SVI speedups occur in the strongly coupled, boundary and EMPS
cases, while FV-DP builds faster in the zero- and weak-friction cases.
We assess policy quality, numerical fidelity, and construction time within
the specified physical models.
Joint, Split, and the fitted FV-DP comparator share dynamics and constraints.
Scalar and EMPS experiments additionally compare simple or tuned feedback
controllers. Every comparison uses a common objective, observation clock
and deployment action set. Smaller expected total cost is better;
FV-DP/Joint and FV-DP/Split time ratios greater than one favor SVI. Full parameter tables, paired contrasts, reference
ladders and archived coupled results are retained in
Sections~\ref{supp:original-coupled}--\ref{sec:supp-remapping} for
the coupled benchmarks and Sections~\ref{sec:emps-performance}
and~\ref{supp:emps-setup} for EMPS, following the order of the two
subsections below.

\begin{figure}[!t]\centering
\includegraphics[width=0.9\linewidth]{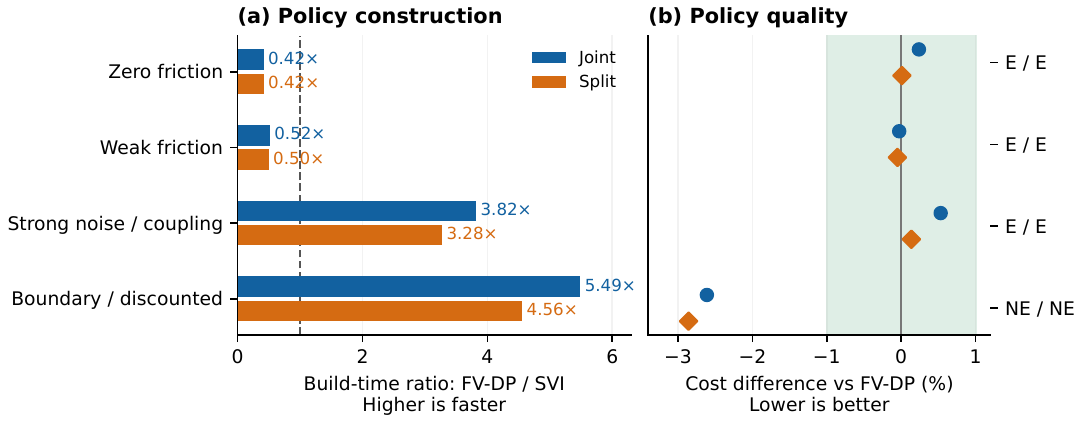}
\caption{Fixed-suite construction speed and policy cost. Left: ratios of
five-repeat median build times; the dashed line denotes equal runtime.
Right: mean-cost differences on 2,048 shared paths at 512 substeps.
Shading marks the $\pm1\%$ comparison band, not a confidence interval;
E/NE denote paired equivalence established/not established (Joint/Split).
Table~\ref{tab:r2-suite-results} reports the numerical values.}
\label{fig:performance-suite}
\end{figure}

\subsection{Coupled tracking benchmarks}
\label{sec:main-coupled-suite}
The coupled benchmark has a two-dimensional state $x=(x_1,x_2)$.
For capacity $M_{\mathcal C}>0$, damping $\gamma\geq0$ and coupling
strength $\kappa\geq0$, define the feasible set and convex potential by
\begin{align}
 \mathcal C&=\Bigl\{x\in\R^2:x_1\geq0,\ x_2\geq0,\quad
                         x_1+x_2\leq M_{\mathcal C}\Bigr\},
 \label{eq:benchmark-domain}\\
 \Phi(x)&=\frac\gamma2(x_1^2+x_2^2)
          +\kappa|x_1-x_2|+I_{\mathcal C}(x).
 \label{eq:benchmark-potential}
\end{align}
The capacity $M_{\mathcal C}$ specifies admissibility, $\gamma$ controls
linear damping, and $\kappa$ controls nonsmooth coupling.  The action set is
$\mathcal A=\bigl\{-A,0,A\bigr\}^2$ with $A>0$, and the controlled
coefficients are $b(x,a)=a$ and $\Sigma(x,a)=\sigma\mathbb{I}_2$
for noise amplitude $\sigma\geq0$.
For the bounded reference $r:[0,T]\to\R^2$ and weights
$\lambda,\eta\geq0$, its costs are
\begin{equation}
 \ell(t,x,a)=\|x-r(t)\|_1+\lambda\|a\|_1
 \quad\text{and}\quad
 g(x)=\eta\|x-r(T)\|_1,
 \label{eq:adv-cost}
\end{equation}
where $\|u\|_1=\sum_i|u_i|$. These costs satisfy the growth and
state-Lipschitz conditions of Section~\ref{sec:model}.
The original coupled benchmark and four-case suite track a reference that
switches halfway through the episode, with initial states uniform on the
feasible triangle. The original benchmark tests strong frictional coupling;
the four-case suite covers zero-friction, weak-friction, strong-noise and
discounted boundary settings. 
Full parameters appear in Section~\ref{supp:original-coupled} for the
original benchmark and Table~\ref{tab:r2-suite-parameters} for the four-case
suite; Table~\ref{tab:rev-timing} reports
the original benchmark's absolute build times from a common timing batch.

The four-case suite evaluates frozen policies on shared simulation paths
using a prespecified $\pm1\%$ mean-cost equivalence criterion with
multiplicity-adjusted paired bounds (Section~\ref{sec:protocol}).
Figure~\ref{fig:performance-suite} compares construction times and policy
costs for all four cases.

The strong-noise/coupling case is the clearest supported planning advantage:
Joint and Split construct policies $3.821$ and $3.276$ times faster than
the fitted FV-DP comparator, respectively, while meeting the declared
mean-cost equivalence criterion. This conclusion persists under finer
rollout evaluation of the same policies (Table~\ref{tab:r2-headline-refinement}).
An alternative aligned-FV-DP evaluator also places both SVI policy costs
within $1\%$ of the FV-DP policy cost (Table~\ref{tab:r2-headline-alternative}).

\subsection{Real-data-calibrated control: electromechanical positioning system}
\label{sec:main-emps}
\begin{figure}[tbp]\centering
\includegraphics[width=0.9\linewidth]{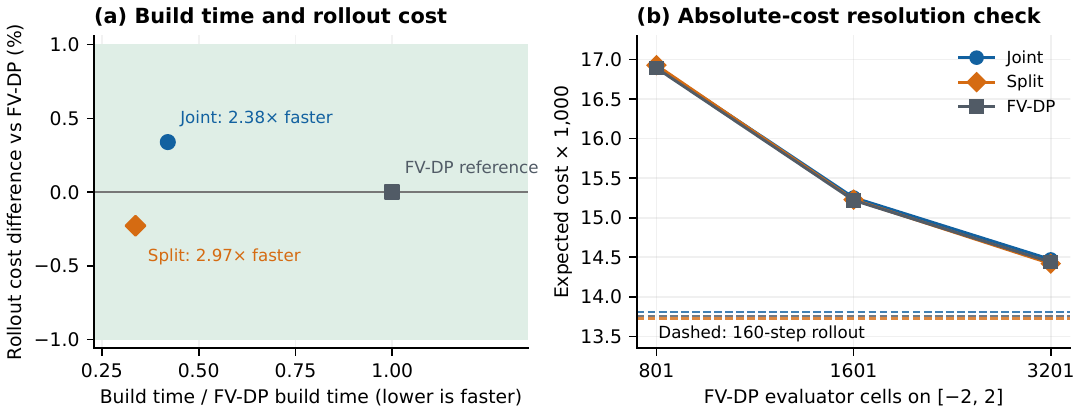}
\caption{EMPS planning and evaluation. Left: relative build times and cost
differences on 512 shared paths at 160 substeps. Both SVI policies satisfy
paired equivalence within the shaded $\pm1\%$ comparison band.
Right: FV-DP-evaluated costs exceed the dashed rollout levels
(Table~\ref{tab:round2-emps-levels}).}
\label{fig:performance-emps}
\end{figure}

EMPS supplies real encoder, reference, and actuator data \citep*{emps}.
The first 16 seconds calibrate effective mass, viscous friction, Coulomb
friction, and force offset; the later 8.84 seconds provide the reference
for tuning proportional feedback. The SVI retains explicit damping and
nonsmooth friction in a scalar velocity model on $\mathcal C=\R$.
The task tracks recorded reference velocity while penalizing control effort
and terminal error. Simulations share the calibrated model and reference
program, start from rest, and deploy 81 actions every 0.02 seconds over
24.84 seconds. All actions respect a common conservative subset of the
physical $\pm10$ V limits. Sections~\ref{sec:emps} and~\ref{supp:emps-setup}
give the calibration and objective.
The weighted analysis in Section~\ref{sec:emps-weighted-errors} accommodates
the unbounded velocity state and quadratic costs. The comparisons below
are empirical evaluations of the frozen policies.
Joint and Split build policies in $0.401$ and $0.322$ seconds versus
$0.956$ for FV-DP, giving $2.38$- and $2.97$-fold speedups
(Figure~\ref{fig:performance-emps}). Both retain $\pm1\%$ paired mean-cost
equivalence on 512 shared rollout paths at 160 substeps.

The original comparison gives approximately $15.25\%$, $15.73\%$, and
$15.54\%$ lower mean cost for Joint, Split, and FV-DP, respectively,
than tuned proportional feedback (Table~\ref{tab:revision-emps-proportional}).
All three planners use reference preview, whereas proportional feedback
uses current tracking error and friction compensation. This comparison
supports planning in this setting. The SVI-specific advantage is faster
construction at comparable evaluated policy cost.

\FloatBarrier
\section{Conclusion}
\label{sec:main-discussion}

SVIs keep nonsmooth interactions and state constraints explicit in an
interpretable dynamics model. The fixed-clock Bellman recursion constructs
feedback policies from this model, and the error analysis connects
approximation quality to decision quality. Joint and Split make the
construction practical through constrained local updates. The coupled
benchmark demonstrates faster planning at comparable evaluated cost;
EMPS extends this construction-time benefit to dynamics calibrated from
real data. Its comparison with proportional feedback supports all three
planning methods, which also have access to reference preview. These results
connect structural interpretability, conditional policy-error bounds,
and empirical computational efficiency in constrained RL. The numerical
evidence covers two-dimensional synthetic control and scalar control
simulated from real-data-calibrated dynamics. The EMPS state space is
$\R$, so this application evaluates frictional dynamics and action limits,
while state-boundary reflection is tested in the synthetic benchmark.

\paragraph{Code and data availability.}
Code and instructions for obtaining the EMPS data and reproducing the numerical
experiments are available at \url{https://github.com/patning/SVI}.

\label{page:main-end}
\FloatBarrier\clearpage
\phantomsection\addcontentsline{toc}{section}{References}
\begingroup\color{black}
\bibliography{references_1}
\endgroup
\FloatBarrier\clearpage
\begingroup
\hypersetup{linkcolor=black}
\color{black}
\tableofcontents
\endgroup

\FloatBarrier\clearpage
\appendix
\makeatletter
\let\@addtocurcol\svi@supp@addtocurcol
\setlength{\LTpre}{6pt}
\setlength{\LTpost}{6pt}
\renewcommand*{\@seccntformat}[1]{\csname the#1\endcsname\enskip}
\makeatother
\part*{Supplementary Material}
\setcounter{section}{0}
\setcounter{table}{0}
\setcounter{figure}{0}
\setcounter{equation}{0}
\renewcommand{\thesection}{S\arabic{section}}
\renewcommand{\thetable}{S\arabic{table}}
\renewcommand{\thefigure}{S\arabic{figure}}
\renewcommand{\theequation}{S\arabic{equation}}
\renewcommand{\theHsection}{supp.\arabic{section}}
\renewcommand{\theHtable}{supp.\arabic{table}}
\renewcommand{\theHfigure}{supp.\arabic{figure}}
\renewcommand{\theHequation}{supp.\arabic{equation}}

\addcontentsline{toc}{part}{Supplementary Material}
The supplement proceeds from general analysis to structured examples and
numerical evidence. Section~\ref{sec:error-analysis} gives the proofs of
the main theorems and supporting analysis, and
Section~\ref{sec:remapping-analysis} develops the general remapping results.
Section~\ref{sec:method} specializes these constructions to structured
models and benchmark examples. Section~\ref{sec:solvers} specifies the
benchmark implementations and evaluation protocol. The experimental
sections follow the main-text order: Sections~\ref{supp:original-coupled}--\ref{sec:supp-remapping}
cover the coupled benchmarks of Section~\ref{sec:main-coupled-suite},
including the original comparison, four-case suite and numerical
diagnostics. Sections~\ref{sec:emps-performance} and~\ref{supp:emps-setup}
cover the real-data-calibrated application of Section~\ref{sec:main-emps}.

\section{Proofs of the main theorems and supporting analysis}
\label{sec:error-analysis}
This section develops the analysis for the general model of Section~\ref{sec:model}.
Theorems~\ref{thm:fixed-clock-dpp} and~\ref{thm:policy-error} are restated
and proved under their stated assumptions. Supporting results and
numerical constructions specify any additional conditions locally.
\subsection{Proof of Theorem~\ref*{thm:fixed-clock-dpp}: fixed-clock dynamic programming and optimal policy}
\label{sec:exact-values}
We use the policy class and values defined in Section~\ref{sec:model}.
For $a\in\mathcal A$, let $X^{t_j,x,a}$ denote the process started at
$x$ at time $t_j$ with action $a$ held until $t_{j+1}$. Its one-interval
transition kernel and expected discounted interval cost are
\[
 P_j^a(x,B)=\mathbb P\bigl\{X_{t_{j+1}}^{t_j,x,a}\in B\bigr\}
 \quad\text{and}\quad
 c_j^a(x)=\E\!\left[\int_0^\delta e^{-\beta s}
 \ell(t_j+s,X_{t_j+s}^{t_j,x,a},a)\,ds\right],
\]
where $B$ is a Borel subset of $\mathcal C$ and $q=e^{-\beta\delta}$.

\begin{dpprestate}
Under the assumptions of Section~\ref{sec:model}, the exact supplied-model values
$V_j$ are finite and Borel measurable, and satisfy
\begin{equation*}
 V_j(x)=\min_{a\in\mathcal A}\underbrace{\bigl\{c_j^a(x)+qP_j^aV_{j+1}(x)\bigr\}}_{\mathcal Q_j(x,a)}
 \quad\text{and}\quad V_N=g.
\end{equation*}
Using the fixed action ordering from Section~\ref{sec:rl-task}, define
\begin{equation*}
 \pi_j^*(x)=\min_{\prec}\arg\min_{a\in\mathcal A}\mathcal Q_j(x,a).
\end{equation*}
Then $\pi^*=(\pi_j^*)_{j=0}^{N-1}$ is a measurable Markov policy and
$V_j^{\pi^*}(x)=V_j(x)$ for every $j$ and $x\in\mathcal C$.
In particular,
\[
 J^{\pi^*}(x)=V_0(x)=\inf_{\pi\in\Pi_0}J^\pi(x).
\]
\end{dpprestate}
\begin{proof}
Since $\psi$ is finite and convex, $\partial\Phi$ is maximal monotone
with domain $\mathcal C$ and nonempty interior. SVI well-posedness
\citep{cepa1995}, with localization for the linear-growth coefficients,
gives a pathwise-unique strong solution for each held action.
Restarting these solutions at successive decision times constructs the
process for every policy in $\Pi_j$.

Fix $z\in\operatorname{int}\mathcal C$ and $v\in\partial\psi(z)$.
Monotonicity and the outward-normal convention imply
\[
 \langle X_t-z,U_t-v\rangle\geq0
 \quad\text{and}\quad
 \langle X_t-z,dK_t\rangle\geq0.
\]
Put $Y_t=X_t-z$. Uniform linear growth and It\^o's formula therefore give
\[
 d\|Y_t\|_2^2
 \leq C(1+\|Y_t\|_2^2)\,dt
       +2\langle Y_t,\Sigma(X_t,a_t)\,dW_t\rangle,
\]
with $C$ independent of the policy. Stop the local martingale, take
expectations, apply Gr\"onwall and remove the stopping by localization and
Fatou's lemma. Translating back from $Y$ yields
\[
 \sup_{\pi\in\Pi_j}\sup_{t_j\leq t\leq T}
 \E_{t_j,x}^{\pi}\|X_t\|_2^2\leq C_T(1+\|x\|_2^2).
\]
Consequently the cost assumptions imply
\[
 \sup_{\pi\in\Pi_j}\E_{t_j,x}^{\pi}
 \left[\int_{t_j}^T|\ell(t,X_t,a_t)|\,dt+|g(X_T)|\right]
 \leq C_T\bigl(\|k\|_{L^1(0,T)}+C_g\bigr)(1+\|x\|_2^2),
\]
after enlarging $C_T$. All subsequent conditional expectations are finite.

For a fixed action, the same localized It\^o argument for two solutions
driven by the same Brownian motion gives
\[
 \E\|X_t^{x,a}-X_t^{y,a}\|_2^2
 \leq e^{(2L_b+L_\Sigma^2)t}\|x-y\|_2^2.
\]
Thus the transition law depends weakly continuously on the initial
state. Together with continuous paths, this gives Borel transition
kernels jointly in elapsed time and initial state. Integration of the
Borel running cost against these kernels shows that $c_k^a$ is Borel.
Borel measurability of $\ell$ and $g$ suffices for this conclusion.

For a policy $\pi$, let $\mathcal H_k$ be the sigma-field generated by its
observed states and previous actions through $t_k$, write $a_k=a_{t_k}$, and define
\[
 R_k^\pi=\int_{t_k}^{t_{k+1}}e^{-\beta(t-t_k)}\ell(t,X_t,a_k)\,dt.
\]
The restart property and independence of future Brownian increments give
\[
 \E[f(X_{t_{k+1}})\mid\mathcal H_k]=P_k^{a_k}f(X_{t_k})
 \quad\text{and}\quad
 \E[R_k^\pi\mid\mathcal H_k]=c_k^{a_k}(X_{t_k}),
\]
first for bounded Borel $f$, and by truncation for functions of at most
quadratic growth. All expectations here are under $\E_{t_j,x}^{\pi}$.

Define backward in $k$,
\[
 u_N=g
 \quad\text{and}\quad
 u_k=\min_a\bigl\{c_k^a+qP_k^au_{k+1}\bigr\}.
\]
The moment and cost bounds show inductively that these functions are
finite, Borel and of at most quadratic growth. Selecting the first
minimizer in the fixed finite action ordering is measurable: each
selection region is a finite intersection of Borel comparison sets.
For every history-based policy, the conditional identities imply
\[
 u_k(X_{t_k})\leq
 \E[R_k^\pi+q u_{k+1}(X_{t_{k+1}})\mid\mathcal H_k].
\]
Iterating and using $u_N=g$ gives
\[
 u_j(x)\leq\E_{t_j,x}^{\pi}
 \left[\sum_{k=j}^{N-1}q^{k-j}R_k^\pi+q^{N-j}g(X_T)\right]
 =V_j^\pi(x).
\]
Every inequality is an equality for the Markov policy choosing these
minimizers. Hence $u_j=V_j$, that selector is
\eqref{eq:exact-policy-construction}, and $V_j^{\pi^*}=V_j$.
Taking $j=0$ proves the stated identity for $J$.
\end{proof}

\subsection{Regularity of the exact fixed-clock values}
For a real-valued function $f$ on $\mathcal C$, write
\[
 \operatorname{Lip}(f)=\sup_{x\ne y}|f(x)-f(y)|/\|x-y\|_2
 \quad\text{and}\quad
 \|f\|_\infty=\sup_{x\in\mathcal C}|f(x)|,
\]
allowing infinite values.
\begin{proposition}[General state stability and value regularity]
\label{prop:general-value}
Under Section~\ref{sec:model}'s assumptions, put
$\rho=\gamma-L_b-L_\Sigma^2/2$. For two solutions started at $x,y$
and driven by the same Brownian motion and the same held action,
\[
 \E\|X_t^{x,a}-X_t^{y,a}\|_2^2\leq e^{-2\rho t}\|x-y\|_2^2.
\]
If $\ell(t,\cdot,a)$ is uniformly $L_\ell$-Lipschitz and $g$ is
$L_g$-Lipschitz on $\mathcal C$, then, with $H_j=T-t_j$,
\begin{equation}
 \operatorname{Lip}(V_j)\leq
 L_\ell\int_0^{H_j}e^{-(\beta+\rho)s}\,ds
 +L_g e^{-(\beta+\rho)H_j}.
 \label{eq:value-lipschitz}
\end{equation}
If the diffusion is state independent, synchronous coupling also gives
the pathwise bound
\[
 \|X_t^{x,a}-X_t^{y,a}\|_2\leq e^{-(\gamma-L_b)t}\|x-y\|_2.
\]
\end{proposition}
\begin{proof}
Couple $X_t=X_t^{x,a}$ and $Y_t=X_t^{y,a}$ with the same Brownian motion
and held action. Set $D_t=X_t-Y_t$, $\Delta U_t=U_t^x-U_t^y$,
$\Delta K_t=K_t^x-K_t^y$, and define $\Delta b_t$ and
$\Delta\Sigma_t$ by taking the corresponding coefficient differences.
Strong monotonicity and the two normal-cone conditions give
\[
 \langle D_t,\Delta U_t\rangle\geq\gamma\|D_t\|_2^2
 \quad\text{and}\quad
 \langle D_t,d\Delta K_t\rangle
 =\langle X_t-Y_t,dK_t^x\rangle
  +\langle Y_t-X_t,dK_t^y\rangle\geq0.
\]
The last inequality is an inequality of measures and includes singular
boundary reactions. With the local martingale
\[
 M_t=2\int_0^t\langle D_s,\Delta\Sigma_s\,dW_s\rangle,
\]
It\^o's formula and the coefficient bounds yield
\begin{equation*}
 d\|D_t\|_2^2 =\bigl[2\langle D_t,\Delta b_t-\Delta U_t\rangle +\|\Delta\Sigma_t\|_{\mathrm F}^2\bigr]dt -2\langle D_t,d\Delta K_t\rangle+dM_t \leq-2\rho\|D_t\|_2^2\,dt+dM_t.
\end{equation*}
Multiplication by $e^{2\rho t}$, followed by localization and Fatou's
lemma, gives
\[
 \E\|D_t\|_2^2\leq e^{-2\rho t}\|x-y\|_2^2
 \quad\text{and}\quad
 \E\|D_t\|_2\leq e^{-\rho t}\|x-y\|_2.
\]
The latter inequality follows from Cauchy--Schwarz. Consequently, for a
globally Lipschitz function $f$, synchronous coupling and integration of
the running cost give
\[
 \operatorname{Lip}(P_j^a f)\leq e^{-\rho\delta}\operatorname{Lip}(f)
 \quad\text{and}\quad
 \operatorname{Lip}(c_j^a)
 \leq L_\ell\int_0^\delta e^{-(\beta+\rho)s}\,ds.
\]
For any finite family $f_a$,
\[
 |\min_a f_a(x)-\min_a f_a(y)|\leq\max_a|f_a(x)-f_a(y)|.
\]
Applying this inequality to the Bellman recursion, with
$L_j=\operatorname{Lip}(V_j)$, therefore yields
\[
 L_j\leq L_\ell\int_0^\delta e^{-(\beta+\rho)s}\,ds
       +e^{-(\beta+\rho)\delta}L_{j+1}
 \quad\text{and}\quad L_N\leq L_g.
\]
Iteration over the remaining $N-j$ intervals gives
\begin{align*}
 L_j
 &\leq L_\ell\sum_{k=0}^{N-j-1}e^{-(\beta+\rho)k\delta}
             \int_0^\delta e^{-(\beta+\rho)s}\,ds
       +L_g e^{-(\beta+\rho)H_j}\\
 &=L_\ell\int_0^{H_j}e^{-(\beta+\rho)s}\,ds
       +L_g e^{-(\beta+\rho)H_j},
\end{align*}
which is \eqref{eq:value-lipschitz}, including the case
$\beta+\rho=0$. If $\Sigma$ is state independent, then
$\Delta\Sigma=0$ and $M=0$. The same differential inequality holds
pathwise with $\rho$ replaced by $\gamma-L_b$, so
\[
 \|D_t\|_2^2\leq e^{-2(\gamma-L_b)t}\|x-y\|_2^2.
\]
Taking square roots proves the final assertion.
\end{proof}

\subsection{Transition assembly and the off-grid numerical model}
\subsubsection{General local transition assembly}
\label{sec:general-transition-assembly}
Let $x_1,\ldots,x_{N_s}\in\mathcal C$ be numerical state nodes and
$w_l:\mathcal C\to[0,1]$, $\sum_{l=1}^{N_s}w_l(y)=1$, their interpolation weights,
including the chosen extension outside the mesh. For each node $x_i$
and held action $a$, weighted endpoints $(y_{ir}^a,\omega_{ir}^a)$
approximate the local law in Algorithm~\ref{alg:local-svi-update}, with
$y_{ir}^a\in\mathcal C$, $\omega_{ir}^a\geq0$ and $\sum_r\omega_{ir}^a=1$.
Quadrature followed by interpolation gives the substep matrix
\[
 H^a_{il}=\sum_r\omega_{ir}^a w_l(y_{ir}^a).
\]
Its entries are nonnegative and each row sums to one, so $H^a$ is a
stochastic matrix on the numerical state nodes. Analytic integration
replaces this weighted sum by the expectation of $w_l$ under the local law.
Composing $m$ substeps and accumulating their discounted running costs
as in \eqref{eq:main-held-action-assembly} gives the held-action
transition and cost arrays. This construction applies to the general
local updates before specifying a benchmark geometry.

\subsubsection{Off-grid extension on a simplicial mesh}
For the simplicial specialization, let $\mathcal C\subset\R^d$ be a
compact convex polytope with a conforming simplicial mesh and $N_s$ vertices $x_1,\ldots,x_{N_s}$.
Let $\psi_i:\mathcal{C}\to[0,1]$ be its continuous, piecewise-affine nodal basis:
$\psi_i(x_l)$ is one if $i=l$ and zero otherwise, and
$\sum_{i=1}^{N_s}\psi_i(x)=1$. These basis functions supply the weights
$w_i=\psi_i$ on $\mathcal C$. For each decision index $j$ and held action
$a$, let $\widehat c_{j,i}^a$ approximate the discounted interval cost at
$x_i$, and let $\widehat P_{j,il}^a$ be the numerical probability of
transitioning from $x_i$ to $x_l$ over that interval. These probabilities
are nonnegative and sum to one over $l$. The assembly above supplies
$\widehat P_{j,il}^a=(\mathbf P^a)_{il}$ and
$\widehat c_{j,i}^a=(\mathbf c_j^a)_i$. Let $g_i$ be the prescribed
terminal value at $x_i$; the implementations use $g_i=g(x_i)$.
With $\delta_{x_l}$ denoting the unit point mass at $x_l$, define the
off-grid cost, transition kernel and terminal interpolant by
\[
 \widehat c_j^a(x)=\sum_i\psi_i(x)\widehat c_{j,i}^a,\quad
 \widehat P_j^a(x,\cdot)=\sum_i\psi_i(x)\sum_l
 \widehat P_{j,il}^a\delta_{x_l}(\cdot)
 \quad\text{and}\quad
 \widehat g(x)=\sum_i\psi_i(x)g_i.
\]
Define
\[
 \widehat V_j=\min_a\bigl\{\widehat c_j^a+q\widehat P_j^a\widehat V_{j+1}\bigr\}
 \quad\text{and}\quad
 \widehat V_N=\widehat g.
\]
Its value is the minimum of interpolated action values. At state nodes,
this definition gives the usual nodal minimum, so backward recursion
computes the values needed by the kernels.
A greedy deployed policy selects an action attaining this minimum.
Write $\widehat L_j$ for an upper bound on
$\operatorname{Lip}(\widehat V_j)$. For $j<N$, a valid bound is the
largest Euclidean norm of an action-value
affine gradient over all mesh simplices and actions; finite minima preserve
that bound. Compute it from the actual numerical extension. At $j=N$, use the largest
affine-gradient norm of the terminal interpolant $\widehat g$ itself.

\subsection{Proof of Theorem~\ref*{thm:policy-error}: transition-to-policy bound}
\label{sec:policy-bound-proof}
For probability laws $\mu,\nu$ on $\mathcal C$ with finite first moments,
the 1-Wasserstein distance has the coupling representation
\[
 W_1(\mu,\nu)=\inf_{\rho\in\Gamma(\mu,\nu)}
 \int_{\mathcal C\times\mathcal C}\|u-v\|_2\,\rho(du,dv),
\]
where $\Gamma(\mu,\nu)$ is the set of joint probability measures with
marginals $\mu$ and $\nu$.

Wasserstein bounds linking model regularity to prediction and value errors
are developed for model-based RL by \citet{asadi2018}.
The policy-loss perturbation template is established approximate-model theory.
\citet*[Theorem~9]{subramanian2022}
accumulate reward and transition discrepancies backward and obtain a
twice-value-error policy bound. Their Section~3.1 includes the
Kantorovich/Lipschitz choice and Section~3.3(1) treats MDP model approximation.
The following specialization retains our held-action kernels, off-grid
extension, terminal discrepancy, discount and deployment residual.

The following perturbation result applies independently of the mesh
construction. The finite-mesh construction above uses a compact polytope. Numerical
models on unbounded domains are interpreted through their stated
extensions beyond the grid; the weight controls discrepancies there.

\begin{policyboundrestate}
Compare the exact and numerical models on the same state domain
$\mathcal C\subseteq\R^d$ and deployment action set, in any finite dimension.
Assume all displayed expectations are finite and the kernels have finite
first moments. Let $w:\mathcal C\to[1,\infty)$ be a finite measurable
state-growth weight and define
\[
 \|f\|_w=\sup_{x\in\mathcal C}\frac{|f(x)|}{w(x)}.
\]
Suppose finite constants $M_j\geq1$ satisfy
$P_j^a w(x)\leq M_jw(x)$ for every state and action.
Let $e_g,\varepsilon_{c,j},\varepsilon_{P,j}\geq0$ be finite error bounds
such that, uniformly in states and actions,
\[
\begin{aligned}
 \|g-\widehat g\|_w&\leq e_g,
 \quad\quad |c_j^a(x)-\widehat c_j^a(x)|\leq\varepsilon_{c,j}w(x),\\
 W_1(P_j^a(x,\cdot),\widehat P_j^a(x,\cdot))&\leq\varepsilon_{P,j}w(x)
 \quad\text{and}\quad \operatorname{Lip}(\widehat V_{j+1})\leq\widehat L_{j+1}.
\end{aligned}
\]
Put $b_j=\varepsilon_{c,j}+q\varepsilon_{P,j}\widehat L_{j+1}$ and define
\[
 \Lambda_{j,k}=\prod_{\ell=j}^{k-1}(qM_\ell),\qquad
 \Lambda_{j,j}=1,\qquad j\leq k\leq N.
\]
Then, with
\begin{equation*}
 E_j=\Lambda_{j,N}e_g+\sum_{k=j}^{N-1}\Lambda_{j,k}b_k,
\end{equation*}
we have $\|V_j-\widehat V_j\|_w\leq E_j$.
For a deployed admissible Markov policy $\widehat\pi$, let
$\widehat\pi_j(x)$ be its selected action and let
$V_j^{\widehat\pi}(x)$ be its remaining expected discounted cost in the
exact model. If its numerical greedy residual satisfies
\[
 0\leq\widehat c_j^{\widehat\pi_j(x)}(x)
 +q\widehat P_j^{\widehat\pi_j(x)}\widehat V_{j+1}(x)
 -\widehat V_j(x)\leq\zeta_jw(x)
\]
for finite constants $\zeta_j\geq0$, then
\begin{equation*}
 0\leq V_j^{\widehat\pi}(x)-V_j(x)
 \leq\left(2E_j+\sum_{k=j}^{N-1}\Lambda_{j,k}\zeta_k\right)w(x).
\end{equation*}
For exact greediness, $\zeta_j=0$. The uniform version is recovered by
$w\equiv1$ and $M_j=1$, which give $\Lambda_{j,k}=q^{k-j}$.
\end{policyboundrestate}
\begin{proof}
For an integrable continuation function $f$, define
\[
 T_jf(x)=\min_{a\in\mathcal A}\bigl\{c_j^a(x)+qP_j^af(x)\bigr\}
 \quad\text{and}\quad
 \widehat T_jf(x)=\min_{a\in\mathcal A}
 \bigl\{\widehat c_j^a(x)+q\widehat P_j^af(x)\bigr\}.
\]
Taking the infimum over couplings in the Lipschitz estimate yields
\[
 \left|(P_j^a-\widehat P_j^a)\widehat V_{j+1}(x)\right|
 \leq\widehat L_{j+1}W_1(P_j^a(x,\cdot),\widehat P_j^a(x,\cdot))
 \leq\widehat L_{j+1}\varepsilon_{P,j}w(x).
\]
Consequently, the actionwise discrepancy satisfies
\[
 R_j^a(x):=c_j^a(x)-\widehat c_j^a(x)
       +q(P_j^a-\widehat P_j^a)\widehat V_{j+1}(x),
 \qquad |R_j^a(x)|\leq b_jw(x).
\]
The finite-minimum inequality and the exact-kernel moment bound give
\[
 \|T_j\widehat V_{j+1}-\widehat T_j\widehat V_{j+1}\|_w\leq b_j
 \quad\text{and}\quad
 \|T_jf-T_j\widetilde f\|_w\leq qM_j\|f-\widetilde f\|_w.
\]
Indeed, $P_j^a|f-\widetilde f|\leq
\|f-\widetilde f\|_w P_j^aw\leq M_jw\|f-\widetilde f\|_w$.
Thus $\Delta_j=\|V_j-\widehat V_j\|_w$ obeys
\[
 \Delta_j\leq b_j+qM_j\Delta_{j+1}
 \quad\text{and}\quad \Delta_N\leq e_g.
\]
Backward induction establishes finiteness and gives
\[
 \Delta_j\leq\Lambda_{j,N}e_g+
 \sum_{k=j}^{N-1}\Lambda_{j,k}b_k=E_j.
\]
For the deployed policy, write $a_j(x)=\widehat\pi_j(x)$ and define
\[
 \eta_j(x)=\widehat c_j^{a_j(x)}(x)
       +q\widehat P_j^{a_j(x)}\widehat V_{j+1}(x)
       -\widehat V_j(x),
 \qquad 0\leq\eta_j(x)\leq\zeta_jw(x).
\]
Set $D_j(x)=V_j^{\widehat\pi}(x)-\widehat V_j(x)$.
The exact fixed-policy recursion gives
\[
 D_j(x)=R_j^{a_j(x)}(x)+\eta_j(x)
       +qP_j^{a_j(x)}D_{j+1}(x).
\]
Starting from $D_N\leq e_gw$, use positivity of $P_j^a$ and its
moment bound at every backward step to obtain
\[
 D_j(x)\leq
 \left(E_j+\sum_{k=j}^{N-1}\Lambda_{j,k}\zeta_k\right)w(x).
\]
Adding $\widehat V_j(x)-V_j(x)\leq E_jw(x)$ proves
\[
 V_j^{\widehat\pi}(x)-V_j(x)
 \leq\left(2E_j+\sum_{k=j}^{N-1}\Lambda_{j,k}\zeta_k\right)w(x).
\]
Nonnegativity follows from optimality of $V_j$. Taking $w\equiv1$
uses stochasticity to set $M_j=1$ and recovers the uniform bounds.
\end{proof}

\subsection{Consistency requirements and a local error budget}
\label{sec:consistency-budget}
Theorem~\ref{thm:policy-error} gives a sufficient policy-convergence
criterion along a numerical refinement index $n$. Keep the exact model,
decision clock, finite deployment action set, horizon, weight $w$, and
moment constants $M_j$ fixed. If, for every decision index,
\[
 e_g^{(n)}\longrightarrow0,\qquad
 \varepsilon_{c,j}^{(n)}\longrightarrow0,\qquad
 \varepsilon_{P,j}^{(n)}\widehat L_{j+1}^{(n)}\longrightarrow0,
 \qquad \zeta_j^{(n)}\longrightarrow0,
\]
then the finite sums in \eqref{eq:conditional-error} and
\eqref{eq:policy-loss} imply
\[
 \|V_j-\widehat V_j^{(n)}\|_w\longrightarrow0
 \quad\text{and}\quad
 \sup_x\frac{V_j^{\widehat\pi^{(n)}}(x)-V_j(x)}{w(x)}
 \longrightarrow0.
\]
This implication allows changing numerical Lipschitz constants, but
requires their product with transition error to vanish.

A local error budget makes the required estimates explicit on a compact
state domain, with $w\equiv1$. Write $K_h^a$ for the exact duration-$h$
held-action kernel and $H_h^a$ for the implemented substep law, including
its state extension. Assume, uniformly in $a,x,y$,
\[
 W_1(K_h^a(x,\cdot),K_h^a(y,\cdot))\leq L_h\|x-y\|,
 \qquad L_h=e^{Lh},\quad L\geq0,
\]
\[
 \sup_{x,a}W_1(K_h^a(x,\cdot),H_h^a(x,\cdot))\leq e_h.
\]
For $\delta=mh$, define $S_0=0$ and
$S_k=\sum_{r=0}^{k-1}L_h^r$. Define the largest discrepancy after $k$ substeps by
\[
 d_k=\sup_{x,a}W_1\bigl((K_h^a)^k(x,\cdot),(H_h^a)^k(x,\cdot)\bigr).
\]
A coupling argument for exact and numerical laws gives
\[
 d_0=0,\qquad d_{k+1}\leq L_hd_k+e_h,
 \qquad d_k\leq e_hS_k.
\]
Consequently the held-action transition discrepancy is bounded by
\[
 \varepsilon_{P,j}\leq e_h S_m.
\]
Let $r_{j,k}^a$ be the exact expected running cost during substep $k$,
discounted from that substep's start, and let $\widehat r_{j,k}^a$ be its
numerical counterpart. Suppose
\[
 \operatorname{Lip}(r_{j,k}^a)\leq L_{r,j,k}
 \quad\text{and}\quad
 \|r_{j,k}^a-\widehat r_{j,k}^a\|_\infty\leq e_{r,j,k}.
\]
The exact and numerical interval costs are respectively
$\sum_k q_h^k(K_h^a)^k r_{j,k}^a$ and
$\sum_k q_h^k(H_h^a)^k\widehat r_{j,k}^a$.
Adding and subtracting $(H_h^a)^k r_{j,k}^a$ at each substep gives
\[
 \varepsilon_{c,j}\leq
 \sum_{k=0}^{m-1}q_h^k
 \left(e_{r,j,k}+L_{r,j,k}e_hS_k\right).
\]
Thus $e_h=o(h)$, $\max_{j,k}e_{r,j,k}=o(h)$, and
$\max_{j,k}L_{r,j,k}=O(h)$ suffice for vanishing held-action kernel
and cost errors at a fixed decision interval. These are conservative
sufficient conditions, not asserted rates for the implemented solvers.

To bound $e_h$, introduce the successive probability laws produced by
local time discretization, reflected-kernel approximation, quadrature,
state remapping, and truncation or compression. The triangle inequality
bounds the total defect by the sum of their successive $W_1$ discrepancies.
Errors in intermediate stages must be propagated through the remaining
maps before comparison. Barycentric remapping has the direct bound
\[
 W_1(\mathcal L(Z),\mathcal L(Y))
 \leq\E\|Y-Z\|\leq\Delta_{\mathrm{mesh}},
\]
where $Y$ is the sampled vertex representing $Z$ and
$\Delta_{\mathrm{mesh}}$ is the largest simplex diameter. On a compact
domain of diameter $D_{\mathcal C}$, deleting probability mass at most
$r_h$, with $0\leq r_h<1$, from a row and renormalizing contributes at most
$D_{\mathcal C}r_h$ in $W_1$. These bounds address full transition laws;
the smooth-test-function remapping estimate in
Section~\ref{sec:remapping-analysis} addresses a different error metric.

The general Split construction therefore needs a reflected-kernel
accuracy estimate in addition to feasible support. The fixed 21-to-81
EMPS action interpolation also contributes the model-error budget in
Section~\ref{sec:emps-weighted-errors}. State and time refinement alone
do not remove that contribution or guarantee that reconstructed-command
residuals vanish. Section~\ref{sec:deployment-model} provides a way to
bound or evaluate those residuals. For an unbounded state domain, use the
weighted conditions at the start of this subsection, including control
of tails.

\subsection{Separating fitted-model error from planning error}
\label{sec:rl-model-error}
The following fitted-model comparison uses the uniform choice $w\equiv1$
of Theorem~\ref{thm:policy-error}, assuming its global discrepancies are
finite.
In the preceding bound, $P_j^a$ is the exact kernel of the supplied
continuous model, so $\varepsilon_{P,j}$ concerns its numerical
approximation. To relate a learned model to the real task, return to
$P_{\star,j}^a$ and $P_{\widehat\theta,j}^a$ from
Section~\ref{sec:rl-task}. Assume both models use the same state domain,
action set and decision clock. Define the following uniform discrepancies,
assuming they are finite:
\begin{align*}
 \varepsilon_{P,j}^{\mathrm{fit}}
 &=\sup_{x,a}W_1(P_{\star,j}^a(x,\cdot),P_{\widehat\theta,j}^a(x,\cdot)),
 \quad\quad
 \varepsilon_{P,j}^{\mathrm{num}}
 =\sup_{x,a}W_1(P_{\widehat\theta,j}^a(x,\cdot),\widehat P_j^a(x,\cdot)),\\
 \varepsilon_{c,j}^{\mathrm{fit}}
 &=\sup_{x,a}|c_{\star,j}^a(x)-c_{\widehat\theta,j}^a(x)|
 \quad\text{and}\quad
 \varepsilon_{c,j}^{\mathrm{num}}
 =\sup_{x,a}|c_{\widehat\theta,j}^a(x)-\widehat c_j^a(x)|.
\end{align*}
The triangle inequality bounds the total environment-to-planner errors
by the corresponding sums. Thus, if these uniform quantities are
available, Theorem~\ref{thm:policy-error} applies with
\[
 \varepsilon_{P,j}=\varepsilon_{P,j}^{\mathrm{fit}}+\varepsilon_{P,j}^{\mathrm{num}}
 \quad\text{and}\quad
 \varepsilon_{c,j}=\varepsilon_{c,j}^{\mathrm{fit}}+\varepsilon_{c,j}^{\mathrm{num}},
\]
together with the terminal discrepancy
and deployed-policy residual for that same task. This separates the
role of fitting a useful model from accurately planning within it.

\subsection{Finite-model stability and compression budgets}
For probability rows $p=(p_i)$ and $\widetilde p=(\widetilde p_i)$ on the
same finite node set, define their total-variation distance by
\[
 \operatorname{TV}(p,\widetilde p)=\frac12\sum_i|p_i-\widetilde p_i|.
\]
For a real vector $v=(v_i)$, write
\[
 \operatorname{osc}(v)=\max_i v_i-\min_i v_i
 \quad\text{and}\quad pv=\sum_i p_iv_i.
\]
For a bounded function, $\operatorname{osc}$ denotes
the corresponding supremum minus infimum.
\begin{proposition}[Stochastic-row stability and compression]
\label{prop:compression}
If every final numerical transition row is nonnegative and sums to one,
including after pruning and renormalization, its Bellman operator is order
preserving and $q$-Lipschitz in the supremum norm. If deleting entries of a
stochastic row $p$ removes total probability mass $r\in[0,1)$ and its
retained entries are renormalized to $\widetilde p$,
then
\[
 \|p-\widetilde p\|_1=2r,\quad
 \operatorname{TV}(p,\widetilde p)=r
 \quad\text{and}\quad
 |(p-\widetilde p)v|\leq r\operatorname{osc}(v).
\]
\end{proposition}
\begin{proof}
Write $P^a=(P^a_{il})$ for the final transition matrices and $c^a$ for
their interval-cost vectors. Their Bellman operator is
\[
 (Bv)_i=\min_{a\in\mathcal A}
 \biggl\{c_i^a+q\sum_lP^a_{il}v_l\biggr\}.
\]
If $u\leq v$ componentwise, nonnegativity of the rows implies
$P^au\leq P^av$, and hence $Bu\leq Bv$. Moreover, the finite-minimum
inequality and the unit row sums give
\begin{equation*}
 |(Bu)_i-(Bv)_i| \leq q\max_a\left|\sum_lP^a_{il}(u_l-v_l)\right|\leq q\max_a\sum_lP^a_{il}\|u-v\|_\infty=q\|u-v\|_\infty.
\end{equation*}
Taking the maximum over $i$ proves the claimed Lipschitz bound.

Let $\mathcal D$ be the deleted indices and $\mathcal R$ their complement.
Since $r=\sum_{i\in\mathcal D}p_i<1$, normalization is well-defined and
\[
 \widetilde p_i=
 \begin{cases}
 0,&i\in\mathcal D,\\
 p_i/(1-r),&i\in\mathcal R.
 \end{cases}
\]
The retained entries can only increase, so
\begin{equation*}
 \|p-\widetilde p\|_1 =\sum_{i\in\mathcal D}p_i+ \sum_{i\in\mathcal R}\left(\frac{p_i}{1-r}-p_i\right) =r+\frac{r}{1-r}\sum_{i\in\mathcal R}p_i=2r.
\end{equation*}
The total-variation identity follows by dividing by two. Both rows sum
to one, so $\sum_i(p_i-\widetilde p_i)=0$. With
$v_*=(\max_i v_i+\min_i v_i)/2$, subtracting this constant yields
\begin{equation*}
 |(p-\widetilde p)v| =\left|\sum_i(p_i-\widetilde p_i)(v_i-v_*)\right| \leq\|p-\widetilde p\|_1\max_i|v_i-v_*| =r\operatorname{osc}(v).
\end{equation*}
\end{proof}

Consider two successive intervals, denoted $L$ and $R$, with the same held
action. Let $d_L,d_R$ be uniform bounds on the total-variation distance
between each approximate transition row and its uncompressed finite-model
counterpart, and let $e_L,e_R$ bound the corresponding interval-cost errors
in supremum norm. If the left interval has duration $\tau_L$, set
$q_L=e^{-\beta\tau_L}$.
Write $\widehat b_R$ for the approximate discounted right-interval cost
vector whose error is bounded by $e_R$.
Write $L\circ R$ for chronological composition, first $L$ and then $R$.
If compression of the product kernel discards probability mass at most
$r$ per row, the composed error bounds satisfy
\begin{equation}
 d_{L\circ R}\leq d_L+d_R+r
 \quad\text{and}\quad
 e_{L\circ R}\leq e_L+q_L\bigl\{e_R+d_L\operatorname{osc}(\widehat b_R)\bigr\}.
 \label{eq:compression-propagation}
\end{equation}
To see these bounds, write $P_L,P_R$ and $b_L,b_R$ for the uncompressed
transition matrices and interval-cost vectors, with hats for their
approximations. Before final compression of the product kernel,
\[
 P_LP_R-\widehat P_L\widehat P_R
 =(P_L-\widehat P_L)\widehat P_R+P_L(P_R-\widehat P_R).
\]
Stochastic multiplication contracts total variation, and each row of
$P_L$ averages right-interval discrepancies. Thus the two terms are
bounded by $d_L$ and $d_R$, respectively. Final compression contributes
at most $r$ by Proposition~\ref{prop:compression}.
The assembled cost is $\widehat b_L+q_L\widehat P_L\widehat b_R$ and is
unchanged by this final transition compression. Its error decomposes as
\begin{equation*}
 b_{L\circ R}-\widehat b_{L\circ R} =(b_L-\widehat b_L)+q_LP_L(b_R-\widehat b_R) +q_L(P_L-\widehat P_L)\widehat b_R.
\end{equation*}
The first two terms have supremum bounds $e_L$ and $q_Le_R$.
The span estimate bounds the last by
$q_Ld_L\operatorname{osc}(\widehat b_R)$, proving
\eqref{eq:compression-propagation}. In particular,
$d_{k+1}\leq2d_k+r_{k+1}$ when the same level-$k$ interval kernel is
squared, where $r_{k+1}$ bounds the mass discarded at that squaring level.
This recurrence accounts for reuse of each level's compression error.
A value-scale bound
against the uncompressed finite model is obtained as follows. Let
$d_{j,a}$ and $e_{j,a}$ be the resulting transition and cost error bounds
for decision interval $j$ and action $a$, and let $B_j$ bound the
supremum difference between the compressed and uncompressed value functions.
With identical terminal values, one may propagate this bound by
\[
 B_N=0
 \quad\text{and}\quad B_j=qB_{j+1}+\max_a
 \bigl\{e_{j,a}+q d_{j,a}\operatorname{osc}(\widehat V_{j+1})\bigr\}.
\]

\FloatBarrier
\clearpage
\section{General remapping analysis}
\label{sec:remapping-analysis}
\subsection{General remapping covariance and interpolation error}
\label{sec:remapping-mechanism}
Positive interpolation can alter diffusion even when the local update is
exact. Denote the piecewise-affine interpolation operator by
\[
 I_\Delta f(z)=\sum_i\psi_i(z)f(x_i),
\]
where the subscript $\Delta$
identifies the chosen mesh. Let $Z$ be the random point supplied to this interpolant,
with nonnegative barycentric weights $\psi_i(Z)$ and vertices $x_i$.
Any preceding clipping or rescaling is a separate map and must be included
in the definition of $Z$.
For a random vector $U$ with finite second moment, write
$
 \operatorname{Cov}(U)=\E[(U-\E U)(U-\E U)^\top],
$
where $\top$ denotes transpose. In one dimension this is the variance, written
$\operatorname{Var}(U)$. For a matrix, $\operatorname{tr}$ denotes its trace,
$\|\cdot\|_{\mathrm{op}}$ its Euclidean operator norm, and $M\succeq0$
means that $M$ is positive semidefinite.

\begin{lemma}[Barycentric remapping covariance]
\label{lem:remapping-covariance}
Assume that arithmetic is exact and the interpolation weights have linear precision
$\sum_i\psi_i(z)x_i=z$. Conditional on $Z=z$,
choose $Y=x_i$ with probability $\psi_i(z)$, and suppose
$\E\|Z\|_2^2+\E\|Y\|_2^2<\infty$. Then
\begin{align}
 \E[Y\mid Z=z]&=z, \quad\quad
 M_\Delta(z)=\sum_i\psi_i(z)(x_i-z)(x_i-z)^\top\succeq0,
 \label{eq:remapping-covariance}\\
\text{and} \quad\operatorname{Cov}(Y)&=\operatorname{Cov}(Z)+\E[M_\Delta(Z)].\nonumber
\end{align}
Here, $M_\Delta(z)$ is the conditional covariance added at the point $z$.
If $f$ is twice continuously differentiable on each relevant closed
$d$-simplex, with a compatible extension to a neighborhood and
Hessian $\nabla^2 f$ satisfying $\|\nabla^2 f\|_{\mathrm{op}}\leq H$ for a
constant $H\geq0$, then
\begin{equation}
 |I_\Delta f(z)-f(z)|\leq \frac{H}{2}\operatorname{tr}M_\Delta(z).
 \label{eq:remapping-hessian}
\end{equation}
\end{lemma}
\begin{proof}
Put $\mu=\E Z$ and $\eta=Y-Z$. Normalization and linear precision give
\begin{align*}
 \E[Y\mid Z=z]&=\sum_i\psi_i(z)x_i=z,
 \quad\quad \E[\eta\mid Z]=0,\\
 \E[\eta\eta^\top\mid Z=z]
 &=\sum_i\psi_i(z)(x_i-z)(x_i-z)^\top=M_\Delta(z).
\end{align*}
For every $v\in\R^d$,
\[
 v^\top M_\Delta(z)v
 =\sum_i\psi_i(z)\langle v,x_i-z\rangle^2\geq0.
\]
Thus $M_\Delta(z)$ is positive semidefinite. Finite second moments
justify conditional expectation of the cross terms, which vanish since
$\E[\eta\mid Z]=0$. Consequently $\E Y=\mu$ and
\begin{equation*}
 \operatorname{Cov}(Y) =\E\bigl[(Z-\mu+\eta)(Z-\mu+\eta)^\top\bigr] =\operatorname{Cov}(Z)+\E[\eta\eta^\top] =\operatorname{Cov}(Z)+\E[M_\Delta(Z)].
\end{equation*}

For the interpolation estimate, fix a simplex containing $z$ and write
$d_i=x_i-z$ for its vertices with nonzero weights. Taylor's formula along
the segment from $z$ to $x_i$ gives
\begin{equation*}
 f(x_i)=f(z)+\langle\nabla f(z),d_i\rangle+R_i
 \quad\text{and}\quad
 R_i=\int_0^1(1-t)d_i^\top\nabla^2 f(z+td_i)d_i\,dt.
\end{equation*}
The Hessian bound implies $|R_i|\leq H\|d_i\|_2^2/2$.
Since $\sum_i\psi_i(z)=1$ and $\sum_i\psi_i(z)d_i=0$, the constant
and linear terms cancel in the interpolation error. Hence,
\begin{equation*}
 |I_\Delta f(z)-f(z)| =\Bigl|\sum_i\psi_i(z)R_i\Bigr| \leq\frac H2\sum_i\psi_i(z)\|d_i\|_2^2 =\frac H2\operatorname{tr}M_\Delta(z),
\end{equation*}
which proves \eqref{eq:remapping-hessian}.
\end{proof}

If cell diameters are at most $\Delta_{\mathrm{mesh}}$, the right-hand side of
\eqref{eq:remapping-hessian} is at most $H\Delta_{\mathrm{mesh}}^2/2$.
Thus $\Delta_{\mathrm{mesh}}^2/h\to0$ is sufficient for this smooth-test-function
error contribution, divided by the microstep, to vanish. 

\FloatBarrier
\clearpage
\section{Structured examples and explicit benchmark solvers}
\label{sec:method}
The general model and planners are defined in
Sections~\ref{sec:model} and~\ref{sec:main-method}. Here we instantiate
them on structured convex domains.
Sections~\ref{sec:structured-models}--\ref{sec:paired-model} give examples
in arbitrary finite dimension.
Sections~\ref{sec:triangle-prox}--\ref{sec:planning-interface} specialize
to the two-dimensional triangular shared-capacity benchmark, deriving
explicit local solvers and assembling its feedback policy.
Sections~\ref{sec:remapping-one-dimensional} and~\ref{sec:remapping-triangle}
then illustrate the general remapping analysis on a scalar grid and the
triangular benchmark.
Splitting approximations of SVIs and multivalued stochastic equations
have established antecedents \citep{asiminoaei1997,bernardin2003}.
\citet*{bossy2004} study a reflected-diffusion Euler approximation.
The present construction uses explicit maps for the selected geometry
inside a fixed-observation planning model. Related reflected-control
convergence results assume a $C^3$ boundary and Lipschitz drift
\citep{calzola2023}.

\subsection{Coupled-block example with arbitrary dimensions}
\label{sec:structured-models}
For a model with two coupled subsystems, let $d_1,d_2$ be arbitrary positive
integers, set $d=d_1+d_2$, and write $x=(x_1,x_2)\in\R^d$ with
$x_1\in\R^{d_1}$ and $x_2\in\R^{d_2}$. To describe an interaction,
fix a positive integer $d_{\mathrm{int}}$
and matrices $B_i\in\R^{d_{\mathrm{int}}\times d_i}$.
The vectors $B_1x_1$ and $B_2x_2$ represent quantities in a common
interaction space, such as velocities at connected interfaces.
For $\gamma,\kappa\geq0$, a finite convex potential is
\begin{equation}
 \psi(x_1,x_2)=\frac\gamma2
       \bigl(\|x_1\|_2^2+\|x_2\|_2^2\bigr)
       +\kappa\|B_1x_1-B_2x_2\|_1,
 \label{eq:unequal-block-potential}
\end{equation}
where $\|u\|_1=\sum_k|u_k|$.
The penalty compares the mapped quantities, so it is well-defined even
when the state blocks have different dimensions. Replacing this norm by
$\|\cdot\|_2$ also gives a finite convex interaction.
For resource weights $w_i\in(0,\infty)^{d_i}$ and capacity
$M_{\mathcal C}>0$, a shared-budget domain is
\begin{equation}
 \mathcal C=\Bigl\{(x_1,x_2)\in\R^{d_1+d_2}:
 x_1\geq0,\ x_2\geq0,\quad
 w_1^\top x_1+w_2^\top x_2\leq M_{\mathcal C}\Bigr\},
 \label{eq:unequal-block-domain}
\end{equation}
with vector inequalities interpreted componentwise. This domain is closed
and convex with nonempty interior. Together with
\eqref{eq:unequal-block-potential}, it satisfies the potential and domain
assumptions of Section~\ref{sec:model}. The general planning construction
applies under the stated drift, diffusion and cost assumptions.
General interaction matrices or a shared global budget can couple the
proximal minimization across all coordinates.

\subsection{Separable coordinate-pair example}
\label{sec:paired-model}
One structured subclass has $d_1=d_2=n_b$ with an integer $n_b\geq1$.
Pair coordinate $k$
of the first block with coordinate $k$ of the second. Thus $d=2n_b$.
Given capacities $M_k>0$, take
\begin{align}
 \mathcal C&=\Bigl\{(x_1,x_2):x_{1,k},x_{2,k}\geq0,\quad
              x_{1,k}+x_{2,k}\leq M_k,\ k=1,\ldots,n_b\Bigr\},
 \label{eq:feasible-set}\\
 \Phi(x)&=\frac\gamma2(\|x_1\|_2^2+\|x_2\|_2^2)
       +\sum_{k=1}^{n_b}\kappa_k|x_{1,k}-x_{2,k}|+I_{\mathcal C}(x),
 \qquad \kappa_k\geq0.
 \label{eq:adv-potential}
\end{align}
Define $\operatorname{Sign}(u)=\{1\}$ for $u>0$, $\{-1\}$ for $u<0$,
and $[-1,1]$ for $u=0$. With $\kappa=(\kappa_1,\ldots,\kappa_{n_b})$
and $\odot$ denoting coordinatewise multiplication, the interaction force is
\begin{equation}
 \mathcal F_{\mathrm{fr}}(x)
 =\Bigl\{(-\kappa\odot\zeta,\kappa\odot\zeta):
             \zeta_k\in\operatorname{Sign}(x_{1,k}-x_{2,k})\Bigr\}.
 \label{eq:coupled-friction-law}
\end{equation}
Each pair experiences equal and opposite resistance, with possible sticking
when its coordinates coincide. For velocity blocks this is a dry-friction
law. For other states it is a constitutive assumption.
The equal block dimensions and pairwise capacities are assumptions of
this explicit subclass. The general model also covers the unequal-sized
blocks and shared global budget of Section~\ref{sec:structured-models}.

\subsection{Joint proximal update for the triangular benchmark}
\label{sec:triangle-prox}
\begin{figure}[!t]\centering
\includegraphics[width=\linewidth]{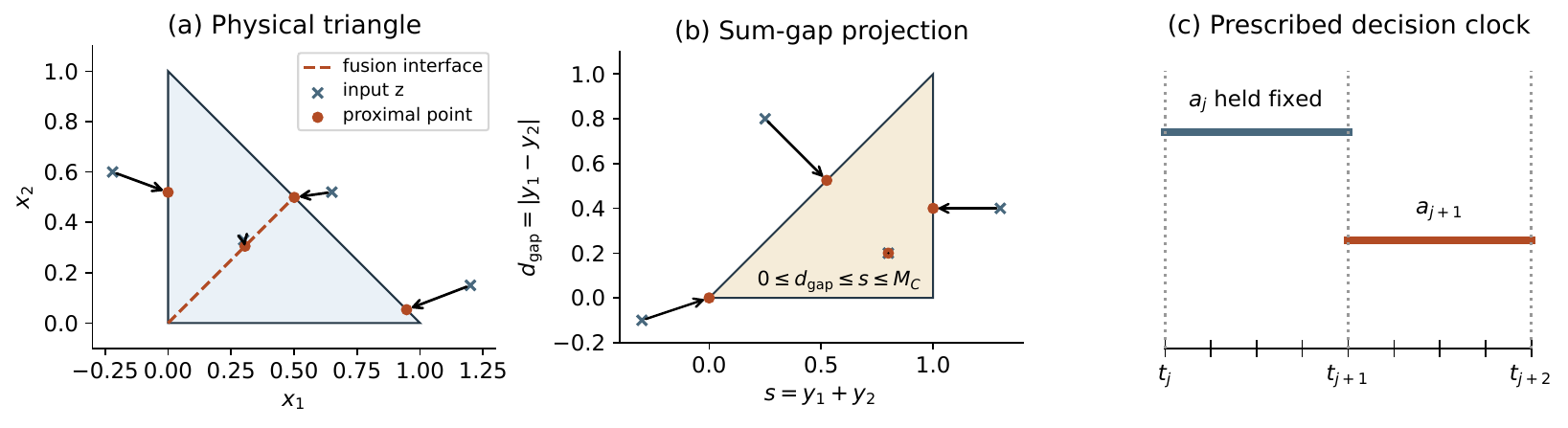}
\caption{Geometry of the joint proximal update and the prescribed observation
clock, illustrated with $M_{\mathcal C}=1$.
(a) The feasible triangle and fusion interface $x_1=x_2$; arrows map
inputs $z$ (crosses) to their proximal outputs (circles), illustrating
fusion and active state constraints.
(b) The projection onto $0\leq d_{\mathrm{gap}}\leq s\leq M_{\mathcal C}$ in sum--gap
coordinates $s=y_1+y_2$ and $d_{\mathrm{gap}}=|y_1-y_2|$ used to evaluate the proximal map
in \eqref{eq:adv-explicit}.
(c) Two consecutive decision intervals, each divided into four numerical
substeps. The actions $a_j$ and $a_{j+1}$ remain fixed on their respective
intervals.}
\label{fig:geometry}
\end{figure}

The following local solvers and policy implementation use $n_b=1$,
$d=2$, $M_1=M_{\mathcal C}$ and $\kappa_1=\kappa$ in the model of
Section~\ref{sec:paired-model}, with $b(x,a)=a$ and
$\Sigma(x,a)=\sigma\mathbb{I}_2$ for $\sigma\geq0$.
This is the triangular benchmark defined by
\eqref{eq:benchmark-domain}--\eqref{eq:benchmark-potential}.
For a step size $h>0$ and an input $z\in\R^2$, define the proximal map
(equivalently, the resolvent of $h\partial\Phi$) by
\[
 \prox_{h\Phi}(z)=\underset{y\in\R^2}{\operatorname{argmin}}
 \left\{\tfrac12\|y-z\|_2^2+h\Phi(y)\right\}
 =\underset{y\in \mathcal{C}}{\operatorname{argmin}}
 \left\{\tfrac12\|y-z\|_2^2+\tfrac{h\gamma}{2}\|y\|_2^2
                    +h\kappa|y_1-y_2|\right\}.
\]
The squared-distance term makes this objective strictly convex, so its
minimizer is unique. The $0$--$\infty$ indicator in $\Phi$ enforces $y\in \mathcal{C}$ exactly.
For $x\in \mathcal{C}$, $a\in\mathcal A$ and a standard Gaussian vector
$\xi\sim N(0,\mathbb{I}_2)$, the joint proximal Euler update is
\begin{equation}
 Z=x+ha+\sigma\sqrt h\,\xi
 \quad\text{and}\quad
 T_{h,\mathrm J}^a(x,\xi)=\prox_{h\Phi}(Z).
 \label{eq:adv-prox}
\end{equation}
Here $Z$ is the unconstrained control-and-noise proposal. For interval
construction, choose a positive integer $m$ and set $h=\delta/m$;
successive stochastic updates use independent Gaussian vectors while
holding $a$ fixed. Figure~\ref{fig:geometry}(a,b) illustrates the joint
proximal map in physical coordinates and the sum--gap projection used in
Proposition~\ref{prop:joint-resolvent}. Panel (c) distinguishes the
observation clock from the numerical substeps, across which the selected
action remains fixed.

Use $u_+=\max(u,0)$, $\operatorname{sign}(u)=u/|u|$ for $u\ne0$,
and $\operatorname{sign}(0)=0$. For real bounds $L\leq U$, define the
scalar clipping operator by
\begin{equation}
 \operatorname{clip}_{[L,U]}(u)=\min\bigl\{U,\max\{L,u\}\bigr\},
 \qquad u\in\R.
 \label{eq:scalar-clipping}
\end{equation}
This is the Euclidean projection onto $[L,U]$.

\begin{proposition}[Joint sum--gap resolvent]
\label{prop:joint-resolvent}
Assume $M_{\mathcal{C}}>0$, $h>0$, $\gamma\geq0$ and $\kappa\geq0$. For $z\in\R^2$,
let $c=1+h\gamma$, $e=\operatorname{sign}(z_1-z_2)$ and
\[
 s_0=(z_1+z_2)/c
 \quad\text{and}\quad d_{\mathrm{gap},0}=(|z_1-z_2|-2h\kappa)_+/c.
\]
If $s_0<d_{\mathrm{gap},0}$, replace both by $(s_0+d_{\mathrm{gap},0})/2$. Clip the resulting pair
coordinatewise to $[0,M_{\mathcal{C}}]$, obtaining $(s,d_{\mathrm{gap}})$. Then
\begin{equation}
 \prox_{h\Phi}(z)=\big((s+e d_{\mathrm{gap}})/2,(s-e d_{\mathrm{gap}})/2\big).
 \label{eq:adv-explicit}
\end{equation}
This point is feasible and is the unique minimizer of the constrained proximal objective.
\end{proposition}
\begin{proof}
Write $M=M_{\mathcal C}$ and let $\mathcal J_z(y)$ denote the
proximal objective on $\mathcal C$. First suppose $z_1\geq z_2$.
If $y_1<y_2$, exchanging the coordinates preserves feasibility, damping
and friction, while
\[
 \mathcal J_z(y_1,y_2)-\mathcal J_z(y_2,y_1)
 =(z_1-z_2)(y_2-y_1)\geq0.
\]
Thus a minimizer can be sought with $y_1\geq y_2$. Set
$s=y_1+y_2$ and $d_{\mathrm{gap}}=y_1-y_2$. The coordinate transformation and feasible
region are
\[
 y=\bigl((s+d_{\mathrm{gap}})/2,(s-d_{\mathrm{gap}})/2\bigr)
 \quad\text{and}\quad
 (s,d_{\mathrm{gap}})\in\Bigl\{(s,d_{\mathrm{gap}}):0\leq d_{\mathrm{gap}}\leq s\leq M\Bigr\}.
\]
For $\widetilde d_{\mathrm{gap}}=(|z_1-z_2|-2h\kappa)/c$, completing squares gives
\[
 \mathcal J_z(y)
 =\frac c4\bigl\{(s-s_0)^2+(d_{\mathrm{gap}}-\widetilde d_{\mathrm{gap}})^2\bigr\}+C_z,
\]
where $C_z$ is independent of $s,d_{\mathrm{gap}}$. If $\widetilde d_{\mathrm{gap}}<0$, the gap
term is minimized at $d_{\mathrm{gap}}=0$ for every feasible $s$. Replacing
$\widetilde d_{\mathrm{gap}}$ by $d_{\mathrm{gap},0}=\max(\widetilde d_{\mathrm{gap}},0)$ therefore preserves the
minimizer. We must project $(s_0,d_{\mathrm{gap},0})$ onto $0\leq d_{\mathrm{gap}}\leq s\leq M$.

Let $C_M(u)=\operatorname{clip}_{[0,M]}u$. If $s_0\geq d_{\mathrm{gap},0}$, the
box projection $(C_M(s_0),C_M(d_{\mathrm{gap},0}))$ respects the order because $C_M$
is nondecreasing. It consequently minimizes over the ordered subset too.
If $s_0<d_{\mathrm{gap},0}$, introduce $p=(s+d_{\mathrm{gap}})/2$ and $r=(s-d_{\mathrm{gap}})/2$, so that
$0\leq p\leq M$ and $0\leq r\leq\min(p,M-p)$. Then
\[
 (s-s_0)^2+(d_{\mathrm{gap}}-d_{\mathrm{gap},0})^2
 =2\left(p-\frac{s_0+d_{\mathrm{gap},0}}{2}\right)^2
  +2\left(r-\frac{s_0-d_{\mathrm{gap},0}}{2}\right)^2.
\]
The second square is minimized at $r=0$ for every feasible $p$, since
$(s_0-d_{\mathrm{gap},0})/2<0$. Minimizing the first square now yields
\[
 (s,d_{\mathrm{gap}})=
 \begin{cases}
 (C_M(s_0),C_M(d_{\mathrm{gap},0})),&s_0\geq d_{\mathrm{gap},0},\\
 \bigl(C_M((s_0+d_{\mathrm{gap},0})/2),C_M((s_0+d_{\mathrm{gap},0})/2)\bigr),&s_0<d_{\mathrm{gap},0}.
 \end{cases}
\]
This is precisely pooling followed by common-bound clipping. Restoring
the order of the original coordinates gives
\eqref{eq:adv-explicit}. When $z_1=z_2$, $d_{\mathrm{gap},0}=0$ and the construction
gives $d_{\mathrm{gap}}=0$, so the convention $e=0$ is consistent. The objective is
strictly convex because $c>0$, hence this feasible minimizer is unique.
Section~\ref{app:prox-kkt} gives the corresponding Karush--Kuhn--Tucker (KKT) verification.
\end{proof}
The pooling and resolvent ingredients are standard convex/isotonic operations
\citep{bauschke2017,best1990}. In particular, for $z,w\in\R^2$,
strong monotonicity gives
\begin{equation}
 \|\prox_{h\Phi}(z)-\prox_{h\Phi}(w)\|_2
 \leq(1+h\gamma)^{-1}\|z-w\|_2.
 \label{eq:adv-contract}
\end{equation}
Subtract the resolvent inclusions, pair with the difference of the proximal
points, and apply Cauchy--Schwarz to obtain \eqref{eq:adv-contract}.

\subsection{Reflected diffusion and splitting for the triangular benchmark}
\label{sec:triangle-split}
The diffusion-only part of the model is Brownian motion with normal
reflection on $\mathcal{C}$. For this triangular domain its endpoint distribution
can be generated by a folding map. For $z\in\R^2$, define
\[
 \foldscalar(z_i)=M_{\mathcal{C}}-| (z_i\bmod 2M_{\mathcal{C}})-M_{\mathcal{C}}|
 \quad\text{and}\quad u=(\foldscalar(z_1),\foldscalar(z_2)),
\]
where modulo takes values in $[0,2M_{\mathcal{C}})$ also for negative arguments, and set
\[
 F_{\mathcal{C}}(z)=\begin{cases}u,&u_1+u_2\leq M_{\mathcal{C}},\\
 (M_{\mathcal{C}}-u_2,M_{\mathcal{C}}-u_1),&u_1+u_2>M_{\mathcal{C}}.
 \end{cases}
\]
Write $\Delta_x=\partial_{x_1}^2+\partial_{x_2}^2$ for the Laplacian.
\begin{proposition}[Folded Neumann heat law]
For $x\in \mathcal{C}$, $F_{\mathcal{C}}(x+\sigma\sqrt h\,\xi)$ has the time-$h$ transition
law of normally reflected Brownian motion with generator
$(\sigma^2/2)\Delta_x$ on $\mathcal{C}$. Moreover, $F_{\mathcal{C}}:\R^2\to \mathcal{C}$ is 1-Lipschitz.
\label{prop:heat-fold}
\end{proposition}
\begin{proof}
Put $M=M_{\mathcal C}$, $S=[0,M]^2$ and
$B(z)=(\foldscalar(z_1),\foldscalar(z_2))$. For $\sigma>0$, define
\[
 \varphi_h(r)=(2\pi\sigma^2h)^{-1/2}\exp[-r^2/(2\sigma^2h)].
\] The preimages of the scalar folding map give
the density of $b(u+\sigma\sqrt h\,\xi_1)$ on $(0,M)$:
\[
 k_h(u,v)=\sum_{n\in\mathbb Z}
 \bigl\{\varphi_h(v-u+2nM)+\varphi_h(v+u+2nM)\bigr\}.
\]
This kernel solves the one-dimensional heat equation, has zero normal
derivative at $v=0,M$, and converges to the point mass at $u$ as
$h\downarrow0$. Independent coordinate folding therefore gives the
Neumann heat semigroup on the square, acting on bounded Borel functions $F$:
\[
 (S_hF)(x)=\E\bigl[F(B(x+\sigma\sqrt h\,\xi))\bigr],
 \qquad x\in S.
\]
Let $R(u)=(M-u_2,M-u_1)$, and define $Q(u)=u$ on $\mathcal C$
and $Q(u)=R(u)$ on $S\setminus\mathcal C$. Thus
$F_{\mathcal C}=Q\circ B$. The isometry $R$ preserves the square
and its Neumann boundary condition, so
\[
 S_h(F\circ R)=(S_hF)\circ R.
\]
For continuous $f$ on $\mathcal C$, its extension $Ef=f\circ Q$ is $R$-invariant.
The restricted semigroup has the Neumann energy form on the triangle.
Here $H^1(\mathcal C)$ denotes the functions with square-integrable
values and weak first derivatives. For $f,g\in H^1(\mathcal C)$,
reflection and change of variables give
\begin{equation*}
 \int_S(Ef)(Eg)\,du=2\int_{\mathcal C}fg\,du
 \quad\text{and}\quad
 \frac{\sigma^2}{2}\int_S\nabla(Ef)\cdot\nabla(Eg)\,du =2\frac{\sigma^2}{2}\int_{\mathcal C}\nabla f\cdot\nabla g\,du.
\end{equation*}
The same factor two in the inner product and energy leaves the generator
$(\sigma^2/2)\Delta_x$ with normal reflection on all three edges.
Consequently its transition semigroup $P_h^{\mathrm N}$ satisfies
\[
 P_h^{\mathrm N}f(x)=S_h(Ef)(x)
 =\E\bigl[f(F_{\mathcal C}(x+\sigma\sqrt h\,\xi))\bigr].
\]
The continuous versions of these semigroups agree for every
$x\in\mathcal C$, including boundary points. When $\sigma=0$, both
sides equal $f(x)$ because $F_{\mathcal C}(x)=x$ on $\mathcal C$.

Finally, $b$ is continuous and piecewise affine with slopes $\pm1$,
so $\|B(z)-B(w)\|_2\leq\|z-w\|_2$. In orthonormal coordinates
$\tau=(u_1-u_2)/\sqrt2$ and $\nu=(u_1+u_2-M)/\sqrt2$,
the map $Q$ sends $(\tau,\nu)$ to $(\tau,-|\nu|)$. Hence
\[
 \|Q(u)-Q(v)\|_2^2
 =|\tau_u-\tau_v|^2+\bigl||\nu_u|-|\nu_v|\bigr|^2
 \leq\|u-v\|_2^2.
\]
Composing these two bounds proves that $F_{\mathcal C}$ is 1-Lipschitz.
\end{proof}
The equality of endpoint laws uses right isosceles geometry, normal
reflection and isotropic covariance.
Define $D_h^a(x)=\prox_{h\Phi}(x+ha)$ as the implicit deterministic
update with action $a$. The coupled splitting update is
\begin{equation}
 T_{h,\mathrm S}^a(x,\xi)=D_{h/2}^a\!\left[
 F_{\mathcal{C}}\!\left(D_{h/2}^a(x)+\sigma\sqrt h\,\xi\right)\right].
 \label{eq:adv-split}
\end{equation}
This symmetric composition uses first-order implicit drift half-steps.
Symmetric splitting has classical antecedents \citep{strang1968}, and
earlier splitting approaches for SVIs are developed by
\citet{asiminoaei1997}. Below, $T_h^a$ denotes whichever of
$T_{h,\mathrm J}^a$ and $T_{h,\mathrm S}^a$ is being used.

\subsection{Policy construction for the triangular benchmark}
\label{sec:planning-interface}
The following steps instantiate Algorithm~\ref{alg:policy-planning}
for the triangular benchmark, with feasible set $\mathcal C$ and potential
$\Phi$ from \eqref{eq:benchmark-domain}--\eqref{eq:benchmark-potential}
and tracking costs $(\ell,g)$ from \eqref{eq:adv-cost}.
The inputs also specify the action menu $\mathcal A$, reference $r$,
observation interval $\delta$, state mesh, Gaussian quadrature and
substep count $m$, with $h=\delta/m$.
The output is a feedback policy $\widehat\pi$ constructed to minimize the
numerical-model episode cost in \eqref{eq:qvj-relations}.
\begin{enumerate}
\item Apply the joint map \eqref{eq:adv-prox}, evaluated by the explicit
resolvent \eqref{eq:adv-explicit}, or the split map \eqref{eq:adv-split}
at each state node, held action and Gaussian quadrature node.
Remap the resulting endpoints to the state mesh with nonnegative weights
to form the substep transition matrix in \eqref{eq:adv-kernel}.
\item Approximate the cost accumulated under that same action and compose
substeps over the full observation interval using
\eqref{eq:main-held-action-assembly}. The chronological composition rule
\eqref{eq:adv-compose} propagates both transitions and discounted costs.
This gives $\widehat P_j^a$ and $\widehat c_j^a$ at the physical decision clock.
\item Starting from $\widehat g$, compute the Bellman values backward
using \eqref{eq:rl-planning}. Select the minimizing action by
\eqref{eq:policy-construction}, using the interpolated action values
defined below and the fixed action ordering to resolve ties.
\item Deploy the held-action policy \eqref{eq:held-action-policy}:
at time $t_j$, apply $\widehat\pi_j(X_{t_j})$ until $t_{j+1}$.
The reported rollout experiments freeze both the supplied dynamics model
and the constructed policy.
\end{enumerate}
The model-based RL system could repeat this planning step after updating
its dynamics estimate. Here, policy-construction time measures the
complete numerical work in the first three steps, and the rollout cost
measures the resulting decisions under the specified evaluator. A
reduction in this time is a planning benefit.
Section~\ref{sec:error-analysis} gives the general theory relating the
supplied continuous model to its planning approximation.

Algorithm~\ref{alg:svi-planner} summarizes this benchmark implementation. Let
$x_1,\ldots,x_K$ be the mesh nodes and $\psi_l$ their nonnegative
barycentric basis functions, with $\sum_l\psi_l(x)=1$ on $\mathcal C$.
The Gaussian quadrature nodes $\xi_r$ have positive weights $\omega_r$
summing to one. For a nodal vector $v$, write
$\mathcal I v(x)=\sum_l\psi_l(x)v_l$. The matrix
$H^a=\widehat P_h^a$ is the substep transition matrix used above, and
$(H^a)^0=\mathbb{I}_K$ is the $K$-dimensional identity.
Bold symbols denote numerical arrays:
\[
 (\mathbf v_j)_i=\widehat V_j(x_i)
 \quad\text{and}\quad
 (\mathbf Q_j^a)_i=\widehat{\mathcal Q}_j(x_i,a).
\]
At an off-grid state,
\[
 \widehat V_j(x)=\min_a\mathcal I\mathbf Q_j^a(x).
\]
Interpolating the nodal minima $\mathcal I\mathbf v_j(x)$ generally gives
a different function. The matrices $\mathbf P^a$ and vectors
$\mathbf c_j^a$ store numerical held-action probabilities and costs.
In the algorithm, $D_s^a(x)=\prox_{s\Phi}(x+sa)$ for $s>0$.
The algorithm uses the coupled experiment's target held constant within
each decision interval and its trapezoidal cost rule; scalar cost and
action-reconstruction variants are specified in Section~\ref{sec:implementation}.

\begin{algorithm}[!htb]
\SetAlgoCaptionSeparator{:\ }

\caption{Joint (J) or Split (S) planning for the triangular shared-capacity benchmark}
\label{alg:svi-planner}

\smallskip
\textbf{Inputs.} Mesh nodes and basis functions $(x_i,\psi_i)_{i=1}^K$;
Gaussian quadrature $(\xi_r,\omega_r)$; dynamics $(\Phi,\sigma)$;
actions $\mathcal A$; costs $(\ell,g)$; horizon $N\delta$; substep count
$m$; discount rate $\beta$; and scheme $s\in\{\mathrm J,\mathrm S\}$.
\begin{enumerate}
\setlength{\itemsep}{3pt}
\setlength{\parskip}{0pt}
\item \textbf{Set the numerical clock.} Define $h=\delta/m$,
$q_h=e^{-\beta h}$ and $q=q_h^m$. Initialize the terminal value vector
$\mathbf v_N=(g(x_i))_{i=1}^K$.
\item \textbf{Construct feasible local transitions.} For each action
$a$, mesh node $x_i$ and quadrature node $\xi_r$, compute
\[
 y_{ir}^a=
 \begin{cases}
 \prox_{h\Phi}(x_i+ha+\sigma\sqrt h\,\xi_r),&s=\mathrm J,\\
 D_{h/2}^a\!\left[F_{\mathcal C}\bigl(D_{h/2}^a(x_i)+\sigma\sqrt h\,\xi_r\bigr)\right],
 &s=\mathrm S.
 \end{cases}
\]
Assemble, for all $i,l$,
\[
 H^a_{il}=\sum_r\omega_r\psi_l(y_{ir}^a).
\]
\item \textbf{Compose held-action transitions and costs.} For each
$a$, form $\mathbf P^a=(H^a)^m$. For every decision index $j$, define
\[
 L_j^a=(\ell(t_j,x_i,a))_{i=1}^K,\quad
 b_j^a=\tfrac h2(L_j^a+q_hH^aL_j^a)
 \quad\text{and}\quad
 \mathbf c_j^a=\sum_{k=0}^{m-1}q_h^k(H^a)^k b_j^a.
\]
The action and interval target remain fixed throughout this composition.
\item \textbf{Solve the Bellman recursion.} For $j=N-1,\ldots,0$,
compute the action-value vectors and nodal values:
\[
 \mathbf Q_j^a=\mathbf c_j^a+q\mathbf P^a\mathbf v_{j+1}
 \quad\text{and}\quad
 (\mathbf v_j)_i=\min_{a\in\mathcal A}(\mathbf Q_j^a)_i.
\]
\item \textbf{Construct the feedback policy.} Define
\[
 \widehat\pi_j(x)=\arg\min_{a\in\mathcal A}\mathcal I\mathbf Q_j^a(x),
\]
using a fixed action ordering to break ties.
\item \textbf{Observe and act.} At time $t_j$, observe $X_{t_j}$,
select $a=\widehat\pi_j(X_{t_j})$, and hold this action until $t_{j+1}$.
\end{enumerate}
\textbf{Outputs.} Nodal action-value vectors $\mathbf Q_j^a$, value vectors $\mathbf v_j$,
and the deployed feedback policy $(\widehat\pi_j)_{j=0}^{N-1}$.
\par\smallskip
\end{algorithm}

The numerical scheme reuses action-dependent transitions across decision
intervals and applies
the sparse storage and row-compression rules in
Section~\ref{sec:implementation}.

\subsection{One-dimensional example: fixed-mesh time refinement}
\label{sec:remapping-one-dimensional}
The general remapping identities of Section~\ref{sec:remapping-analysis}
can be made explicit in a scalar example.
Consider the local mechanism on an unbounded one-dimensional uniform grid,
before boundary corrections. Let $\xi\sim N(0,1)$ be a scalar standard
normal variable and $Z=x+\sigma\sqrt h\,\xi$ the update from a grid
node $x$. Take $\sigma>0$, let $\Delta>0$ be the spacing, and write
$u=Z-x$ for the displacement. On $|u|\leq\Delta$, nearest-neighbor
linear remapping gives $\E[(Y-x)^2\mid Z]=\Delta|u|$.
For standard Gaussian $\xi$, the contribution outside this event is exponentially
small as $h\downarrow0$ with fixed $\Delta>0$, hence
\begin{equation}
 \E[(Y-x)^2]\sim\Delta\sigma\sqrt{2h/\pi}
 \quad\text{and}\quad
 \frac{\E[(Y-x)^2]}h\sim\sigma\Delta\sqrt{\frac{2}{\pi h}}.
 \label{eq:remapping-small-step}
\end{equation}

For a fixed finite quadrature with scalar nodes $\xi_r$ and weights
$w_r\geq0$ satisfying $\sum_r w_r=1$, replace the Gaussian increment by
the discrete draw $\xi=\xi_r$ with probability $w_r$. Define
$K_\xi=\sum_r w_r|\xi_r|$ and $\mu_\xi=\sum_r w_r\xi_r$.
Once $|\sigma\sqrt h\,\xi_r|\leq\Delta$ for every node, the exact
identities are
\begin{align}
 \E[Y-x]=\sigma\sqrt h\,\mu_\xi,&
 \quad\quad
 \E[(Y-x)^2]=\Delta\sigma\sqrt h\,K_\xi,\nonumber\\
 \frac{\operatorname{Var}(Y)}h
 &=\frac{\Delta\sigma K_\xi}{\sqrt h}-\sigma^2\mu_\xi^2.
 \label{eq:remapping-quadrature-variance}
\end{align}
Thus the variance rate diverges for $K_\xi>0$; centering
$\mu_\xi=0$ identifies it with the displayed second-moment rate.
The one-node rule $w_1=1$, $\xi_1=0$ has $K_\xi=0$ and zero variance at
every step size. The Gaussian tail asymptotic in
\eqref{eq:remapping-small-step} uses an additional analytic argument.
This mechanism motivates joint refinement of $h$ and the spatial mesh.

\subsection{Triangular benchmark: fusion-line alignment}
\label{sec:remapping-triangle}
For the benchmark in \eqref{eq:benchmark-domain}--\eqref{eq:benchmark-potential},
let $\Delta>0$ be the triangular lattice spacing.
The fusion line is the set $x_1=x_2$, where the interaction potential is
nondifferentiable when $\kappa>0$. Choose a nonnegative integer $i$ such that the complete
square $[i\Delta,(i+1)\Delta]^2$ lies in $\mathcal{C}$, and parameterize its fusion-line
segment by $z=((i+t)\Delta,(i+t)\Delta)$, $0\leq t\leq1$.
The descending-diagonal triangulation used by the original scheme satisfies
\begin{equation}
 \E[Y_1-Y_2\mid Z=z]=0
 \quad\text{and}\quad
 \E[(Y_1-Y_2)^2\mid Z=z]=2\Delta^2\min(t,1-t).
 \label{eq:remapping-fusion-gap}
\end{equation}
For $t\leq1/2$ the weights are $(1-2t,t,t)$ at gap values
$(0,\Delta,-\Delta)$; for $t\geq1/2$ each off-diagonal weight is $1-t$.
An ascending diagonal along the fusion line instead uses only zero-gap
nodes for such points. On the triangular grids used here, with an odd
number $n$ of grid points along each coordinate axis, changing
only the complete squares intersected by $x_1=x_2$ preserves the feasible
node set and places the fusion--capacity intersection at a node. The final
capacity triangles remain unchanged. This removes conditional gap variance
on the line, while generally redistributing the added covariance.

\FloatBarrier
\clearpage
\section{Benchmark implementations and evaluation protocol}
\label{sec:solvers}
This section specifies the meshes, transition assembly and scalar flow
formulas used in the experiments, followed by the comparison protocol.
These choices instantiate the general
planners of Section~\ref{sec:main-method} on the stated benchmark models.

\subsection{Transition assembly, costs, and deployment}
\label{sec:implementation}
\subsubsection{Positive mesh remapping and numerical tolerances}
Fix an integer $n\geq2$ and write $\Delta=M_{\mathcal{C}}/(n-1)$ for the lattice
spacing. The coupled SVI grid contains $x_{ij}=M_{\mathcal{C}}(i,j)/(n-1)$ for
$i,j\geq0$, $i+j\leq n-1$, so $n$ counts endpoint-inclusive nodes on
each coordinate axis and the total is $n(n+1)/2$. Each complete lattice
square is split along its descending diagonal. Within a square with lower
corner $x_{ij}$, write the evaluation point as
$x=\Delta(i+u,j+v)$, with $u,v\in[0,1]$. The lower triangle
has weights $(1-u-v,u,v)$ at
$(i,j),(i+1,j),(i,j+1)$; if $u+v>1$ and the upper triangle is physical,
its weights are $(u+v-1,1-v,1-u)$ at
$(i+1,j+1),(i+1,j),(i,j+1)$. The physical sloping boundary is a mesh edge.

Choose a positive integer $q_{\mathrm{GH}}$, the number of Gauss--Hermite
(GH) quadrature nodes per coordinate. Write $z_r$ and $w_r$,
$r=1,\ldots,q_{\mathrm{GH}}$, for the nodes and weights of the
one-dimensional rule associated with the weight $e^{-z^2}$.
The corresponding standard-normal rule uses nodes $\sqrt2z_r$ and weights
$w_r/\sqrt\pi$ in each coordinate. Its two-dimensional tensor product
has $q_{\mathrm{GH}}^2$ nodes. The tensor weights are normalized again in
floating point. Reindex the tensor-product Gaussian nodes as
$\xi_r\in\R^2$ and their positive normalized weights as $\omega_r$,
with $r=1,\ldots,q_{\mathrm{GH}}^2$.
For assembly, use a single index $i$ to enumerate all state nodes $x_i$;
$\psi_l$ is the nonnegative piecewise-affine basis function associated
with node $x_l$. The microstep transition matrix is
\begin{equation}
 [\widehat P_h^a]_{il}=\sum_r\omega_r
 \psi_l(T_h^a(x_i,\xi_r)).
 \label{eq:adv-kernel}
\end{equation}
States outside $\mathcal{C}$ by more than $5\times10^{-12}\max(1,M_{\mathcal{C}})$ are
rejected. Smaller negative coordinate errors are clipped to zero and an
excess total is rescaled to $M_{\mathcal{C}}$. Negative barycentric roundoff weights
are clipped to zero, then normalized; an index outside the triangle is
allowed only with weight at most $10^{-10}$ and is reassigned to a valid
zero-weight placeholder. 

\subsubsection{Held-target rewards and chronological composition}
Matrices act on column value vectors $v$, so $Pv$ is a vector of conditional
expectations under the stochastic transition matrix $P$. Let $b$ be the
vector of expected discounted costs accumulated during an interval and
$q$ its discount factor. An interval operator $(P,b,q)$ maps a terminal value to
$b+qPv$. If the left interval occurs first and the right interval second,
\begin{equation}
 (P_L,b_L,q_L)\circ(P_R,b_R,q_R)=
 (P_LP_R,b_L+q_LP_Lb_R,q_Lq_R).
 \label{eq:adv-compose}
\end{equation}
For the coupled SVI construction, let $\ell^a$ be the vector of running
costs evaluated at the state nodes under action $a$ and the target held
over the current decision interval. With a constant target during a microstep,
\[
 b_h^a=\frac h2(\ell^a+q_h\widehat P_h^a\ell^a)
 \quad\text{and}\quad q_h=e^{-\beta h}.
\]
The same interval target is used at both trapezoidal
endpoints. Reference switches occur at decision times; the next interval
uses its new target, and the terminal loss uses its separately specified
terminal target. The scalar proximal builder instead uses
the left-endpoint rule $h\ell^a$, while the EMPS split uses the
deterministic-half-flow moment rule in Section~\ref{app:scalar-flow}.

For $m\geq1$ identical held-action microsteps, let $\mathbb{I}$ denote the identity
matrix and $0$ the zero cost vector. Binary composition works for
every positive integer:
\begin{enumerate}
\item Set $R=(\mathbb{I},0,1)$, $B=(\widehat P_h^a,b_h^a,q_h)$ and $k=m$.
\item If $k$ is odd, replace $R$ by $R\circ B$.
\item Replace $k$ by $\lfloor k/2\rfloor$; if $k>0$, replace $B$ by
$B\circ B$ with the stated pruning and error propagation, and return to
step 2. Return $R$ when $k=0$.
\end{enumerate}
For example $m=5$ composes one step followed by four steps. If costs vary
within an interval, construct the time-indexed cost pairs and compose them
chronologically. The
reported experiments use interval-held targets, so reusable transitions and
integrated moment columns can be shared across decision times; reward
coefficients change with the target. 

\subsubsection{Scalar flows, Gaussian integration, and artificial boundaries}
For the scalar models, the potential is
\[
 \Phi(x)=\gamma x^2/2+\kappa|x|+I_{\mathcal{C}}(x),
\]
with $\mathcal{C}=\R$ or a physical reflecting interval. Write
\[
 \Pi_{\mathcal{C}}(z)=\arg\min_{y\in \mathcal{C}}|y-z|^2
\]
for Euclidean projection. The scalar proximal map is
\[
 \prox_{h\Phi}(z)=\Pi_{\mathcal{C}}\left[
 \frac{\operatorname{sign}(z)(|z|-h\kappa)_+}{1+h\gamma}\right],
\]
Scalar splitting uses the
exact piecewise-affine autonomous drift flow in
Section~\ref{app:scalar-flow}.
The pullbacks of linear interpolation hats under that flow are piecewise
affine. Their Gaussian expectations follow from the normal CDF and the first
truncated-normal moment.

On a physical interval $[-B,B]$ with $B>0$, the heat image means for a first-half-flow
mean $\mu$ are $\mu-4kB$ and $-\mu-2B-4kB$, with $-K\leq k\leq K$,
$K=\max(1,\lceil9\sigma\sqrt h/(4B)\rceil)$. Their preimages cover
$[-(4K+3)B,(4K+1)B]$; uniformly for $\mu\in[-B,B]$, omitted-image
probability is at most $2\mathsf\Phi(-4KB/(\sigma\sqrt h))$.
For each image, only hat intervals intersecting nine standard deviations
around its mean are integrated; omitted continuous mass per image is at
most $2\mathsf\Phi(-9)$. Here $\mathsf\Phi$ denotes the standard-normal
CDF. Summing these bounds over retained images and adding omitted-image mass
gives the conservative probability budget
\[
 (4K+2)\,2\mathsf\Phi(-9)+2\mathsf\Phi(-4KB/(\sigma\sqrt h))
\]
before renormalization. Near-duplicate
pullback breakpoints are merged within $32$ machine epsilons times the state
scale. These diagnostics quantify truncation and roundoff.

For nominally unbounded scalar models, the three numerical boundary treatments
are different. Proximal construction clips the proximal endpoint to the
tabulated interval and includes its endpoint and zero atoms explicitly.
Split uses free Gaussian heat and extends the final state interpolant
constantly outside its endpoint preimages; escaped tail probability is
assigned to endpoint nodes. The FV-DP reference has zero exterior
flux, hence is an artificially reflected finite-state model. These are
numerical truncation rules for the unbounded SVI. During rollout, states
evolve on $\R$, and scalar state interpolation extends the endpoint policy
value constantly outside the tabulated interval. The scalar
proximal kernel uses the same nine-standard-deviation continuous-tail
cutoff, with endpoint atoms retained. The zero-noise deterministic flow
formulas are defined separately. 

\subsubsection{The actual deployed action}
\label{sec:actual-deployed-action}
Write $\mathcal A_{\mathrm{opt}}$ for a uniform optimization grid with spacing
$\Delta a$, and $\mathcal A_{\mathrm{dep}}$ for the common 81-action scalar
deployment grid. At a fixed decision time and state node, let $Q_i$ denote
the Bellman action value for the $i$th member $a_i$ of $\mathcal A_{\mathrm{opt}}$.
Select the first minimizing action.
For an interior minimizing index $i$ and
$c_Q=Q_{i-1}-2Q_i+Q_{i+1}>10^{-14}$, use the clipping operator
\eqref{eq:scalar-clipping} with $L=-\Delta a/2$ and $U=\Delta a/2$ to form
\[
 a_{\mathrm{par}}=a_i+\operatorname{clip}_{[-\Delta a/2,\Delta a/2]}
 \left[\frac{\Delta a}{2}\frac{Q_{i-1}-Q_{i+1}}{c_Q}\right].
\]
At an endpoint minimizer, or a flat/nonconvex parabola, keep $a_i$.
An out-of-bracket vertex is therefore clipped to the indicated half-spacing
bracket. Reconstruct at nodes first, then linearly interpolate this action
table in state, then quantize to the nearest member of
$\mathcal A_{\mathrm{dep}}$. The original scalar construction selects the
larger action at an exact midpoint tie. In EMPS, construction-time reference
evaluation uses this upper-tie rule, while rollout and proportional feedback
select the smaller action. Outside the state grid, use the nearest endpoint
table value. Without parabolic
reconstruction the same interpolation/quantization is applied to selected
coarse actions; the nearest-selector variant instead uses nearest state
cells.

Reconstructed candidates are quantized and deployed. The finite-reference optimum minimizes over all 81 deployment
actions at the fixed clock, and evaluates the actual reconstructed policies.
Coupled policies have nine common actions: interpolate each stored action-value
surface first and take its first argmin. SVI uses its stated descending-diagonal
triangulation; aligned FV-DP uses Delaunay interpolation in sum--gap coordinates.

\subsubsection{Common action model and reconstruction residual}
\label{sec:deployment-model}
For the EMPS error analysis, associate each frozen planner with a
numerical model on its full deployment grid. Let
\[
 \mathcal A_{\mathrm{opt}}=\bigl\{u_i=-A+i\Delta a:i=0,\ldots,20\bigr\},
 \qquad \Delta a=\frac{2A}{20},
\]
\[
 \mathcal A_{\mathrm{dep}}=\bigl\{-A+k\Delta a_{\mathrm{dep}}:
 k=0,\ldots,80\bigr\},
 \qquad \Delta a_{\mathrm{dep}}=\frac{\Delta a}{4}.
\]
Write $x_0<\cdots<x_L$ for the planner's state nodes, with
$x_0\leq0\leq x_L$. Let $\lambda_\ell(x)$ be their nonnegative,
piecewise-linear interpolation weights, extended constantly at the two
endpoints, so $\sum_\ell\lambda_\ell(x)=1$.
For $a\in[u_i,u_{i+1}]$, set
$\vartheta_i(a)=(u_{i+1}-a)/\Delta a$ and
$\vartheta_{i+1}(a)=(a-u_i)/\Delta a$, with all other action weights
zero. At a coarse action, its weight is one.
Let $p_{j,\ell i m}$ be the stored probability of endpoint $x_m$ and
$c_{j,\ell i}$ the stored interval cost from $x_\ell$ under $u_i$.
Define, for every $x\in\R$ and $a\in\mathcal A_{\mathrm{dep}}$,
\begin{equation}
 \begin{aligned}
 \widehat P_j^a(x,\{x_m\})
 =\sum_{\ell,i}\lambda_\ell(x)\vartheta_i(a)p_{j,\ell i m},\qquad
 \widehat c_j^a(x)
 =\sum_{\ell,i}\lambda_\ell(x)\vartheta_i(a)c_{j,\ell i}.
 \end{aligned}
 \label{eq:deployment-model-extension}
\end{equation}
This is a stochastic kernel with the same finite state support. It
extends the numerical model used in Theorem~\ref{thm:policy-error};
the physical model still holds the chosen action $a$ fixed.

Let $v_{j,\ell}$ be the nodal values from the original coarse-action
Bellman recursion, with the prescribed terminal values, and write
\[
 Q_{j,\ell i}=c_{j,\ell i}
       +q\sum_m p_{j,\ell i m}v_{j+1,m},
 \qquad v_{j,\ell}=\min_i Q_{j,\ell i}.
\]
The extended model has action values and optimal values
\begin{equation}
 \widehat{\mathcal Q}_j(x,a)
 =\sum_{\ell,i}\lambda_\ell(x)\vartheta_i(a)Q_{j,\ell i},
 \qquad
 \widehat V_j(x)=\min_i\sum_\ell\lambda_\ell(x)Q_{j,\ell i}.
 \label{eq:deployment-action-values}
\end{equation}
Every fine-action value is a convex combination of two coarse-action
values, and every coarse action belongs to the deployment grid. Hence
minimizing over either action grid gives the same minimum. Backward
induction shows $\widehat V_j(x_\ell)=v_{j,\ell}$ and proves that
\eqref{eq:deployment-action-values} is the Bellman solution of
\eqref{eq:deployment-model-extension}. At off-grid states, this definition
minimizes the interpolated action values, as required by
\eqref{eq:rl-planning}. Interpolating the nodal minima alone can give a
different function.

Write $i_{j,\ell}$ for the selected coarse minimizer and
$\bar a_{j,\ell}$ for its parabolically reconstructed command from
Section~\ref{sec:actual-deployed-action}. The clipping rule guarantees
\[
 |\bar a_{j,\ell}-u_{i_{j,\ell}}|\leq\frac{\Delta a}{2}.
\]
With $\mathcal R_{\mathrm{dep}}$ denoting nearest-action quantization
using the evaluator's stated tie rule, the actual policy is
\begin{equation}
 \widehat\pi_j(x)=\mathcal R_{\mathrm{dep}}\biggl(
       \sum_\ell\lambda_\ell(x)\bar a_{j,\ell}\biggr).
 \label{eq:reconstructed-policy}
\end{equation}
Its numerical greedy residual is therefore explicitly defined by
\begin{equation}
 \eta_j(x)=\widehat{\mathcal Q}_j(x,\widehat\pi_j(x))
             -\min_i\sum_\ell\lambda_\ell(x)Q_{j,\ell i}\geq0.
 \label{eq:reconstruction-residual}
\end{equation}

A conservative residual bound uses finite differences of the stored
arrays. Define
\[
 L_{a,j}=\max_{\ell,i<20}
 \frac{|Q_{j,\ell,i+1}-Q_{j,\ell i}|}{\Delta a},
 \qquad
 L_{x,j}=\max_{\ell<L,i}
 \frac{|Q_{j,\ell+1,i}-Q_{j,\ell i}|}{x_{\ell+1}-x_\ell},
\]
\[
 h_x=\max_{\ell<L}(x_{\ell+1}-x_\ell),
 \qquad
 D_{a,j}=\max_{\ell<L}|\bar a_{j,\ell+1}-\bar a_{j,\ell}|.
\]
For $w(x)=1+x^4$, a valid constant in Theorem~\ref{thm:policy-error} is
\begin{equation}
 \zeta_j^{\mathrm{bd}}
 =L_{x,j}h_x+L_{a,j}\left(\frac{5\Delta a}{8}
                                +\frac{D_{a,j}}{2}\right),
 \qquad 0\leq\eta_j(x)\leq\zeta_j^{\mathrm{bd}}w(x).
 \label{eq:deployment-residual-bound}
\end{equation}
For the reported EMPS configurations, $\Delta a=A/10$,
$\Delta a_{\mathrm{dep}}=A/40$, and $5\Delta a/8\approx1.8359$.
The state spacing is $h_x=0.02$ for Joint and Split and $h_x=4/401$
for FV-DP. The bound uses the exact spacings.
To prove the bound, choose the nearer node $x_\ell$ of the cell containing
$x$. State interpolation moves the reconstructed command by at most
$D_{a,j}/2$, and quantization moves it by at most
$\Delta a_{\mathrm{dep}}/2=\Delta a/8$. Thus
\[
 |\widehat\pi_j(x)-u_{i_{j,\ell}}|
 \leq\frac{5\Delta a}{8}+\frac{D_{a,j}}2.
\]
Both $\widehat{\mathcal Q}_j(\cdot,a)$ and $\widehat V_j$ are
$L_{x,j}$-Lipschitz, and the action-value function is
$L_{a,j}$-Lipschitz in action. Since
$\widehat{\mathcal Q}_j(x_\ell,u_{i_{j,\ell}})=\widehat V_j(x_\ell)$,
\[
 \eta_j(x)\leq2L_{x,j}|x-x_\ell|
       +L_{a,j}|\widehat\pi_j(x)-u_{i_{j,\ell}}|
 \leq\zeta_j^{\mathrm{bd}}.
\]
Outside the grid, constant extension eliminates the state term, and
$w\geq1$ gives \eqref{eq:deployment-residual-bound} everywhere.
This bound accounts for discontinuous changes in the selected coarse
minimizer through $D_{a,j}$.

A tighter choice is the exact weighted supremum
\[
 \zeta_j^\star=\sup_{x\in\R}\frac{\eta_j(x)}{1+x^4}
 \leq\zeta_j^{\mathrm{bd}}.
\]
It has a finite evaluation procedure. Split each state cell at the
points where its affine reconstructed command crosses a midpoint of two
deployment actions. If the command is identically a midpoint, apply the
specified tie rule throughout that cell. On each resulting open interval, the deployed action
$a$ is constant and, for each coarse action $u_i$,
\[
 \widehat{\mathcal Q}_j(x,a)-\widehat{\mathcal Q}_j(x,u_i)
 =\alpha_i x+\beta_i,
 \qquad
 \eta_j(x)=\max_i(\alpha_i x+\beta_i).
\]
The maximum of each ratio $(\alpha_i x+\beta_i)/(1+x^4)$ occurs
at a one-sided endpoint limit or an interior real root of
\[
 \alpha_i-4\beta_i x^3-3\alpha_i x^4=0.
\]
Evaluate these candidates and the actual quantizer-tie values, taking
the maximum over cells and coarse actions. For an identically zero
numerator, endpoint evaluation suffices. The exterior residual is
constant and its weighted supremum occurs at the adjacent grid endpoint,
because the grid contains zero. Thus the calculation also covers states
outside the grid and jumps at quantization thresholds.

Either $\zeta_j^{\mathrm{bd}}$ or $\zeta_j^\star$ can be inserted into
Theorem~\ref{thm:policy-error}. These formulas specify residuals from the
original action-value and reconstructed-command arrays for each planner.
The reported experiment tables do not contain these arrays, so no
numerically evaluated residual is inferred from their rollout costs.

\subsection{The fitted finite-volume dynamic programming comparator}
\label{sec:fv-comparator}
Consider $n$ scalar cells on $[-B,B]$, where $B>0$, with centers
$x_i=-B+(i+\frac12)\Delta x$, $i=0,\ldots,n-1$, and width
$\Delta x=2B/n$. For a fixed action $a$, let $Q$ be the row generator
of the approximating continuous-time Markov chain, let $D=\sigma^2/2>0$, and set
$U_i=\gamma x_i^2/2+\kappa|x_i|-ax_i$. The two rates across an interior
face are
\begin{equation}
 \begin{aligned}
 Q_{i,i+1}=\frac{D}{\Delta x^2}\mathcal B((U_{i+1}-U_i)/D),&
 \quad\quad
 Q_{i+1,i}=\frac{D}{\Delta x^2}\mathcal B((U_i-U_{i+1})/D),\\
 \mathcal B(z)&=\frac z{e^z-1}
 \quad\text{and}\quad\mathcal B(0)=1.
\end{aligned}
 \label{eq:fv-rates}
\end{equation}
The diagonal is minus the outgoing sum; exterior faces have zero flux.
Both faces adjacent to the friction kink remain active. Since
$\mathcal B(-z)=e^z\mathcal B(z)$, detailed balance holds with stationary cell masses
$\pi_i\propto\Delta x\exp(-U_i/D)$. The common cell width cancels in
normalization. This fitted equilibrium-preserving construction is related
to established drift--diffusion discretizations \citep{chang1970}; the rate
formula specifies the implementation more precisely than its method name.

For the coupled comparator use $s=x_1+x_2$ and the signed gap
$\signedgap=x_1-x_2$.
The nonnegative gap used in the proximal construction is
$d_{\mathrm{gap}}=|\signedgap|$.
For a twice differentiable test function $f(s,\signedgap)$,
write $f_1,f_2,f_{11},f_{22}$ for its first and second partial derivatives
with respect to the two arguments. The interior
generator $\mathcal L^a$ under fixed action $a$ is
\begin{equation*}
 \mathcal L^af=(a_1+a_2-\gamma s)f_1 +(a_1-a_2-\gamma \signedgap-2\kappa\operatorname{sign}(\signedgap))f_2 +\sigma^2(f_{11}+f_{22}).
\end{equation*}
The transformed noise components are independent with scale $\sqrt2\sigma$,
the domain is $0\leq s\leq M_{\mathcal{C}}$, $|\signedgap|\leq s$, and physical area is
$\frac12\,\mathrm{d}s\,\mathrm{d}\signedgap$. Let
\[
 \widetilde U_a(s,\signedgap)=\tfrac\gamma2(s^2+\signedgap^2)+2\kappa|\signedgap|
 -(a_1+a_2)s-(a_1-a_2)\signedgap.
\]
It is twice the physical potential, and the transformed diffusivity is
$D_{\mathrm{sg}}=\sigma^2$. Nodes $(i\Delta,j\Delta)$ have
$0\leq i<n$, $-i\leq j\leq i$, $\Delta=M_{\mathcal{C}}/(n-1)$.
Thus there are $\sum_{i=0}^{n-1}(2i+1)=n^2$ active dual cells.
Their transformed areas are $\Delta^2$ internally, $\Delta^2/2$ on a
single straight wall, $\Delta^2/4$ at the origin and $\Delta^2/8$ at the
two capped corners. They sum to $M_{\mathcal{C}}^2$; physical area is $M_{\mathcal{C}}^2/2$.
Let $\widetilde U_i$ denote $\widetilde U_a$ evaluated at cell $i$ and
$\pi_i$ its normalized stationary mass. For neighboring cells with shared
face length $L_{ij}$ and transformed area $v_i$,
\begin{equation*}
 Q_{ij}=\frac{D_{\mathrm{sg}}L_{ij}}{\Delta v_i} \mathcal B((\widetilde U_j-\widetilde U_i)/D_{\mathrm{sg}})
 \quad\text{and}\quad
 \pi_i\propto v_i e^{-\widetilde U_i/D_{\mathrm{sg}}}.
\end{equation*}
Faces are clipped exactly to $|\signedgap|\leq s\leq M_{\mathcal{C}}$; exterior faces have zero
flux. Edges crossing or adjoining $\signedgap=0$ use the same potential-difference
formula. The Jacobian cancels
in normalized masses and rates. At resolution $n=65$, the FV-DP mesh has
$n^2=4{,}225$ active states.

\subsubsection{Uniformization and discounted rewards}
Let $\mathbb{I}$ be the identity matrix of the same size as $Q$. Choose a
uniformization rate $\rho>0$ satisfying $\rho\geq\max_i(-Q_{ii})$,
and define the stochastic matrix $R=\mathbb{I}+Q/\rho$. Then
\begin{equation}
 e^{\delta Q}=e^{-\rho\delta}\sum_{k=0}^\infty
 \frac{(\rho\delta)^k}{k!}R^k.
 \label{eq:uniformization}
\end{equation}
For a positive duration $\tau$, let $H$ be a matrix whose columns are
running features evaluated at the state nodes. If $Q=0$, the semigroup
is $\mathbb{I}$ and its integrated feature matrix has the
degenerate limit
\begin{align*}
\int_0^\tau e^{(Q-\beta\mathbb{I})t}H\,dt=H_\beta(\tau)H,\qquad
H_\beta(\tau)=\begin{cases}(1-e^{-\beta\tau})/\beta,&\beta>0,\\ \tau,&\beta=0.\end{cases}
\end{align*}
This limit avoids division by zero when $\rho=\beta=0$.
The benchmark generator has positive noise. Uniformization/randomization is classical
\citep{gross1984}, and positive finite-state control models fit the
Markov-chain approximation framework \citep{kushner2001}.
The scalar implementation chooses a nonnegative integer $r$ and a short duration $\tau=\delta/2^r$
with $(\rho+\beta)\tau\leq0.5$, truncates the Poisson series when its
tail at $(\rho+\beta)\tau$ is at most $10^{-16}$, normalizes the retained
transition mixture and doubles using \eqref{eq:adv-compose}. Entries below
$10^{-14}$ are pruned at each doubling. Negative stored probabilities
below $-10^{-14}$ are rejected; smaller negative roundoff values are clipped.
For scalar quadratic costs, the columns of $H$ are the nodal values of
$1$, $x$ and $x^2$. For $\alpha>0$ and $z\geq0$, define the gamma
and lower incomplete gamma functions by
\[
 \Gamma(\alpha)=\int_0^\infty u^{\alpha-1}e^{-u}\,du
 \quad\text{and}\quad
 \gamma(\alpha,z)=\int_0^z u^{\alpha-1}e^{-u}\,du.
\]
The ratio $\gamma(\alpha,z)/\Gamma(\alpha)$ is the regularized lower
incomplete gamma function. The discounted feature integrals are
\[
 \int_0^\tau e^{(Q-\beta\mathbb{I})t}H\,dt
 =\sum_{k=0}^\infty
 \frac{(\rho/(\rho+\beta))^k\,\gamma(k+1,(\rho+\beta)\tau)}
      {(\rho+\beta)\Gamma(k+1)}R^kH.
\]
The discarded reward tail is bounded separately and propagated with
kernel error through doubling.

The selected coupled FV-DP comparator uses $n=65$ and is matrix-free. It divides the interval
into $p=\max(1,\lceil\rho\delta/128\rceil)$ equal pieces, truncates each
Poisson tail below $10^{-16}$, renormalizes its positive weights and caches
the sparse $R$. Its transition truncation $\ell^1$ budget is at most
$2p$ times the per-piece discarded tail. It uses no stored dense transition
or transition-entry pruning. Discounted interval rewards are computed instead
by the sparse exponential action of
\[
 \begin{pmatrix}Q-\beta\mathbb{I}&H\\0&0\end{pmatrix}
\]
on the augmented reward columns, with scaling for numerical conditioning.
Initial FV-DP weights use uniform-area dual-cell masses. The nodal SVI
initial-value approximation integrates the barycentric interpolant of the
nodal minimum values against uniform physical area.
This differs in general from integrating the off-grid minimum of interpolated
action values that defines $\widehat V_0$. Indeed, for nodal action values
$\mathcal Q_i(a)$ and nonnegative barycentric weights,
\[
 \sum_i\psi_i(x)\min_a\mathcal Q_i(a)
 \leq \min_a\sum_i\psi_i(x)\mathcal Q_i(a),
\]
with strict inequality possible in cells containing action switches.
Reported policy comparisons use their
separately identified rollout or FV-DP evaluators.
Backward minimization occurs once per $\delta$, outside every semigroup
application, and the terminal loss uses the physical terminal target.

\subsubsection{Computational interpretation}
Let $K$ be the number of state nodes in this complexity estimate,
$P_\delta^a$ the assembled numerical transition matrix for one decision
interval under action $a$, and $\operatorname{nnz}(P)$ the number of
stored nonzero entries of a matrix $P$.
With $q_{\mathrm{GH}}$ Hermite nodes per coordinate, coupled microkernel assembly needs
$O(|\mathcal A|Kq_{\mathrm{GH}}^2)$ constant-work local evaluations. Binary powering uses
$O(\log m)$ sparse compositions, with total work determined by the
sparsity and fill-in of the composed matrices. A backward sweep costs
$O(N\sum_a\operatorname{nnz}(P_\delta^a))$ for stored kernels; matrix-free
FV-DP instead incurs the recorded uniformization applications. These are
implementation descriptions for the scalar and two-dimensional numerical
benchmarks.
\subsection{Active-set verification of the scalar-pair resolvent}
\label{app:prox-kkt}
Discarding the common positive factor in the completed-square objective,
minimize
\[
 \frac12[(s-s_0)^2+(d_{\mathrm{gap}}-\widetilde d_{\mathrm{gap}})^2]
 \quad\text{subject to}\quad
 -d_{\mathrm{gap}}\leq0,\quad d_{\mathrm{gap}}-s\leq0,\quad s-M_{\mathcal{C}}\leq0.
\]
The KKT conditions, with nonnegative multipliers $(\lambda_0,\lambda_o,
\lambda_M)$, are
\[
 s-s_0-\lambda_o+\lambda_M=0,
 \quad\quad
 d_{\mathrm{gap}}-\widetilde d_{\mathrm{gap}}-\lambda_0+\lambda_o=0,
\]
\[
 \lambda_0d_{\mathrm{gap}}=0,\quad\lambda_o(d_{\mathrm{gap}}-s)=0
 \quad\text{and}\quad
 \lambda_M(s-M_{\mathcal{C}})=0.
\]
Strict convexity makes them sufficient and the minimizer unique. All possible
relative-interior active sets are covered by the following cases; equalities
can be assigned to either adjacent case.
\begin{enumerate}
\item If $0<\widetilde d_{\mathrm{gap}}<s_0<M_{\mathcal{C}}$, then $(s,d_{\mathrm{gap}})=(s_0,\widetilde d_{\mathrm{gap}})$
and all multipliers vanish.
\item If $\widetilde d_{\mathrm{gap}}\leq0$ and $0<s_0<M_{\mathcal{C}}$, then
\[
 (s,d_{\mathrm{gap}})=(s_0,0)
 \quad\text{and}\quad
 (\lambda_0,\lambda_o,\lambda_M)=(-\widetilde d_{\mathrm{gap}},0,0).
\]
\item If $\widetilde d_{\mathrm{gap}}\geq s_0$ and
$0<t=(s_0+\widetilde d_{\mathrm{gap}})/2<M_{\mathcal{C}}$, then $(s,d_{\mathrm{gap}})=(t,t)$ and the only
nonzero multiplier is $\lambda_o=(\widetilde d_{\mathrm{gap}}-s_0)/2$.
\item If $s_0\geq M_{\mathcal{C}}$ and $0<\widetilde d_{\mathrm{gap}}<M_{\mathcal{C}}$, then
$(s,d_{\mathrm{gap}})=(M_{\mathcal{C}},\widetilde d_{\mathrm{gap}})$ and $\lambda_M=s_0-M_{\mathcal{C}}$.
\item At $(0,0)$, the conditions are $s_0\leq0$ and
$s_0+\widetilde d_{\mathrm{gap}}\leq0$. Take
\[
 \lambda_o=-s_0,\quad \lambda_0=-s_0-\widetilde d_{\mathrm{gap}}
 \quad\text{and}\quad \lambda_M=0.
\]
\item At $(M_{\mathcal{C}},0)$, the conditions are $s_0\geq M_{\mathcal{C}}$ and
$\widetilde d_{\mathrm{gap}}\leq0$. Take
\[
 \lambda_0=-\widetilde d_{\mathrm{gap}},\quad \lambda_o=0
 \quad\text{and}\quad \lambda_M=s_0-M_{\mathcal{C}}.
\]
\item At $(M_{\mathcal{C}},M_{\mathcal{C}})$, the conditions are $\widetilde d_{\mathrm{gap}}\geq M_{\mathcal{C}}$ and
$s_0+\widetilde d_{\mathrm{gap}}\geq2M_{\mathcal{C}}$. Take
\[
 \lambda_0=0,\quad \lambda_o=\widetilde d_{\mathrm{gap}}-M_{\mathcal{C}}
 \quad\text{and}\quad \lambda_M=s_0+\widetilde d_{\mathrm{gap}}-2M_{\mathcal{C}}.
\]
\end{enumerate}
These cases reproduce nonnegative-gap truncation, pooling if order is
reversed, and clipping to common bounds.

\subsection{Scalar deterministic flow and integrated moments}
\label{app:scalar-flow}
For an initial scalar state $x$ and a constant action $a$, let $F_t^a(x)$
denote the state at elapsed time $t\geq0$ of the deterministic inclusion
\[
 \dot y+\gamma y+\kappa\operatorname{Sign}(y)\ni a
 \quad\text{and}\quad y(0)=x,
\]
before physical boundary reflection is imposed. First suppose $a\geq0$,
and define $E=e^{-\gamma t}$ and
$G=(1-E)/\gamma$ for $\gamma>0$, with $G=t$ when $\gamma=0$.
Set $L=-(a+\kappa)G/E$. Before physical endpoint clipping, the exact
autonomous scalar flow is as follows. For $0\leq a\leq\kappa$, set
$U=(\kappa-a)G/E$ and use
\begin{equation}
 F_t^a(x)=\begin{cases}
 Ex+(a+\kappa)G,\qquad&x<L,\\
 0,&L\leq x\leq U,\\
 Ex+(a-\kappa)G,&x>U.
 \end{cases}
 \label{eq:scalar-flow-stick}
\end{equation}
For $a>\kappa$, use
\begin{equation}
 F_t^a(x)=\begin{cases}
 Ex+(a+\kappa)G,\qquad&x<L,\\
 E\dfrac{a-\kappa}{a+\kappa}x+(a-\kappa)G,&L\leq x<0,\\
 Ex+(a-\kappa)G,&x\geq0.
 \end{cases}
 \label{eq:scalar-flow-cross}
\end{equation}
For $a<0$, $F_t^a(x)=-F_t^{-a}(-x)$. The middle branch in
\eqref{eq:scalar-flow-cross} describes crossing zero and leaving on the
positive side. Its equivalent form for $\gamma>0$ is
\[
 \frac{a-\kappa}{\gamma}[1-E(1-\gamma x/(a+\kappa))].
\]
At $a=\pm\kappa$, the appropriate branch limits give sticking at zero;
for $a=\kappa=0$ the flow is $Ex$. On a physical interval $[-B,B]$, clip
this scalar flow to $[-B,B]$. An endpoint is held while the unconstrained
velocity points outward, and can depart when the held action changes.
Autonomous monotonicity makes this clipping valid for the scalar flow.

For exact discounted deterministic moments, split the trajectory at zero
crossings and physical boundary arrivals. On a segment of length $t$ with
constant outgoing sign $s$, put $f=a-\kappa s$. At zero with
$|a|>\kappa$, take $s=\operatorname{sign}(a)$ before accumulating the
segment; at zero with $|a|\leq\kappa$, remain stuck while that action is held.
After a zero-crossing event update the outgoing sign before integrating the
next segment. Set $f=0$ when
stuck at zero, or $f=\gamma x$ when pinned at an endpoint. Define
$H_r(t)=\int_0^t e^{-ru}\,du$, with $H_0(t)=t$.
If $x$ is the initial state of the current segment and $y(u)$ its
deterministic trajectory, define the local discounted moments
\[
 I_k=\int_0^t e^{-\beta u}y(u)^k\,du,\qquad k=0,1,2.
\]
For $\gamma>0$, write $v=f/\gamma$ and $w=x-v$. Then
\begin{align*}
 I_0&=H_\beta(t),
 \quad\quad I_1=vH_\beta(t)+wH_{\beta+\gamma}(t),\\
 \text{and}\quad I_2&=v^2H_\beta(t)+2vwH_{\beta+\gamma}(t)+w^2H_{\beta+2\gamma}(t).
\end{align*}
For $\gamma=0$, replace these by
\begin{equation*}
 I_1=xH_\beta+f\int_0^t se^{-\beta s}ds
 \quad\text{and}\quad
 I_2=x^2H_\beta+2xf\int_0^t se^{-\beta s}ds +f^2\int_0^t s^2e^{-\beta s}ds.
\end{equation*}
The first positive root of $v+(x-v)e^{-\gamma t}=0$ determines a zero
crossing; the first positive root with right side $\pm B$ determines a
boundary arrival. Linear roots are used for $\gamma=0$. Accumulate each
segment's moments with discount from the start of the half-flow, update the
state and event type, and continue until the half-step is exhausted.

The EMPS splitting cost is the first deterministic half-flow moment plus
$e^{-\beta h/2}$ times a positive Gaussian expectation of the second
half-flow moments. The latter moments are interpolated on a refined
pullback-node set; the Gaussian expectation of that interpolant is analytic.
Deterministic segment integration is exact. The remaining approximations
concern the stochastic reward expectation, splitting and artificial-domain
treatment.

\subsection{Comparison protocol}
\label{sec:comparison-protocol}
The evaluation asks whether an SVI transition construction improves the
cost of planning for the specified tracking task. The synthetic cases
hold the dynamics model fixed; the EMPS case uses a fixed model
calibrated offline from real experimental data. Each comparison uses the
same target information, actuator
menu and observation schedule. We compare three implementations of the
fixed-clock Bellman recursion:
Joint, Split, and the fitted FV-DP comparator. For the coupled SVI
methods, a grid with resolution parameter $n\geq2$ consists of the nodes
$M_{\mathcal{C}}(i,k)/(n-1)$, where $i,k\geq0$ and $i+k\leq n-1$; it therefore has
$n(n+1)/2$ states. The coupled FV-DP mesh has $n^2$ active states at
resolution $n$, as specified in Section~\ref{sec:fv-comparator}.
Thus the same resolution parameter gives different state counts for the
two mesh constructions. We state the resolution separately from the method
names FV-DP, Joint and Split.

For each state node and held action, positive Gaussian quadrature followed
by a local update and barycentric remapping defines a stochastic transition
matrix $\widehat P_h^a$ over one numerical substep of duration $h$. Its $(i,k)$ entry
is the probability assigned to destination node $k$ from node $i$.
Coupled quadrature uses $q_{\mathrm{GH}}$ Gauss--Hermite nodes per
coordinate, scaled by $\sqrt2$, with weights normalized by $\sqrt\pi$.
The mesh remains fixed during each policy construction. For a positive integer
$m$ and $h=\delta/m$, composing $m$ substep matrices advances one observation
interval while holding the action fixed. For a generic time interval, let
$P$ be its transition matrix, $b$ its vector of expected discounted running
costs and $q$ its discount factor. The associated operator maps a terminal
value vector $v$ to $b+qPv$. If interval $L$ precedes interval $R$, their
chronological composition is
\[
(P_L,b_L,q_L)\circ(P_R,b_R,q_R)
=(P_LP_R,\ b_L+q_LP_Lb_R,\ q_Lq_R).
\]
Binary powering also handles non-power-of-two $m$ and propagates discarded
mass through every reuse. Coupled SVI rewards
use discounted trapezoidal microstep integration. EMPS splitting instead integrates exact
deterministic half-flow moments and interpolates their Gaussian expectation.
All target changes occur at decision times. Section~\ref{sec:implementation}
specifies quadrature, pruning, event handling and all deployment tie rules.

The fitted FV-DP comparator uses positive fitted nearest-neighbor rates from
the cell potential and conservative reflecting boundaries. In coupled sum--gap
coordinates its mesh follows the fusion line, includes clipped dual cells, and
has $n^2$ active positive-volume states. Let $Q$ denote its finite-state
Markov generator. Uniformization applies the held-action
semigroup, while an augmented sparse exponential computes interval rewards.
Backward minimization occurs only after the full interval. Scalar FV-DP stores
compressed interval kernels; the selected coupled comparator applies the
semigroup without storing dense kernels. Exact rates, volume factors and the
$Q=0$ discounted-reward limit are given in Section~\ref{sec:fv-comparator}.

Measured construction time includes operator and reward assembly, composition
or semigroup application, backward optimization and action reconstruction.
The original coupled
configurations used $n=65$ for FV-DP and $n=49$ for Joint and Split; the SVI configurations used
$m=4$ and $q_{\mathrm{GH}}=7$. Each of the three configurations received one
untimed warm-up build before five timed repetitions with randomized method
order. The four-case suite then ran in case blocks, with five repetitions
per case, method order randomized within each repetition,
and no additional per-case warm-up. This common batch used one numerical-library
thread and no concurrent numerical workloads. The timings measure the complete
implementations, including storage and caching choices. Component profiles
come from separate instrumented runs.

The common timing batch ran on an Apple M1 Pro, using
Python 3.9.13 in an x86\_64 process, NumPy 2.0.2, SciPy 1.13.1, and
OpenBLAS 0.3.27 with one thread. 
Table~\ref{tab:fixed-suite-absolute-times} gives the five-repeat medians,
ranges, and interquartile ranges. In the strong-noise case, the absolute
medians are 7.2652 s for FV-DP, 1.9016 s for Joint, and 2.2180 s for Split;
the unrounded medians produce the reported 3.821 and 3.276 ratios.

\begin{table}[htbp]\centering\small
\begin{tabular}{llrrrr}
\toprule Case & Method & Median (s) & Minimum (s) & Maximum (s) & IQR (s)\\\midrule
Zero friction & FV-DP & 1.2180 & 1.2159 & 1.2296 & 0.0101\\
 & Joint & 2.9124 & 2.8938 & 3.0037 & 0.0136\\
 & Split & 2.9018 & 2.8787 & 2.9254 & 0.0153\\
Weak friction & FV-DP & 1.4927 & 1.4903 & 1.5134 & 0.0021\\
 & Joint & 2.8789 & 2.8684 & 2.9240 & 0.0272\\
 & Split & 2.9846 & 2.9813 & 2.9895 & 0.0040\\
Strong noise/coupling & FV-DP & 7.2652 & 7.2309 & 7.4649 & 0.0807\\
 & Joint & 1.9016 & 1.8885 & 1.9713 & 0.0234\\
 & Split & 2.2180 & 2.1985 & 2.2380 & 0.0069\\
Boundary, discounted & FV-DP & 5.3681 & 5.3536 & 5.4241 & 0.0383\\
 & Joint & 0.9781 & 0.9738 & 0.9999 & 0.0120\\
 & Split & 1.1774 & 1.1738 & 1.1796 & 0.0031\\
\bottomrule\end{tabular}
\caption{Absolute construction times for the fixed four-case suite. Each row summarizes five serial builds in the common timing batch; IQR is the interquartile range using linearly interpolated quartiles. Ratios in Table~\ref{tab:r2-suite-results} divide the FV-DP median by the corresponding SVI median. These construction times exclude policy evaluation.}
\label{tab:fixed-suite-absolute-times}
\end{table}

\subsection{Accuracy criteria and inference}
\label{sec:protocol}
Fix a reference evaluator and an initial-state distribution $\mu_0$ on
$\mathcal C$. For a frozen policy $\pi$, let
$V_{\mathrm{ref},0}^{\pi}(x)$ be its expected discounted episode cost
under that evaluator, starting from $x$. The assessed policy cost is
\[
 J_{\mathrm{ref}}(\pi)
 =\int_{\mathcal C}V_{\mathrm{ref},0}^{\pi}(x)\,\mu_0(dx).
\]
When the evaluator is a specified finite reference model, let
$J_{\mathrm{ref}}^*$ be the minimum cost over its admissible policies,
averaged against the same $\mu_0$. When $J_{\mathrm{ref}}^*>0$, the relative
excess, in percent, is
\[
 100[J_{\mathrm{ref}}(\pi)/J_{\mathrm{ref}}^*-1].
\]
This compares a policy with
the optimum of the specified finite model. For paired
rollouts, let $F$ and $S$ be the total discounted costs along one shared
simulation path under the FV-DP and SVI policies, respectively. For a relative
equivalence margin $\epsilon\in(0,1)$, define
\[
D^-=S-(1-\epsilon)F
 \quad\text{and}\quad D^+=S-(1+\epsilon)F.
\]
For $N_{\mathrm{MC}}$ independent paired paths, an overbar denotes the sample
mean of a contrast, and $\mathrm{SE}(D)$ denotes its sample standard
deviation divided by $\sqrt{N_{\mathrm{MC}}}$.
Equivalence is established when an adjusted lower confidence bound for
$\E D^-$ is positive and an adjusted upper bound for $\E D^+$ is negative.
Sharing initial states and Brownian increments pairs the path costs.
The equivalence bounds use Bonferroni-adjusted normal approximations.
Let $\mathsf\Phi$ denote the standard-normal cumulative distribution function
(CDF), distinct from the convex potential $\Phi$, and let $z$ denote the
normal quantile used as a standard-error multiplier. The four-case suite uses $\epsilon=.01$ and
$z=\mathsf\Phi^{-1}(1-.05/16)=2.7344$
over sixteen one-sided conditions. The original coupled and EMPS two-method
comparisons use $z=\mathsf\Phi^{-1}(1-.05/4)=2.2414$ within each declared resolution.

Coupled-benchmark refinement changes use descriptive pointwise normal
intervals with $z=1.9600$. The archived EMPS refinement table instead
retains $z=2.2414$ (Table~\ref{tab:revision-emps-refinement}); these
wider descriptive intervals are distinct from the coupled convention.
The EMPS policy-equivalence tests retain their stated four-condition
Bonferroni adjustment at each resolution.

\subsection{Reported costs and construction times}
\label{sec:reporting}
Costs are expected total control costs, estimated by path averages for
rollout evaluation. Decimals are rounded to at most four places, and
comparisons use unrounded values. Construction-time ratios divide the
FV-DP time by the SVI time, with values above one favoring SVI.
Unless a caption specifies a finite-model optimum as the denominator,
the percentage difference between policies is
\[
 100(J_{\mathrm{SVI}}/J_{\text{FV-DP}}-1),
\]
where both costs use the same evaluator and initial-state law. A rollout ``step'' in the following tables means one
integration substep per decision interval.

\FloatBarrier
\clearpage
\section{Coupled tracking benchmarks: original comparison and evaluator sensitivity}
\label{sec:numerics}\label{supp:original-coupled}
This section gives the original coupled comparison from
Section~\ref{sec:main-coupled-suite}. The four-case suite follows in
Section~\ref{supp:headline}, and Sections~\ref{supp:transition}
and~\ref{sec:supp-remapping} give transition and remapping diagnostics.
All comparisons use the reporting conventions in Section~\ref{sec:reporting}.
\subsection{Benchmark and comparison protocol}
We evaluate the coupled model with $T=2$, $\delta=0.1$, $M_{\mathcal{C}}=1$,
$\gamma=0.4$, $\kappa=4$, $\sigma=0.25$, $A=8$, $\lambda=0.0125$,
$\eta=0.5$, and $\beta=0$. The initial state is uniform on $\mathcal{C}$.
The target is $(0.75,0.15)$ for $t<1$ and $(0.15,0.75)$ thereafter.
All controllers have the same nine actions and twenty decision times.
The two SVI schemes use $n=49$, four construction substeps per decision
and seven Gaussian nodes per coordinate. The comparator is an optimized
tangent-aligned FV-DP method at $n=65$, using matrix-free positive
uniformization to apply its held-action semigroup. Alignment with the fusion
diagonal strengthens the comparator by admitting tangential motion along
the nonsmooth interface.

The complete exploratory study retains 189 timed configurations and 567
build measurements. The final FV-DP comparison at $n=65$ followed a fixed five-mesh
FV-DP ladder; its comparator, unchanged SVI policies and equivalence criterion
were specified before the follow-up outcomes. The reported ratios compare
these selected implementations.
Grid sizes differ, so the comparison matches numerical control performance.

We evaluate all three policies on 4,096 common-noise paths with common
initial states, using 512 and 1,024 joint implicit proximal-Euler integration
substeps per decision. Costs use the same held-target trapezoidal rule.
Construction time includes transition/cost construction and backward
optimization. It excludes the separate rollout evaluation. 

\subsection{Control-cost equivalence and construction time}
For pathwise costs $S_i$ and $F_i$ of an SVI and FV-DP policy, the declared
relative margin is $\epsilon=0.005$. Define
\[
 D_i^-=S_i-(1-\epsilon)F_i
 \quad\text{and}\quad
 D_i^+=S_i-(1+\epsilon)F_i.
\]
Equivalence requires the lower confidence bound for $\E D^-$ to exceed
zero and the upper bound for $\E D^+$ to be negative. Approximate normal
bounds use $z=2.2414$ at familywise significance level $\alpha=0.05$,
applying a Bonferroni correction over the four
one-sided conditions for the two SVI comparisons. This accounts for paired
sampling uncertainty, including variation in the FV-DP cost used to set the
relative margin.

Table~\ref{tab:adv-control} reports the archived construction times and evaluated policy costs. Table~\ref{tab:historical-2} gives the paired equivalence bounds for this archived comparison. Both constructed policies satisfy the prescribed equivalence test in this archived 1,024-substep numerical evaluator. Joint and Split reduce median construction time by factors of 38.13
and 32.49, respectively. In that evaluator, their observed mean costs are
0.275\% and 0.242\% lower than FV-DP.

\begin{table}[H]\centering\small

\begin{tabular}{lrrrr}\toprule
Method & Grid states & Build (s) & Numerical cost & Speedup\\\midrule
Aligned FV-DP & 4225 & 36.2633 & 0.6741 & $1.00\times$ \\
Joint & 1225 & 0.9510 & 0.6722 & $38.13\times$ \\
Split & 1225 & 1.1160 & 0.6724 & $32.49\times$ \\
\bottomrule\end{tabular}
\caption{Archived strong-coupling comparison. Cost is the mean in the common
1,024-substep evaluator; lower is better. Speedup is the ratio of median
offline construction times relative to the FV-DP implementation with $n=65$.}
\label{tab:adv-control}
\end{table}

\begin{table}[H]\centering\small

\begin{tabular}{lrrc}\toprule
SVI method & Lower bound on $\E D^-$ & Upper bound on $\E D^+$ & Pass\\\midrule
Joint & $+0.0356$ & $-3.7422$ & Yes \\
Split & $+0.1271$ & $-3.3866$ & Yes \\
\bottomrule\end{tabular}
\caption{Archived 1,024-substep, 4,096-path bounds for the declared $\pm0.5\%$ relative mean-cost equivalence test; four one-sided Bonferroni conditions at familywise $0.05$. The required signs are positive in column two and
negative in column three. Bounds are multiplied by $10^3$.}
\label{tab:historical-2}
\end{table}

Moving from 512 to 1,024
evaluation substeps changes mean costs by
$-0.0003$ for FV-DP, $-0.0006$ for Joint and $-0.0006$ for Split. Thus the estimated absolute costs change under refinement. All displayed intervals for paired refinement-induced
contrast changes include zero.
The alternative FV-DP family uses the FV-DP planner's discretization to
evaluate the same frozen policies. The fresh timing ratios use the separate
five-repeat protocol.

Table~\ref{tab:rev-coupled-means} reports mean policy costs at each rollout
resolution. All three mean costs decrease under refinement, while Joint and
Split retain lower point estimates than FV-DP at every tested resolution.

\begin{table}[H]\centering\small

\begin{tabular}{rrrr}\toprule
Substeps & FV-DP & Joint & Split\\\midrule
512 & 0.6744 & 0.6728 & 0.6731\\
1024 & 0.6741 & 0.6722 & 0.6724\\
2048 & 0.6738 & 0.6718 & 0.6720\\
\bottomrule\end{tabular}

\caption{Mean costs of frozen policies constructed with $n=65$ for FV-DP and $n=49$ for Joint and Split, evaluated on 4,096 shared paths. The evaluator is proximal Euler at the stated substeps per decision; the action clock remains $\delta=0.1$.}
\label{tab:rev-coupled-means}
\end{table}

Table~\ref{tab:rev-coupled-equivalence} gives the corresponding paired
equivalence bounds and outcomes. Both SVI policies meet the declared
$\pm0.5\%$ criterion at 512 and 1,024 substeps.

\begin{table}[H]\centering\small

\setlength{\tabcolsep}{4pt}
\begin{tabular}{rlrrrrrrc}\toprule
Steps & SVI method & Mean $D^-$ & SE & LB$^-$ & Mean $D^+$ & SE & UB$^+$ & Result\\\midrule
512 & Joint & +1.7873 & +0.6579 & +0.3128 & -4.9565 & +0.6611 & -3.4747 & E\\
512 & Split & +2.0632 & +0.7182 & +0.4534 & -4.6805 & +0.7217 & -3.0630 & E\\
1024 & Joint & +1.5134 & +0.6593 & +0.0356 & -5.2273 & +0.6626 & -3.7422 & E\\
1024 & Split & +1.7367 & +0.7181 & +0.1271 & -5.0041 & +0.7216 & -3.3866 & E\\
2048 & Joint & +1.3511 & +0.6606 & -0.1297 & -5.3874 & +0.6639 & -3.8993 & NE\\
2048 & Split & +1.4897 & +0.7189 & -0.1217 & -5.2488 & +0.7224 & -3.6295 & NE\\
\bottomrule\end{tabular}

\caption{Paired relative mean-cost equivalence at every resolution: $D^-=S-0.995F$, $D^+=S-1.005F$, $n=4096$. E: equivalence established; NE: not established. Bounds use $z=2.2414$ (four one-sided Bonferroni conditions, familywise $\alpha=0.05$). Equivalence requires LB$^->0$ and UB$^+<0$. All contrast statistics are multiplied by $10^3$.}
\label{tab:rev-coupled-equivalence}
\end{table}

\begin{figure}[!htbp]\centering
\includegraphics[width=\linewidth]{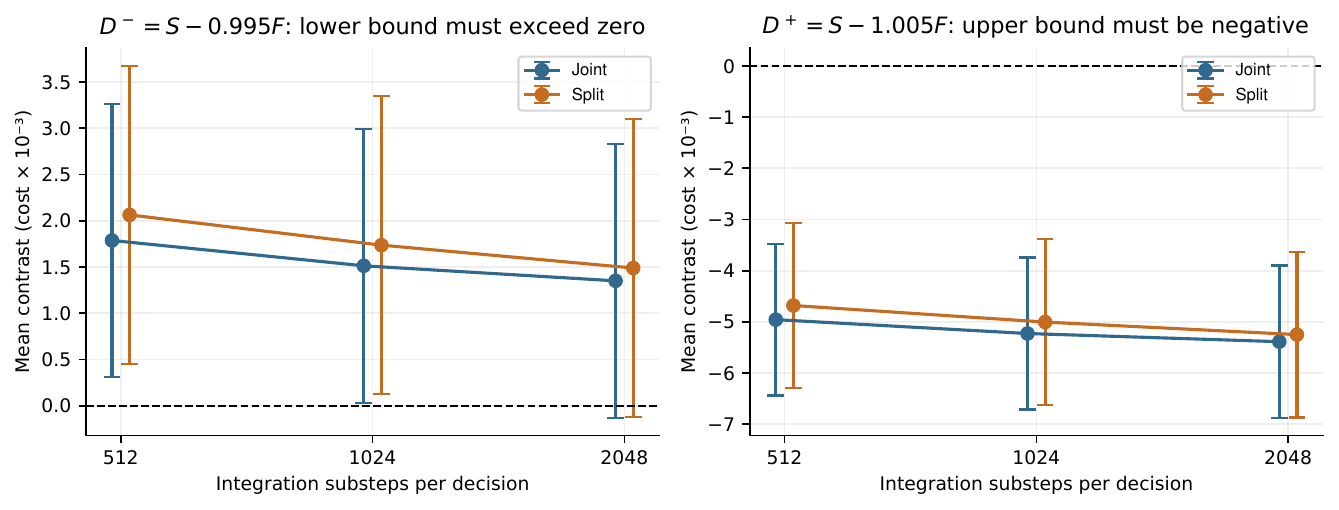}
\caption{Original frozen coupled policies, with paired Brownian resolutions. Bounds use four one-sided conditions within each resolution. }\label{fig:refinement}
\end{figure}

Figure~\ref{fig:refinement} displays these paired contrasts across rollout
resolutions for the same frozen policies. The upper bounds remain negative
throughout, while the lower bounds approach and cross zero at the finest
resolution. Thus the lower-bound condition determines the change in the
equivalence outcome.

Table~\ref{tab:rev-coupled-refinement} quantifies changes in the paired
contrasts under rollout refinement. The estimated shifts are negative and
smaller in magnitude at the finer refinement, but every descriptive 95\% interval
contains zero. These individual intervals therefore do not resolve the
refinement-induced changes in the contrasts.

\FloatBarrier
\begin{table}[H]\centering\small

\begin{tabular}{lllrll}\toprule
Refinement & Method & Contrast & Mean change & SE & 95\% interval\\\midrule
512--1024 & Joint & $\Delta D^-$ & -0.2739 & 0.1824 & [-0.6313, +0.0836]\\
512--1024 & Joint & $\Delta D^+$ & -0.2709 & 0.1834 & [-0.6304, +0.0887]\\
512--1024 & Split & $\Delta D^-$ & -0.3266 & 0.2139 & [-0.7457, +0.0926]\\
512--1024 & Split & $\Delta D^+$ & -0.3236 & 0.2148 & [-0.7445, +0.0974]\\
1024--2048 & Joint & $\Delta D^-$ & -0.1623 & 0.1503 & [-0.4568, +0.1322]\\
1024--2048 & Joint & $\Delta D^+$ & -0.1600 & 0.1511 & [-0.4561, +0.1361]\\
1024--2048 & Split & $\Delta D^-$ & -0.2470 & 0.1726 & [-0.5853, +0.0914]\\
1024--2048 & Split & $\Delta D^+$ & -0.2447 & 0.1733 & [-0.5844, +0.0950]\\
\bottomrule\end{tabular}

\caption{Paired fine-minus-coarse changes in the equivalence contrasts. Intervals are descriptive pointwise 95\% normal intervals for refinement changes. All statistics are multiplied by $10^3$.}
\label{tab:rev-coupled-refinement}
\end{table}
Table~\ref{tab:rev-independent-fv} evaluates the frozen policies on the
alternative aligned-FV-DP meshes. The SVI policies' relative cost excess
shrinks as the evaluator mesh is refined, reaching $0.1662\%$ for Joint
and $0.2701\%$ for Split at $n=81$. FV-DP retains the lowest evaluated
cost among the three frozen policies in this evaluator family.

\begin{table}[H]\centering\small

\resizebox{\textwidth}{!}{%
\begin{tabular}{rrrrrrrr}\toprule
Evaluator $n$ & Active cells & $J^*$ & FV-DP & Joint & Split & Joint diff. (\%) & Split diff. (\%)\\\midrule
49 & 2401 & 0.6629 & 0.6633 & 0.6665 & 0.6676 & +0.4768 & +0.6443\\
65 & 4225 & 0.6649 & 0.6649 & 0.6669 & 0.6677 & +0.2962 & +0.4144\\
81 & 6561 & 0.6666 & 0.6668 & 0.6679 & 0.6686 & +0.1662 & +0.2701\\
\bottomrule\end{tabular}}

\caption{Alternative aligned-FV-DP evaluation of frozen policies. The first column gives evaluator resolution. $J^*$ is the optimum of each finite reference; the last columns are relative mean-cost differences versus the frozen FV-DP policy constructed with $n=65$, evaluated on that same reference.}
\label{tab:rev-independent-fv}
\end{table}
Table~\ref{tab:rev-timing} reports construction times from the fresh
five-repeat batch. At the stated construction resolutions, Joint and Split
achieve median speedups of $38.24\times$ and $32.85\times$, with narrow
runtime ranges across the five repetitions. In the separate memory
measurement, both SVI builds have higher peak process memory than FV-DP.

\begin{table}[H]\centering\small

\resizebox{\textwidth}{!}{%
\begin{tabular}{lrrrrr}\toprule
Method & Median (s) & Range (s) & IQR (s) & FV-DP/time ratio & Peak RSS (MiB)\\\midrule
Aligned FV-DP & 36.3314 & [36.2589, 36.4018] & [36.2714, 36.3571] & 1.00 & 161.1\\
Joint & 0.9502 & [0.9445, 0.9575] & [0.9458, 0.9519] & 38.24 & 226.3\\
Split & 1.1059 & [1.1007, 1.1184] & [1.1034, 1.1123] & 32.85 & 229.3\\
\bottomrule\end{tabular}}

\caption{Fresh five-repeat common-batch policy builds with fixed resolutions $n=65$ for FV-DP and $n=49$ for Joint and Split. Peak RSS measures the total process memory during a separate construction run, including initialization.}
\label{tab:rev-timing}
\end{table}
Table~\ref{tab:rev-timing-components} separates construction time into
assembly, composition and backward-optimization components in separate
instrumented runs. Continuation semigroup application dominates the FV-DP
build, whereas interval composition dominates both SVI builds. Backward
minimization accounts for a small share of the measured work, locating the
main computational difference in the held-action transition operations.

{\small
\setlength{\LTcapwidth}{\linewidth}
\begin{longtable}{llr}
\toprule
Method & Component & Seconds\\\midrule
\endfirsthead
\toprule
Method & Component & Seconds\\\midrule
\endhead
\bottomrule
\endfoot
\endlastfoot

Aligned FV-DP & generator assembly & 0.0125\\
Aligned FV-DP & integrated reward exponential & 2.9595\\
Aligned FV-DP & uniformization setup & 0.0089\\
Aligned FV-DP & continuation semigroup application & 36.0842\\
Aligned FV-DP & bellman argmin and storage & 0.0092\\
Aligned FV-DP & other setup and policy reconstruction & 0.0615\\
Joint & microtransition assembly & 0.0999\\
Joint & interval composition & 0.7892\\
Joint & backward optimization & 0.0649\\
Joint & other setup and policy storage & 0.0263\\
Split & microtransition assembly & 0.1202\\
Split & interval composition & 0.9169\\
Split & backward optimization & 0.0715\\*
Split & other setup and policy storage & 0.0281\\*
\bottomrule
\noalign{\penalty10000\vskip 6pt\penalty10000}
\caption{Separate instrumented build decomposition, excluded from the five timing repetitions. SVI interval composition and FV-DP semigroup application dominate their respective measured work.}
\label{tab:rev-timing-components}\\
\end{longtable}
}
Table~\ref{tab:rev-fv-ladder} records the archived five-mesh comparator
refinement. Increasing $n$ from 9 to 49 lowers the evaluated mean cost from
approximately $0.7060$ to $0.6782$, while construction time rises from
$0.0457$ to $15.6440$ seconds. The ladder quantifies the increasing
construction cost of improving this comparator's policy quality.

\begin{table}[H]\centering\small

\begin{tabular}{rrrrr}\toprule
$n$ & Active states & Archived build (s) & Mean cost & SE\\\midrule
9 & 81 & 0.0457 & 0.7060 & 0.0014\\
13 & 169 & 0.1078 & 0.7058 & 0.0013\\
21 & 441 & 0.6381 & 0.6982 & 0.0013\\
33 & 1089 & 4.9331 & 0.6854 & 0.0012\\
49 & 2401 & 15.6440 & 0.6782 & 0.0011\\
\bottomrule\end{tabular}

\caption{Archived five-mesh aligned-FV-DP ladder. Costs use its shared 4,096-path, 512-substep audit (seed 73019); the times are the original three-build medians. This ladder precedes the separately specified FV-DP follow-up at $n=65$.}
\label{tab:rev-fv-ladder}
\end{table}
Table~\ref{tab:rev-coupled-sensitivity} reports sensitivity to construction
substeps and quadrature order. Higher quadrature order does not consistently
reduce the reference gap. At fixed mesh and $q_{\mathrm{GH}}=15$, doubling
the construction substeps increases the gap in every displayed matched pair,
motivating joint checks of mesh resolution, time step and quadrature.

{\small
\setlength{\LTcapwidth}{\linewidth}
\begin{longtable}{rlrrrr}
\toprule
$\kappa$ & Method & $n$ & $m$ & $q_{\mathrm{GH}}$ & Max. reference gap (\%)\\\midrule
\endfirsthead
\toprule
$\kappa$ & Method & $n$ & $m$ & $q_{\mathrm{GH}}$ & Max. reference gap (\%)\\\midrule
\endhead
\bottomrule
\endfoot
\endlastfoot

1 & Joint & 11 & 4 & 7 & 0.4946\\
1 & Joint & 11 & 4 & 11 & 0.4537\\
1 & Joint & 11 & 4 & 15 & 0.4448\\
1 & Joint & 11 & 8 & 15 & 1.0092\\
1 & Split & 9 & 1 & 7 & 0.4785\\
1 & Split & 9 & 1 & 11 & 0.4282\\
1 & Split & 9 & 1 & 15 & 0.4347\\
1 & Split & 9 & 2 & 15 & 0.4592\\
4 & Joint & 49 & 4 & 7 & 1.2283\\
4 & Joint & 49 & 4 & 11 & 1.2759\\
4 & Joint & 49 & 4 & 15 & 1.2471\\
4 & Joint & 49 & 8 & 15 & 1.3295\\
4 & Split & 49 & 4 & 7 & 1.4203\\
4 & Split & 49 & 4 & 11 & 1.5619\\
4 & Split & 49 & 4 & 15 & 1.4275\\*
4 & Split & 49 & 8 & 15 & 1.4577\\*
\bottomrule
\noalign{\penalty10000\vskip 6pt\penalty10000}
\caption{All archived quadrature/time sensitivity settings, with the original order-7 parent for each method. The reported gap is the maximum relative excess across aligned FV-DP references at $n=33$ and $n=49$.}
\label{tab:rev-coupled-sensitivity}\\
\end{longtable}
}
Table~\ref{tab:rev-alignment} compares local tangential-noise variance across
the numerical constructions. The aligned construction reproduces the
intended variance in every displayed case, while the Cartesian construction
underestimates it, especially under stronger friction. This local diagnostic
supports using the aligned construction as the FV-DP comparator.

{\small
\setlength{\LTcapwidth}{\linewidth}
\begin{longtable}{rrrr}
\toprule
$\kappa$ & Cartesian $n$ & Cartesian ratio & Aligned ratio\\\midrule
\endfirsthead
\toprule
$\kappa$ & Cartesian $n$ & Cartesian ratio & Aligned ratio\\\midrule
\endhead
\bottomrule
\endfoot
\endlastfoot

1 & 33 & 0.5820 & 1.0000\\
1 & 49 & 0.7034 & 1.0000\\
1 & 65 & 0.7707 & 1.0000\\
1 & 129 & 0.8802 & 1.0000\\
1 & 193 & 0.9190 & 1.0000\\
4 & 33 & 0.0746 & 1.0000\\
4 & 49 & 0.1991 & 1.0000\\
4 & 65 & 0.3130 & 1.0000\\
4 & 129 & 0.5820 & 1.0000\\*
4 & 193 & 0.7034 & 1.0000\\*
\bottomrule
\noalign{\penalty10000\vskip 6pt\penalty10000}
\caption{Archived local tangential-noise diagnostic: variance ratio to the intended diffusion at the fusion line for undamped, uncontrolled interior dynamics. This ablation examines spatial discretization. The strong comparator uses aligned FV-DP.}
\label{tab:rev-alignment}\\
\end{longtable}
}

\FloatBarrier
\clearpage
\section{Coupled tracking benchmarks: four-case suite}
\label{supp:headline}
The four cases extend the original coupled benchmark across friction,
noise and boundary settings, in the order used in
Section~\ref{sec:main-coupled-suite} and Figure~\ref{fig:performance-suite}.

\subsection{A fixed four-case comparison and its frozen-policy validation}
The four cases in Table~\ref{tab:r2-suite-parameters} use
$T=2$, $\delta=0.1$, $\gamma=0.4$, terminal weight $\eta=0.5$,
and the nine actions in $\{-A,0,A\}^2$. Initial states are uniform on the
physical triangle. The target is $(0.75,0.15)$ for the first half of the horizon
and $(0.15,0.75)$ thereafter. Each case compares FV-DP at $n=33$ with
Joint and Split at $n=49$ ($m=4$, $q_{\mathrm{GH}}=7$).
The symbol $\lambda_a$ in the parameter table is the effort weight
$\lambda$ in \eqref{eq:adv-cost}. The suite compares friction, noise and
capacity regimes under a common horizon and observation clock.
\begin{table}[H]\centering\footnotesize

\begin{tabular}{lrrrrrr}
\toprule
Case & $\kappa$ & $\sigma$ & $M_{\mathcal{C}}$ & $A$ & $\lambda_a$ & $\beta$\\\midrule
Zero friction & 0 & 0.25 & 1 & 2 & 0.05 & 0\\
Weak friction & 1 & 0.25 & 1 & 2 & 0.05 & 0\\
Strong noise/coupling & 6 & 0.5 & 1 & 12 & $1/120$ & 0\\
Boundary, discounted & 4 & 0.25 & 0.9 & 8 & 0.0125 & 0.2\\
\bottomrule\end{tabular}
\caption{Exact fixed-suite parameters; the effort term is $\lambda_a\|a\|_1$.}
\label{tab:r2-suite-parameters}
\end{table}
The original test uses 2,048 paired paths and a 512-substep proximal
rollout evaluator. Let $F$ and $S$ denote the paired FV-DP and SVI path costs, and
let $D_-=S-0.99F$, $D_+=S-1.01F$. With
$z=\mathsf\Phi^{-1}(1-0.05/16)=2.7344$, equivalence is established when
\[
 \overline D_--z\,\mathrm{SE}(D_-)>0
 \quad\text{and}\quad
 \overline D_++z\,\mathrm{SE}(D_+)<0.
\]
The sixteen one-sided conditions cover
all four cases and both SVI methods. Table~\ref{tab:r2-suite-results}
reports the costs, construction-time ratios and equivalence outcomes for
every case.
The strong-noise case combines the declared cost equivalence with
construction speedups of $3.82\times$ for Joint and $3.28\times$ for Split.
FV-DP builds faster in the zero- and weak-friction cases. In the boundary
case, the SVI cost estimates are $2.6$--$2.9\%$ lower, outside the
symmetric equivalence band.

\begin{table}[H]\centering\scriptsize

\begin{tabular}{lrrrrrr}
\toprule
Case & FV-DP cost & Joint cost & Split cost & FV-DP/Joint time & FV-DP/Split time & Equiv.\\\midrule
Zero friction & 0.5817 & 0.5831 & 0.5817 & 0.418 & 0.420 & E/E\\
Weak friction & 0.7558 & 0.7556 & 0.7554 & 0.519 & 0.500 & E/E\\
Strong noise/coupling & 0.7768 & 0.7809 & 0.7779 & 3.821 & 3.276 & E/E\\
Boundary, discounted & 0.5170 & 0.5035 & 0.5022 & 5.489 & 4.559 & NE/NE\\
\bottomrule\end{tabular}
\caption{All fixed-suite results, using the original 512-substep evaluator and five-repeat build medians. Time ratios exceed one when the implemented SVI solver is faster. E means equivalence established; NE means equivalence not established. Entries in the last column are Joint/Split. These are complete-solver timing comparisons, including kernel storage and composition choices.}
\label{tab:r2-suite-results}
\end{table}

\paragraph{Frozen strong-noise follow-up.}
A descriptive follow-up, specified before its new calculations, retains the
same three policies and their interpolation and tie rules.
An independent Brownian bridge splits each original 512-level increment into
two. It reproduces every archived 256/512 path cost exactly and adds the 1024
level. The same comparison margin and multiplier are displayed as
per-resolution diagnostics.
Table~\ref{tab:r2-headline-refinement} shows that both SVI policies retain
the declared $\pm1\%$ equivalence criterion at every displayed rollout
resolution. At 1,024 substeps, the estimated excess costs are $0.492\%$
for Joint and $0.057\%$ for Split.

\begin{table}[H]\centering\scriptsize

\begin{tabular}{rlrrrrrr}
\toprule
Steps & Method & FV-DP cost & SVI cost & Diff.(\%) & Lower $D_-$ & Upper $D_+$ & Equiv.\\\midrule
256 & Joint & 0.7812 & 0.7854 & +0.532 & +9.1739 & -0.8414 & E\\
256 & Split & 0.7812 & 0.7823 & +0.133 & +7.1197 & -5.0302 & E\\
512 & Joint & 0.7768 & 0.7809 & +0.531 & +9.0728 & -0.7988 & E\\
512 & Split & 0.7768 & 0.7779 & +0.137 & +7.1079 & -4.9576 & E\\
1024 & Joint & 0.7736 & 0.7774 & +0.492 & +8.7609 & -1.1271 & E\\
1024 & Split & 0.7736 & 0.7740 & +0.057 & +6.3739 & -5.4667 & E\\
\bottomrule\end{tabular}
\caption{Same frozen strong-noise policies under coupled rollout refinement. Adjusted lower/upper bounds are multiplied by $10^3$; equivalence requires lower $>0$ and upper $<0$. }
\label{tab:r2-headline-refinement}
\end{table}

To assess sensitivity to the evaluator, we next evaluate the same frozen
policies with aligned FV-DP. The evaluator holds each selected action for
the full decision interval and integrates the same running and terminal
objectives. It evaluates the native frozen policy on its nodes and weights
initial values by clipped dual-cell volumes, a grid approximation of the
uniform physical initial law. The evaluator ladder uses $n=33,49,65$ with
$n^2$ active cells. Its $n=33$ model is the comparator's native model.
The discretization differs from the proximal rollout and belongs to the
FV-DP policy's numerical family. Its finite optimum at $n=33$
therefore favors the native FV-DP model by construction.

Table~\ref{tab:r2-headline-alternative} compares the same frozen policies
under alternative aligned-FV-DP evaluators. Both SVI policy costs remain
within $1\%$ of the FV-DP policy cost on every displayed mesh. At $n=65$,
the relative excess costs are $0.343\%$ for Joint and $0.054\%$ for Split.

\begin{figure}[!htbp]\centering
\includegraphics[width=\linewidth]{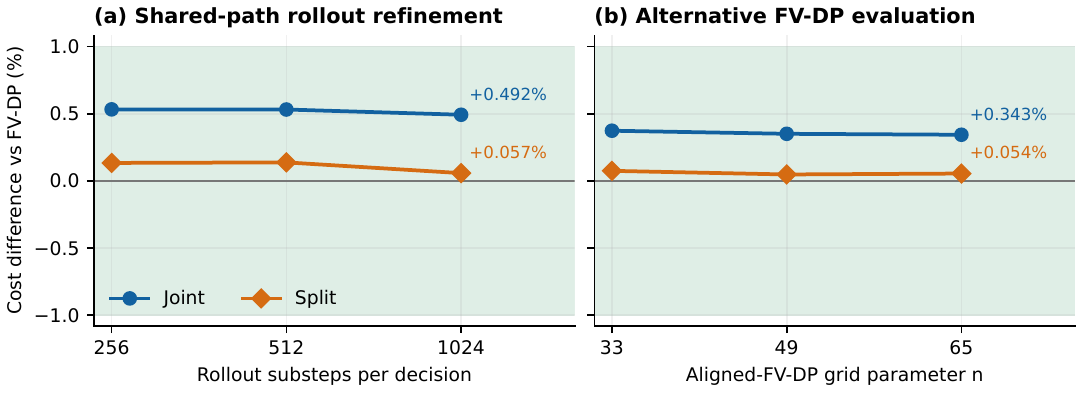}
\caption{Frozen strong-noise policies under two evaluator families. Curves
show point-estimate cost differences from the same frozen FV-DP policy;
shading marks the $\pm1\%$ comparison band. Paired equivalence is established
at the displayed rollout resolutions (Table~\ref{tab:r2-headline-refinement}).
The FV-DP panel gives deterministic finite-model differences
(Table~\ref{tab:r2-headline-alternative}).
Both families retain small relative gaps.}
\label{fig:performance-refinement}
\end{figure}

\begin{table}[H]\centering\scriptsize

\begin{tabular}{rrrrrrr}
\toprule
Evaluator $n$ & $J^*$ & FV-DP cost & Joint cost & Split cost & Joint diff.(\%) & Split diff.(\%)\\\midrule
33 & 0.7715 & 0.7715 & 0.7743 & 0.7720 & +0.373 & +0.074\\
49 & 0.7694 & 0.7694 & 0.7721 & 0.7698 & +0.350 & +0.047\\
65 & 0.7685 & 0.7685 & 0.7711 & 0.7689 & +0.343 & +0.054\\
\bottomrule\end{tabular}
\caption{Alternative aligned-FV-DP evaluations of the same frozen strong-noise policies, constructed with $n=33$ for FV-DP and $n=49$ for Joint and Split. The first column gives evaluator resolution. $J^*$ is the finite-model optimum. Differences are relative to the frozen FV-DP policy on the same reference.}
\label{tab:r2-headline-alternative}
\end{table}
Figure~\ref{fig:performance-refinement} summarizes the two refinement studies
for the same frozen policies. Panel (a) shows how their relative costs
change as shared-path rollout resolution increases; panel (b) shows the
corresponding comparisons across the aligned-FV-DP evaluation meshes.
Both families retain small relative cost differences across the tested
resolutions, and the shared-path rollout supports the declared paired
equivalence criterion.

\subsection{Fixed-suite confidence bounds and paired refinement changes}
Each fixed-suite case evaluates FV-DP, Joint and Split on 2,048 shared
paths at 256 and 512 integration substeps per decision interval. The frozen
strong-noise follow-up adds a 1,024-substep evaluation of the same policies.
Table~\ref{tab:r2-suite-bounds} gives the adjusted paired bounds for every
fixed-suite case. Both SVI policies meet the equivalence conditions in the
zero-friction, weak-friction and strong-noise cases. The boundary-case
cost estimates lie below the lower edge of the equivalence band, so its
NE labels accompany favorable cost estimates.

{\scriptsize
\setlength{\LTcapwidth}{\linewidth}
\begin{table}[!htbp]\centering\scriptsize
\begin{tabular}{llrrrrrrl}
\toprule
Case & Method & Mean $D_-$ & SE & Lower & Mean $D_+$ & SE & Upper & Status\\\midrule

Zero friction & Joint & +7.2049 & +0.6688 & +5.3762 & -4.4289 & +0.6758 & -2.5810 & E\\
Zero friction & Split & +5.8751 & +0.2746 & +5.1243 & -5.7586 & +0.2756 & -5.0051 & E\\
Weak friction & Joint & +7.3586 & +0.4716 & +6.0690 & -7.7577 & +0.4765 & -6.4548 & E\\
Weak friction & Split & +7.1748 & +0.3087 & +6.3306 & -7.9415 & +0.3120 & -7.0885 & E\\
Strong noise/coupling & Joint & +11.8947 & +1.0320 & +9.0728 & -3.6411 & +1.0395 & -0.7988 & E\\
Strong noise/coupling & Split & +8.8337 & +0.6312 & +7.1079 & -6.7020 & +0.6380 & -4.9576 & E\\
Boundary, discounted & Joint & -8.3363 & +1.0644 & -11.2467 & -18.6763 & +1.0789 & -15.7262 & NE\\*
Boundary, discounted & Split & -9.6100 & +1.1250 & -12.6863 & -19.9500 & +1.1407 & -16.8309 & NE\\*
\bottomrule
\end{tabular}
\caption{All original fixed-suite adjusted equivalence contrasts at 512 substeps. Every displayed statistic is multiplied by $10^3$. Bounds use $z=\mathsf\Phi^{-1}(1-0.05/16)$ for the declared sixteen one-sided conditions. E: equivalence established; NE: equivalence not established.}
\label{tab:r2-suite-bounds}
\end{table}
}
Table~\ref{tab:r2-headline-changes} reports paired changes in the
strong-noise policy contrasts under 256-to-512 and 512-to-1,024 refinement,
with their uncertainty. Every 256-to-512 interval contains zero.
At 512-to-1,024 refinement, the Split contrast-change intervals lie entirely
below zero, while the Joint intervals still include zero. These changes
coexist with the retained equivalence outcomes in
Table~\ref{tab:r2-headline-refinement}. No further rollout was triggered
by the prespecified descriptive stopping check: every 1,024-substep
equivalence bound lies farther than twice its paired 512-to-1,024
contrast-change standard error from zero.

\FloatBarrier
{\scriptsize
\setlength{\LTcapwidth}{\linewidth}
\begin{table}[!htbp]\centering\scriptsize
\begin{tabular}{lllrrl}
\toprule
Refinement & Method & Contrast & Mean & SE & 95\% interval\\\midrule

256--512 & Joint & $\Delta D_-$ & -0.0737 & +0.3541 & [-0.7677, +0.6204]\\
256--512 & Joint & $\Delta D_+$ & +0.0151 & +0.3573 & [-0.6851, +0.7153]\\
256--512 & Joint & $\Delta(S-F)$ & -0.0293 & +0.3557 & [-0.7264, +0.6678]\\
256--512 & Split & $\Delta D_-$ & -0.0138 & +0.3107 & [-0.6226, +0.5951]\\
256--512 & Split & $\Delta D_+$ & +0.0750 & +0.3143 & [-0.5410, +0.6909]\\
256--512 & Split & $\Delta(S-F)$ & +0.0306 & +0.3125 & [-0.5818, +0.6430]\\
512--1024 & Joint & $\Delta D_-$ & -0.3525 & +0.2780 & [-0.8975, +0.1925]\\
512--1024 & Joint & $\Delta D_+$ & -0.2883 & +0.2800 & [-0.8370, +0.2604]\\
512--1024 & Joint & $\Delta(S-F)$ & -0.3204 & +0.2790 & [-0.8672, +0.2264]\\
512--1024 & Split & $\Delta D_-$ & -0.6545 & +0.2724 & [-1.1884, -0.1205]\\
512--1024 & Split & $\Delta D_+$ & -0.5903 & +0.2743 & [-1.1280, -0.0525]\\*
512--1024 & Split & $\Delta(S-F)$ & -0.6224 & +0.2734 & [-1.1582, -0.0865]\\*
\bottomrule
\end{tabular}
\caption{Paired changes in strong-noise comparison contrasts. Values are multiplied by $10^3$; the intervals are descriptive pointwise $\overline\Delta\pm1.9600\,\mathrm{SE}(\Delta)$. Brownian coupling is retained within each pair.}
\label{tab:r2-headline-changes}
\end{table}
}
Table~\ref{tab:r2-headline-level-changes} reports the corresponding changes
in absolute mean costs. All three policies show decreasing costs under
both refinements, with every displayed interval below zero. Retained
equivalence outcomes therefore coexist with continuing changes in the
evaluated cost levels.

\FloatBarrier
\begin{table}[H]\centering\scriptsize

\begin{tabular}{llrrl}
\toprule
Refinement & Method & Mean & SE & 95\% interval\\\midrule
256--512 & FV-DP & -4.4367 & +0.2471 & [-4.9210, -3.9523]\\
256--512 & Joint & -4.4660 & +0.2746 & [-5.0041, -3.9278]\\
256--512 & Split & -4.4060 & +0.2142 & [-4.8259, -3.9862]\\
512--1024 & FV-DP & -3.2097 & +0.1691 & [-3.5412, -2.8782]\\
512--1024 & Joint & -3.5301 & +0.2297 & [-3.9804, -3.0798]\\
512--1024 & Split & -3.8321 & +0.2247 & [-4.2726, -3.3916]\\
\bottomrule\end{tabular}
\caption{Paired absolute-cost changes for the same strong-noise paths, multiplied by $10^3$. All three policy costs can change together even when their relative differences change little.}
\label{tab:r2-headline-level-changes}
\end{table}

\FloatBarrier
\clearpage
\section{Triangular benchmark: transition and invariant-law diagnostics}\label{supp:transition}
The diagnostics below concern the two-dimensional model in
\eqref{eq:benchmark-domain}--\eqref{eq:benchmark-potential}, with
$b(x,a)=a$ and $\Sigma=\sigma\mathbb{I}_2$.
\subsection{Continuous invariant reference}

For $\sigma>0$ and a constant action $a$, the finite potential after
incorporating the constant control is
\[
 U_a(x)=\gamma\|x\|^2/2+\kappa|x_1-x_2|-a\cdot x.
\]
Define its normalizing constant by
\[
 Z_a=\int_{\mathcal{C}}\exp[-2U_a(y)/\sigma^2]\,dy.
\] The continuous
reflected diffusion has invariant density with respect to area measure
\begin{equation}
 p_a(x)=Z_a^{-1}\exp[-2U_a(x)/\sigma^2],\qquad x\in \mathcal{C}.
 \label{eq:invariant-density}
\end{equation}
Indeed, with $D=\sigma^2/2$, the generator away from the interface is
$Dp_a^{-1}\nabla\cdot(p_a\nabla f)$. Integration by parts in the two
halves gives zero exterior flux and cancelling interface flux because the
density is continuous. This also identifies the symmetric weak generator.
With nondegenerate noise, the compact connected reflected model has a
positive-time density; a bounded-drift change of measure from reflected
Brownian motion also excludes atoms on the diagonal and boundary. This is distinct from the unavoidable atoms of a state grid:
pre-remapping atom frequencies and fixed-width band probabilities provide
separate diagnostics.
\subsection{Structural checks and pre-remapping atoms}
\label{sec:structural-checks}
An independently enumerated active-set projection verifies the joint
resolvent over 1008 inputs, including $\gamma=0$, $\kappa=0$, equal
coordinates and capacity saturation; its largest coordinate disagreement
is $3.33\times10^{-16}$. The separate nonbinary-composition audit uses
$m=3$ for proximal Euler and $m=5$ for splitting with $\beta=0.7$.
Comparison against direct chronological microstep composition gives maximum
kernel and reward discrepancies $5.56\times10^{-16}$ and
$5.56\times10^{-17}$, respectively; all tested final rows are nonnegative
and their maximum sum defect is $3.33\times10^{-16}$. These checks isolate
algebraic assembly, including asymmetric reward phases, from physical
transition accuracy.

We also examine discrete proximal atoms without any state-grid remapping.
With $(\gamma,\kappa,\sigma)=(0.4,4,0.25)$, zero action and initial state
$(0.5,0.5)$, 20000 shared paths are simulated to the same physical time
$0.1$ using aggregated increments from 64 finest substeps. Table
\ref{tab:fixed-time-atoms} reports event frequencies. A diagonal atom is
exact coordinate equality; capacity equality allows $10^{-13}$ for
floating-point addition. Bands have fixed width $0.01$ in the displayed
sum/gap coordinates.
The largest empirical standard error in this table is $0.0035$.
Refinement reduces the exact diagonal and capacity atom frequencies, while
the band probabilities remain at least as large as the corresponding atom
probabilities. These quantities distinguish numerical collapse onto an
interface from concentration near it.
\begin{table}[H]\centering\small

\begin{tabular}{rrrrrr}\toprule
$m$ & $h$ & Diagonal atom & $|X_1-X_2|\leq.01$ & Capacity atom & $X_1+X_2\geq.99$\\\midrule
1 & 0.1000 & 1.0000 & 1.0000 & 0.3614 & 0.3977\\
4 & 0.0250 & 0.9999 & 1.0000 & 0.1878 & 0.2275\\
16 & \ensuremath{6.2500\times10^{-3}} & 0.9230 & 0.9662 & 0.0934 & 0.1330\\
64 & \ensuremath{1.5625\times10^{-3}} & 0.5759 & 0.8446 & 0.0483 & 0.0892\\
\bottomrule\end{tabular}
\caption{Fixed-time pre-remapping proximal diagnostics, 20000 coupled paths.
Entries are empirical event frequencies for the discrete proximal scheme.
The continuous nondegenerate model has no diagonal or boundary atom.}
\label{tab:fixed-time-atoms}
\end{table}

\FloatBarrier
\clearpage
\section{Triangular benchmark: remapping and interpolation diagnostics}
\label{sec:supp-remapping}
The refinement sequence and matched policies were fixed before these
diagnostics. Historical matched costs are reused for an explanatory ablation.

\subsection{Remapping: a matched ablation and limited joint refinement}
\label{sec:remapping-numerics}
The covariance mechanism in Lemma~\ref{lem:remapping-covariance} is visible
without policy optimization. Here $\signedgap=x_1-x_2$ denotes the signed coordinate gap,
and $\E \signedgap^2$ is its second moment under the transition law being examined.
At $x=(0.25,0.25)$, zero held action,
$(\gamma,\kappa,\sigma)=(0.4,4,0.25)$, $h=0.025$, $n=33$ and
seven Gaussian nodes per axis, the raw joint and split updates give
$\E \signedgap^2=1.2104\times10^{-7}$ and $6.7403\times10^{-5}$, respectively.
Descending interpolation immediately enlarges these gap moments;
fusion alignment largely removes this particular change
(Table~\ref{tab:r2-remapping-ablation}). The trace of the added covariance
is the same for the two triangulations in this diagnostic, about
$3.14\times10^{-4}$: alignment redistributes variance into the tangential
direction.

The matched policy pairs use the same 561 feasible nodes, nine actions
$\{-8,0,8\}^2$, decision interval $0.1$, $m=4$, $q_{\mathrm{GH}}=7$, pruning
$10^{-14}$, horizon $2$, capacity $1$, discount $0$, effort weight
$0.0125$ and terminal weight $0.5$. Only the triangulation in transitions
and off-grid action-value reconstruction changes. Their common
FV-DP evaluations at $n=33$ and $n=49$ are retained.
Table~\ref{tab:r2-remapping-ablation} summarizes the moment, policy-cost
and storage comparisons. Fusion alignment sharply reduces the remapped
gap moment and reduces retained storage, while the FV-DP-evaluated policy
costs change only slightly. The local moment improvement therefore has a
much larger effect on this diagnostic than on the measured policy objective.

\begin{table}[H]\centering\small

\begin{tabular}{llrrr}\toprule
Scheme & Mesh & Remapped $\E \signedgap^2$ & FV-DP policy cost & Kernel MiB\\\midrule
Joint & D & $4.565\times10^{-4}$ & 0.6667 & 8.359\\
Joint & F & $1.629\times10^{-7}$ & 0.6667 & 7.995\\
Split & D & $5.216\times10^{-4}$ & 0.6687 & 9.307\\
Split & F & $8.299\times10^{-5}$ & 0.6687 & 9.153\\
\bottomrule\end{tabular}
\caption{Matched interpolation ablation. D: descending diagonals; F: fusion-aligned diagonals.
Local moments follow the same raw quadrature endpoints. Cost uses the common
archived FV-DP evaluator with $n=49$. Storage is the nine retained interval-kernel arrays
in compressed sparse row (CSR) format, excluding policy tables, temporaries
and process memory; one MiB is $2^{20}$ bytes.}
\label{tab:r2-remapping-ablation}
\end{table}

A short joint-refinement path uses $(n,h)=(17,0.025),(33,0.0125),
(65,\ensuremath{6.2500\times10^{-3}})$, so the maximum triangle-diameter ratio
$\Delta_{\mathrm{mesh}}^2/h$ halves at each step. First consider the exact
reflected heat subproblem, $\gamma=\kappa=0$, $a=0$, $\sigma=0.35$,
$x_0=(0.25,0.125)$, capacity $M_{\mathcal{C}}=1$ and fixed horizon $T=0.4$ with decision interval
$0.1$. The modes
\[
 f_1=\cos(2\pi x_1)+\cos(2\pi x_2)
 \quad\text{and}\quad f_2=\cos(\pi x_1)\cos(\pi x_2)
\]
have exact expectations
$e^{-2\pi^2\sigma^2 T}f_1(x_0)$ and
$e^{-\pi^2\sigma^2 T}f_2(x_0)$. Table~\ref{tab:r2-joint-refinement}
shows decreasing errors on this path. At the finest mesh and time step,
increasing the quadrature count to 31 reduces both mode errors below
$0.3\%$. Quadrature accuracy remains important after mesh and time refinement.

\begin{table}[!htbp]\centering\small

\begin{tabular}{rrrrrr}\toprule
$n$ & $h$ & $q_{\mathrm{GH}}$ & $\Delta_{\mathrm{mesh}}^2/h$ & Error in $f_1$ (\%) & Error in $f_2$ (\%)\\\midrule
17 & 0.025 & 11 & 0.3125 & 11.698 & 7.491\\
33 & 0.0125 & 11 & 0.1563 & 5.734 & 3.609\\
65 & \ensuremath{6.2500\times10^{-3}} & 11 & 0.0781 & 4.221 & 2.737\\
65 & \ensuremath{6.2500\times10^{-3}} & 21 & 0.0781 & 4.159 & 2.661\\
65 & \ensuremath{6.2500\times10^{-3}} & 31 & 0.0781 & 0.265 & 0.159\\
\bottomrule\end{tabular}
\caption{Fixed-action heat diagnostic with descending interpolation. Errors are
relative percentages against exact mode expectations.}
\label{tab:r2-joint-refinement}
\end{table}

For the nonsmooth fixed-action stationary problem with
$(\gamma,\kappa,\sigma)=(0.4,0.4,0.35)$ and $a=(0.1,0.1)$,
refining from $(n,h)=(17,0.025)$ to $(65,\ensuremath{6.2500\times10^{-3}})$, with
$q_{\mathrm{GH}}=11$, reduces the relative $\E \signedgap^2$ error from
$51.8\%$ to $14.4\%$ for Joint and from $46.9\%$ to $13.3\%$ for Split.
At the fine setting,
$q_{\mathrm{GH}}=11,21,31$ gives joint gap-moment errors $14.4\%,11.7\%,13.8\%$. The following subsections give every setting and the invariant-law checks.
These diagnostics support joint mesh/time refinement and separate quadrature
checks.

\FloatBarrier
\subsection{Mesh validity and covariance checks}
For each $n=17,33,65$, both triangulations have the same feasible nodes,
$(n-1)^2$ nondegenerate triangles, area $1/2$, $3(n-1)$ boundary edges
on the physical boundary, and exactly two incident triangles on each
interior edge. All barycentric weights are nonnegative. Across 20,000
random interior points, all nodes, and 1,001 points on each of the capacity
and fusion lines, maximum affine-reproduction error is
$1.12\times10^{-16}$. Fusion-aligned remapping has zero measured
conditional gap variance on the fusion line. The descending fusion-line formula
\eqref{eq:remapping-fusion-gap} agrees to $8.7\times10^{-19}$.
The odd-$n$ requirement makes the fusion--capacity intersection a node;
the final boundary triangles are retained.

For the one-dimensional illustration, $\Delta=0.05$, $\sigma=0.35$ and
$q_{\mathrm{GH}}=11$, the positive Gaussian rule gives
$\sum_rw_r|\xi_r|=0.7382$. The exact Gaussian value is
$\sqrt{2/\pi}\approx0.7979$. At $h=10^{-4},10^{-5},10^{-6},10^{-7}$,
the remapped variance rates are respectively
1.2919, 4.0854, 12.9191, 40.8538, whereas the intended rate is $\sigma^2=0.1225$.
The finite-rule small-step formula agrees to relative error below
$10^{-12}$. This computation separates a demonstrable remapping mechanism
from errors due to the underlying quadrature rule.

\subsection{Continuous stationary reference and finite-kernel law}
For the nonsmooth fixed-action task, set $M_{\mathcal{C}}=1$,
$(\gamma,\kappa,\sigma)=(0.4,0.4,0.35)$ and $a=(0.1,0.1)$.
Write $s=x_1+x_2$ and $\signedgap=x_1-x_2$ for the sum and signed
gap. The continuous invariant density is proportional on the triangle to
\[
 \exp\bigl\{-2[\gamma\|x\|^2/2+\kappa|x_1-x_2|-a\cdot x]/\sigma^2\bigr\}.
\]
Tensor Gauss--Legendre integration separately on $\signedgap\geq0$ and $\signedgap\leq0$
avoids integrating across the cusp with one polynomial rule. We use orders
120, 240 and 480.
Table~\ref{tab:stationary-quadrature} reports the resulting invariant
moments. The largest adjacent-order change is $4.6\times10^{-15}$,
indicating stabilization of the continuous reference integral at the
tested orders.

\begin{table}[H]\centering\small
\begin{tabular}{rrrrr}\toprule
Order & $\E s$ & $\E \signedgap^2$ & $\E s^2$ & Max. change $\times10^{15}$\\\midrule
120 & 0.5492 & 0.0255 & 0.3642 & ---\\
240 & 0.5492 & 0.0255 & 0.3642 & 1.0547\\
480 & 0.5492 & 0.0255 & 0.3642 & 4.5519\\
\bottomrule\end{tabular}
\caption{Continuous invariant moments at three Gauss--Legendre quadrature
orders. The final column is the largest absolute change across
the three moments from the preceding order, multiplied by $10^{15}$ and
computed before rounding.}
\label{tab:stationary-quadrature}
\end{table}

For every finite SVI kernel, strongly connected components of the graph of
strictly positive transitions are inspected before solving. Every tested
kernel has exactly one closed communicating class. Only the historical
split kernel with $n=33,h=0.1,q_{\mathrm{GH}}=11$ has transient states: two vertices,
with a 559-state closed class. Every other tested kernel is irreducible.
Let $P$ denote the finite transition matrix restricted to this class,
$\mathbb{I}$ its identity matrix, $\mu$ the column vector of stationary masses,
and $\boldsymbol1$ the vector of ones. Stationary mass is obtained by replacing one equation of
$(P^\top-\mathbb{I})\mu=0$ on the closed class with $\boldsymbol1^\top\mu=1$
and using a sparse direct solve, with zero mass on transient states.
The stationary approximation must have nonnegative mass up to $10^{-10}$ and
$\|\mu^\top P-\mu^\top\|_1<10^{-10}$ after normalization. Observed residuals are at most
$3.6\times10^{-15}$ and normalization errors at most
$2.3\times10^{-16}$. Tiny negative roundoff, if present, is clipped before
normalization and the reported residual is checked afterwards.

Table~\ref{tab:r2-stationary} reports the stationary moments and errors
across all tested settings. Reducing the time step on a fixed mesh can
enlarge the gap-moment error, whereas joint mesh/time refinement reduces
that error along the reported path. The fine-mesh quadrature results
remain nonmonotone, supporting separate checks of spatial, temporal and
quadrature error.

{\small
\setlength{\LTcapwidth}{\linewidth}
\renewcommand{\arraystretch}{0.94}
\setlength{\LTpost}{0pt}
\begin{longtable}{llrrrrrr}
\toprule Scheme & Mesh & $n$ & $h$ & $q_{\mathrm{GH}}$ & $\E s$ & Error (\%) & Error in $\E \signedgap^2$ (\%)\\\midrule
\endfirsthead
\toprule Scheme & Mesh & $n$ & $h$ & $q_{\mathrm{GH}}$ & $\E s$ & Error (\%) & Error in $\E \signedgap^2$ (\%)\\\midrule
\endhead
\bottomrule
\endfoot
\endlastfoot

\multicolumn{8}{l}{\textit{Historical fixed-mesh kernels}}\\*
Joint & D & 17 & 0.1 & 11 & 0.5298 & 3.530 & 1.297\\
Joint & D & 17 & 0.025 & 11 & 0.5523 & 0.562 & 51.790\\
Joint & D & 17 & \ensuremath{6.2500\times10^{-3}} & 11 & 0.5957 & 8.468 & 194.335\\
Split & D & 17 & 0.1 & 11 & 0.5597 & 1.917 & 18.176\\
Split & D & 17 & 0.025 & 11 & 0.5656 & 2.986 & 46.851\\
Split & D & 17 & \ensuremath{6.2500\times10^{-3}} & 11 & 0.6054 & 10.242 & 173.553\\
Joint & D & 33 & 0.1 & 11 & 0.5276 & 3.937 & 14.183\\
Joint & D & 33 & 0.025 & 11 & 0.5421 & 1.297 & 11.143\\
Joint & D & 33 & \ensuremath{6.2500\times10^{-3}} & 11 & 0.5563 & 1.301 & 41.563\\
Split & D & 33 & 0.1 & 11 & 0.5578 & 1.565 & 6.496\\
Split & D & 33 & 0.025 & 11 & 0.5551 & 1.078 & 13.742\\
Split & D & 33 & \ensuremath{6.2500\times10^{-3}} & 11 & 0.5628 & 2.475 & 37.170\\
\multicolumn{8}{l}{\textit{Joint mesh/time refinement}}\\*
Joint & D & 17 & 0.025 & 11 & 0.5523 & 0.562 & 51.790\\
Joint & F & 17 & 0.025 & 11 & 0.5500 & 0.140 & 43.516\\
Split & D & 17 & 0.025 & 11 & 0.5656 & 2.986 & 46.851\\
Split & F & 17 & 0.025 & 11 & 0.5637 & 2.651 & 41.918\\
Joint & D & 33 & 0.0125 & 11 & 0.5465 & 0.485 & 19.272\\
Joint & F & 33 & 0.0125 & 11 & 0.5459 & 0.601 & 17.322\\
Split & D & 33 & 0.0125 & 11 & 0.5560 & 1.234 & 19.445\\
Split & F & 33 & 0.0125 & 11 & 0.5555 & 1.149 & 18.277\\
Joint & D & 65 & \ensuremath{6.2500\times10^{-3}} & 11 & 0.5485 & 0.129 & 14.415\\
Joint & F & 65 & \ensuremath{6.2500\times10^{-3}} & 11 & 0.5482 & 0.171 & 13.746\\
Split & D & 65 & \ensuremath{6.2500\times10^{-3}} & 11 & 0.5544 & 0.948 & 13.342\\
Split & F & 65 & \ensuremath{6.2500\times10^{-3}} & 11 & 0.5542 & 0.918 & 12.955\\
\multicolumn{8}{l}{\textit{Fine-mesh quadrature sensitivity}}\\*
Joint & D & 65 & \ensuremath{6.2500\times10^{-3}} & 21 & 0.5474 & 0.322 & 11.743\\
Joint & F & 65 & \ensuremath{6.2500\times10^{-3}} & 21 & 0.5472 & 0.358 & 11.176\\
Split & D & 65 & \ensuremath{6.2500\times10^{-3}} & 21 & 0.5534 & 0.762 & 11.099\\
Split & F & 65 & \ensuremath{6.2500\times10^{-3}} & 21 & 0.5532 & 0.737 & 10.777\\
Joint & D & 65 & \ensuremath{6.2500\times10^{-3}} & 31 & 0.5485 & 0.134 & 13.839\\
Joint & F & 65 & \ensuremath{6.2500\times10^{-3}} & 31 & 0.5483 & 0.171 & 13.247\\
Split & D & 65 & \ensuremath{6.2500\times10^{-3}} & 31 & 0.5537 & 0.814 & 12.257\\*
Split & F & 65 & \ensuremath{6.2500\times10^{-3}} & 31 & 0.5535 & 0.791 & 11.956\\*
\bottomrule
\noalign{\penalty10000\vskip 6pt\penalty10000}
\caption{Stationary diagnostics, including all historical fixed-mesh settings
and the new joint-refinement/sensitivity settings. D/F denote descending/
fusion-aligned interpolation. Errors are absolute relative percentages;
they can be large when the target gap moment is small.}\label{tab:r2-stationary}\\
\end{longtable}
}

\begingroup
\predisplaypenalty=0
\subsection{Finite-time heat check and quadrature sensitivity}
The heat-only experiment uses $M_{\mathcal{C}}=1$, $\gamma=\kappa=0$, $a=0$,
$\sigma=0.35$ and initial state $x_0=(0.25,0.125)$. Its test functions
are
\[
 f_1(x)=\cos(2\pi x_1)+\cos(2\pi x_2)
 \quad\text{and}\quad f_2(x)=\cos(\pi x_1)\cos(\pi x_2).
\]
\endgroup
The exact expectations
of $f_i(X_T)$ at $T=0.4$ are
$\E f_1\approx0.2688$ and $\E f_2\approx0.4028$.
Both triangulations use identical raw reflected-heat endpoints,
quadrature rules and number of microsteps. The action remains fixed throughout.
Table~\ref{tab:heat-quadrature} reports the mode errors for both
triangulations. The meshes agree for the separable mode $f_1$, while
fusion alignment gives slightly smaller errors for the cross-coordinate
mode $f_2$. At the finest mesh, raising the quadrature count from 21 to 31
reduces both mode errors below $0.3\%$.

{\small
\setlength{\LTcapwidth}{\linewidth}
\begin{longtable}{lrrrrr}
\toprule
Mesh & $n$ & $h$ & $q_{\mathrm{GH}}$ & Error in $f_1$ (\%) & Error in $f_2$ (\%)\\\midrule
\endfirsthead
\toprule
Mesh & $n$ & $h$ & $q_{\mathrm{GH}}$ & Error in $f_1$ (\%) & Error in $f_2$ (\%)\\\midrule
\endhead
\bottomrule
\endfoot
\endlastfoot

D & 17 & 0.025 & 11 & 11.6975 & 7.4915\\
F & 17 & 0.025 & 11 & 11.6975 & 7.1662\\
D & 33 & 0.0125 & 11 & 5.7338 & 3.6092\\
F & 33 & 0.0125 & 11 & 5.7338 & 3.5294\\
D & 65 & \ensuremath{6.2500\times10^{-3}} & 11 & 4.2214 & 2.7371\\
F & 65 & \ensuremath{6.2500\times10^{-3}} & 11 & 4.2214 & 2.6979\\
D & 65 & \ensuremath{6.2500\times10^{-3}} & 21 & 4.1586 & 2.6607\\
F & 65 & \ensuremath{6.2500\times10^{-3}} & 21 & 4.1586 & 2.6266\\
D & 65 & \ensuremath{6.2500\times10^{-3}} & 31 & 0.2654 & 0.1592\\*
F & 65 & \ensuremath{6.2500\times10^{-3}} & 31 & 0.2654 & 0.1576\\*
\bottomrule
\noalign{\penalty10000\vskip 6pt\penalty10000}
\caption{Finite-time reflected-heat errors under mesh, time-step and quadrature refinement. D/F denote descending/fusion-aligned interpolation; errors are relative percentages against the exact mode expectations.}
\label{tab:heat-quadrature}\\
\end{longtable}
}

\subsection{Matched policies, storage and construction times}
The four policies combine Joint or Split with descending or fusion-aligned
interpolation. All use $n=33$, $m=4$ and $q_{\mathrm{GH}}=7$ in the
coupled case with $\kappa=4$. The shared task parameters are specified in
Section~\ref{sec:remapping-numerics}.

Table~\ref{tab:matched-policy-storage} compares the matched policy costs,
construction times and retained storage. Fusion alignment reduces stored
kernel size by about $4.35\%$ for Joint and $1.65\%$ for Split, with nearly
unchanged evaluated policy costs. The recorded single-build times are
slightly higher with alignment.

\begin{table}[!htbp]\centering\small
\begin{tabular}{llrrrr}\toprule
Scheme & Mesh & \shortstack{FV-DP cost\\$n=33$} & \shortstack{FV-DP cost\\$n=49$} & New build (s) & Kernel MiB\\\midrule
Joint & D & 0.6707 & 0.6667 & 0.2024 & 8.359\\
Joint & F & 0.6707 & 0.6667 & 0.2115 & 7.995\\
Split & D & 0.6733 & 0.6687 & 0.2367 & 9.307\\
Split & F & 0.6733 & 0.6687 & 0.2495 & 9.153\\
\bottomrule\end{tabular}

\caption{Matched policy costs, construction times and retained interval-kernel storage. D/F denote descending/fusion-aligned interpolation; costs use the stated FV-DP evaluators.}
\label{tab:matched-policy-storage}
\end{table}

Let $Z$ be the raw numerical endpoint and $Y$ its barycentrically
remapped node, with signed gaps $\signedgap_Z=Z_1-Z_2$ and $\signedgap_Y=Y_1-Y_2$.
Recall that $M_\Delta(z)$ is the conditional remapping covariance in
\eqref{eq:remapping-covariance}. The remapping-only gap change satisfies
\[
 \E \signedgap_Y^2-\E \signedgap_Z^2=(1,-1)\E[M_\Delta(Z)](1,-1)^\top
\]
to numerical precision, while its covariance matrix is positive semidefinite. The
joint raw quadrature places mass $0.9999$ on the fusion line and
splitting places mass $0.9664$ there. These are masses of the
pre-remapping quadrature distributions.

\FloatBarrier
\clearpage
\section{Real-data-calibrated control: electromechanical positioning system}
\label{sec:emps-performance}
\subsection{Calibrated dynamics and tracking objective}
\label{sec:emps}
The EMPS benchmark supplies real experimental data comprising encoder position,
reference position and actuator signals \citep{emps}. Calibration on the first
16 seconds gives mass $94.908$ kg, viscous friction $197.448$ Ns/m,
Coulomb friction $20.758$ N and force offset $-3.024$ N. The remaining
8.84 seconds provide the reference segment used to tune proportional feedback;
the full simulation reuses that reference program. Filtering, physical units,
dependence-aware residual diagnostics and selection records are in
Section~\ref{supp:emps-setup}.

Let $V_t$ denote physical velocity in m/s, $\nu_t$ the actuator command
in volts, and $v_s=0.125$ m/s the velocity normalization scale. The
dimensionless state is $X_t=V_t/v_s$, and the compensated normalized input is
\[
 a_t\approx(35.1507\nu_t+3.024)/(0.125\times94.908).
\]
The scalar working model is
\[
 dX_t+\bigl(\gamma X_t+\kappa\partial|X_t|\bigr)\,dt
 \ni a_t\,dt+\sigma\,dW_t,
\]
where $W$ is now a one-dimensional standard Brownian motion and
$\partial|x|=\operatorname{Sign}(x)$. Its state space is $\R$; the
velocity interval used by the FV-DP solver is a numerical truncation.
The calibrated working model has
\[
 (\gamma,\kappa,\sigma)=(2.0804,1.7497,0.0224).
\]
Writing $A=29.3743$, the common symmetric action range $[-A,A]$ corresponds to
voltages approximately $[-10,9.8279]$ V, a conservative subset of the
physical $\pm10$ V bound. All methods deploy 81 actions at $\delta=.02$ s,
start at rest and use $T=24.84$ s. For $t\in[t_j,t_{j+1})$, let $r_j$
be the recorded reference velocity averaged over that interval and divided
by $v_s$. Let $r_T$ denote the separately specified normalized terminal
target. For each deployed policy, the expected total cost is
\[
J=\E\left[\int_0^T\bigl\{(X_t-r_j)^2+.01(a_j/A)^2\bigr\}\,dt
             +.1(X_T-r_T)^2\right]
 \quad\text{and}\quad r_T=-0.3369.
\]
These quadratic costs satisfy the growth condition of
Section~\ref{sec:model}, since the recorded reference is bounded and
the action set is finite.
The effort penalty concerns compensated input.
The original rollout gives Joint/Split construction ratios $2.38/2.97$
against the fitted FV-DP comparator and approximately $15.25\%/15.73\%$ lower mean cost than tuned
proportional feedback. In the proportional-controller family, $K$ is the
tracking-error gain and $c$ multiplies Coulomb-friction compensation.
Expanded gain tuning retains $K=80,c=1$.
The following comparison addresses numerical accuracy of those frozen
policies.
\subsection{Weighted error control for the unbounded velocity model}
\label{sec:emps-weighted-errors}
Use $w(x)=1+x^4$ in Theorem~\ref{thm:policy-error}. This weight
accommodates quadratic tracking costs while keeping the physical state
space equal to $\R$. The finite velocity grid remains a numerical
approximation. To compare kernels on the same domain, interpret each
planner's transition rows and interval costs by their piecewise-linear
state interpolation on the grid and constant endpoint extension outside
it, and extend the terminal interpolant in the same way. The resulting
numerical kernels are supported on the finite grid. Their Bellman value
functions are bounded and globally Lipschitz: each action value is
piecewise affine with finitely many slopes, constant beyond the endpoints,
and finite minima preserve a common Lipschitz bound.

For completeness, the required exact-kernel moment control follows
from the dissipative scalar dynamics. For a held action $|a|\leq A$,
It\^o's formula applied to $w$ has drift
\[
 \mathcal L^a w(x)=4ax^3-4\gamma x^4-4\kappa|x|^3+6\sigma^2x^2.
\]
At zero the subgradient term contributes zero. Young's inequalities give
\[
 4A|x|^3\leq3\gamma x^4+\frac{A^4}{\gamma^3}
 \quad\text{and}\quad
 6\sigma^2x^2\leq\gamma x^4+\frac{9\sigma^4}{\gamma}.
\]
Since $\gamma>0$ and $\kappa\geq0$, define
\[
 C_4=\frac{A^4}{\gamma^3}+\frac{9\sigma^4}{\gamma},
 \qquad \mathcal L^a w(x)\leq C_4.
\]
Stopping on bounded intervals, taking expectations, and then using Fatou's
lemma yields, for every $t\geq0$,
\[
 \E_x^a w(X_t)\leq w(x)+C_4t.
\]
In particular, every held-action kernel satisfies
\[
 P_j^a w(x)\leq w(x)+C_4\delta\leq M w(x),
 \qquad M=1+C_4\delta.
\]
This bound also holds conditionally for any admissible bounded action,
so it controls moment propagation through the feedback decisions.

The remaining weighted discrepancies can be separated into a compact
region and explicit tails. Choose $R\geq1$ so that $[-R,R]$ contains the numerical grid,
let $G=\|\widehat g\|_\infty$ and
$H_j=\sup_{x,a}|\widehat c_j^a(x)|$, and take finite constants
$C_g,C_{c,j}$ such that
\[
 |g(x)|\leq C_g(1+x^2)
 \quad\text{and}\quad |c_j^a(x)|\leq C_{c,j}(1+x^2).
\]
These growth bounds follow from the bounded reference and actions and
the second-moment estimate
\[
 \E_x^a X_t^2\leq(x^4+C_4t)^{1/2}\leq x^2+(C_4t)^{1/2}.
\]
For $|x|>R$, the terminal and cost discrepancies satisfy
\[
 \frac{|g(x)-\widehat g(x)|}{w(x)}
 \leq\frac{2C_g}{R^2}+\frac{G}{R^4}
 \quad\text{and}\quad
 \frac{|c_j^a(x)-\widehat c_j^a(x)|}{w(x)}
 \leq\frac{2C_{c,j}}{R^2}+\frac{H_j}{R^4}.
\]
Any coupling with the numerical law, which is supported in $[-R,R]$,
gives the transition estimate
\[
 W_1(P_j^a(x,\cdot),\widehat P_j^a(x,\cdot))
 \leq\E_x^a|X_\delta|+R\leq M^{1/4}w(x)^{1/4}+R.
\]
Consequently,
\[
 \sup_{|x|>R,\,a}
 \frac{W_1(P_j^a(x,\cdot),\widehat P_j^a(x,\cdot))}{w(x)}
 \leq\frac{M^{1/4}+1}{R^3}.
\]
On $[-R,R]$, the growth and moment bounds and finite-grid numerical
values make each weighted supremum finite. Combining compact-region
bounds with the displayed tails therefore provides finite constants
$e_g,\varepsilon_{c,j},\varepsilon_{P,j}$ in
Theorem~\ref{thm:policy-error}. At the experimental initial state $x_0=0$,
$w(x_0)=1$.

The common-action model is the 81-action extension in
\eqref{eq:deployment-model-extension}, and its deployment residual is
bounded by \eqref{eq:deployment-residual-bound}. The extension also has
an explicit action-interpolation contribution to the model error.
Let $r_{\max}=\sup_j|r_j|$ for the normalized recorded reference and set
\[
 \chi_s=\frac{1-e^{-\gamma s}}{\gamma}.
\]
Under synchronous Brownian coupling, the dissipative drift and monotonicity
of $\operatorname{Sign}$ imply
\[
 |X_s^{x,a}-X_s^{x,a'}|\leq\chi_s|a-a'|
 \quad\text{and}\quad
 W_1(P_s^a(x,\cdot),P_s^{a'}(x,\cdot))\leq\chi_s|a-a'|.
\]
Indeed, the absolute difference is absolutely continuous, with derivative
at most $-\gamma|X_s^{x,a}-X_s^{x,a'}|+|a-a'|$ almost everywhere
and zero initial difference.
For the quadratic running cost, the factorization of the difference of
two squares and the fourth-moment bound give
\[
 \frac{|c_j^a(x)-c_j^{a'}(x)|}{w(x)}
 \leq L_{c,w}|a-a'|,
\]
where
\[
 L_{c,w}=\int_0^\delta e^{-\beta s}
 \left[2\chi_s\bigl\{(1+C_4s)^{1/4}+r_{\max}\bigr\}
                        +\frac{0.02}{A}\right]ds.
\]
Here the effort term follows from
$0.01|a^2-(a')^2|/A^2\leq(0.02/A)|a-a'|$, and the tracking term
uses $\E_x^a|X_s|\leq(1+C_4s)^{1/4}w(x)^{1/4}$ and $w\geq1$.
If $\varepsilon_{P,j}^{\mathrm{opt}}$ and
$\varepsilon_{c,j}^{\mathrm{opt}}$ bound the weighted discrepancies of
the coarse-action model on all states, including state interpolation and
endpoint extension, then valid full-deployment bounds are
\[
 \varepsilon_{P,j}=\varepsilon_{P,j}^{\mathrm{opt}}
                  +\frac{\chi_\delta\Delta a}{2}
 \quad\text{and}\quad
 \varepsilon_{c,j}=\varepsilon_{c,j}^{\mathrm{opt}}
                  +\frac{L_{c,w}\Delta a}{2}.
\]
To see this, an action $a=u_i+\theta\Delta a$ is interpolated with
weights $1-\theta$ and $\theta$. Their weighted action distance from $a$
is $2\theta(1-\theta)\Delta a\leq\Delta a/2$. Convexity of the
Wasserstein coupling bound and the interval-cost bound yield the two
estimates. Thus interpolation of numerical rows is charged to model
error, while reconstruction of commands is charged to the greedy residual.

Theorem~\ref{thm:policy-error} now compares the implemented reconstructed
policy with the exact-model optimum on the same 81-action set, using
$\zeta_j=\zeta_j^{\mathrm{bd}}$ or the tighter $\zeta_j^\star$ from
Section~\ref{sec:deployment-model}. For the rest initial state,
\[
 0\leq V_0^{\widehat\pi}(0)-V_0(0)
 \leq 2E_0+\sum_{j=0}^{N-1}(qM)^j\zeta_j.
\]
This specifies the conditional bound for each frozen planner without
changing its constructed policy. Numerical evaluation requires its
stored action-value and command arrays together with bounds on the
remaining model discrepancies. The reported mean-cost equivalence results
continue to refer to the specified policy evaluations.

\subsection{Frozen-policy comparisons and evaluator sensitivity}
The EMPS working model uses parameters calibrated from real experimental data and a recorded reference
program, with ideal velocity feedback and the conservative common voltage
restriction specified in the application setup. This is a counterfactual
numerical control study. Joint uses 201 state nodes and 64 construction
substeps per decision interval. Split uses 201 nodes and two substeps,
and FV-DP uses 401 cells with a full-interval semigroup. Each policy is
optimized over 21 actions and deployed on the common 81-action set.

The extended model \eqref{eq:deployment-model-extension} and policy formula
\eqref{eq:reconstructed-policy} identify the corresponding numerical
Bellman problem and its actual deployed policy.

These policies are held fixed during the following comparisons.

Both evaluators use the same reconstructed action table, interpolate it
linearly, quantize to the same 81 actions with
lower ties, and hold that action throughout each 20 ms decision interval.
The evaluation settings agree in the initial state $x_0=0$,
1242 decision intervals, horizon $T=24.84$ s, target sequence, drift and
noise coefficients, normalized tracking and effort terms, and normalized
terminal target $-0.3369$. The FV-DP outer boundary is numerical
zero-flux truncation; the rollout is unbounded and uses endpoint extension
of the same policy.

Table~\ref{tab:round2-emps-levels} compares the frozen policies under
rollout and FV-DP evaluation. Policy costs remain close within each
evaluator. On the fixed domain $[-2,2]$, FV-DP refinement lowers its
absolute cost levels toward the rollout values, separating relative policy
comparisons from absolute-cost sensitivity. A forward decomposition reproduces the earlier backward FV-DP
values to within $6.4\times10^{-16}$, while the original 80-step path costs
are reproduced exactly.

\begin{table}[H]\centering\small

\begin{tabular}{lrrrrr}
\toprule
Evaluator & Joint cost & Split cost & FV-DP cost & Joint(\%) & Split(\%)\\\midrule
Rollout 80 & 0.0138 & 0.0137 & 0.0138 & +0.345 & -0.224\\
Rollout 160 & 0.0138 & 0.0137 & 0.0138 & +0.339 & -0.229\\
FV-DP, 801 cells, $[-2,2]$ & 0.0169 & 0.0169 & 0.0169 & +0.133 & +0.220\\
FV-DP, 1601 cells, $[-2,2]$ & 0.0153 & 0.0152 & 0.0152 & +0.224 & +0.054\\
FV-DP, 3201 cells, $[-2,2]$ & 0.0145 & 0.0144 & 0.0144 & +0.234 & -0.136\\
FV-DP, 3201 cells, $[-4,4]$ & 0.0153 & 0.0152 & 0.0152 & +0.200 & +0.046\\
\bottomrule\end{tabular}
\caption{Frozen EMPS policies under two evaluator families. Rollout means use the same 512 paths, with Brownian-bridge refinement from 80 to 160 substeps per decision. FV-DP values are deterministic expectations of the stated finite chains. The last columns are policy-cost differences relative to the frozen FV-DP policy within each evaluator, in percent.}
\label{tab:round2-emps-levels}
\end{table}

The 160-step rollout splits each original Brownian increment with an
independent bridge, retaining the same 512 paths. Absolute means change by
$-2.484$, $-2.391$ and $-1.717$ times $10^{-6}$ for Joint, Split and FV-DP;
both SVI comparisons still establish the declared per-resolution
$\pm1\%$ equivalence. The adjusted $(D^-\text{ lower},D^+\text{ upper})$
bounds, in units of $10^{-6}$, are $(182.058,-88.762)$ and
$(103.990,-166.997)$. These results support stable relative
equivalence among the three planning methods under the tested rollout
refinements of the fitted working model.

Spatial refinement reduces the FV-DP-versus-rollout cost discrepancy substantially.
A fixed-action first interval localizes a mechanism before the policies
can diverge: every controller chooses $a=15.4215$ from zero, but the FV-DP
endpoint variance is $1.2825$, $0.6418$ and $0.3210$ times $10^{-3}$
at 801, 1601 and 3201 cells, compared with about $0.0100\times10^{-3}$
in both rollouts. On drift-dominated cells, fitted nearest-neighbor rates
therefore introduce substantial transient overdispersion at these spacings.
These component and generator diagnostics quantify spatial sensitivity.

\FloatBarrier
\clearpage
\section{Electromechanical positioning system: calibration and evaluation details}\label{supp:emps-setup}
\subsection{Calibration and original selections}
\subsubsection{Parameters calibrated from real data and fixed comparison}
The EMPS benchmark supplies real experimental data comprising reference position, encoder position and
actuator signals \citep{emps}.
We estimate mass, viscous friction, Coulomb friction and force offset using
the first 16 seconds of its primary record; the remaining 8.84 seconds are
reserved for proportional-controller tuning. The resulting model is used
for real-data-calibrated control simulations.
Let $V_t$ be the physical velocity, $\nu_t$ the voltage command,
$m_{\mathrm{phys}}>0$ the effective mass, $b\geq0$ the viscous coefficient,
$F_c\geq0$ the Coulomb-friction magnitude, and $F_0$ the constant force
offset. The gain $g_\tau$ converts voltage to force, $\sigma_v$ is the
velocity diffusion scale, and $W$ is a scalar standard Brownian motion.
The physical velocity model is
\[
 m_{\mathrm{phys}}\,dV_t+(bV_t+F_c\partial|V_t|+F_0)dt
 \ni g_\tau\nu_tdt+m_{\mathrm{phys}}\sigma_vdW_t.
\]
The fitted coefficients are $m_{\mathrm{phys}}=94.908$ kg, $b=197.448$ Ns/m, $F_c=20.758$ N, and $F_0=-3.024$ N.
The actuator gain is $g_\tau=35.1507$ N/V. Variance matching of 20 ms
residual increments gives the working diffusion scale
$\sigma_v=0.0028\,\mathrm{m}\,\mathrm{s}^{-3/2}$.
The documented $\pm10$ V command bound is enforced equally, using the common conservative symmetric compensated-action subset specified below.
With $X=V/0.125$, the normalized compensated input and deliberately
restricted symmetric bound are
\[
 a=(g_\tau\nu-F_0)/(0.125m_{\mathrm{phys}})
 \quad\text{and}\quad
 A=(10g_\tau-|F_0|)/(0.125m_{\mathrm{phys}}).
\]
All controllers use 81 deployed actions,
a 20 ms observation/action clock and the same 24.84-second horizon.
The normalized parameters are $\gamma=2.0804$, $\kappa=1.7497$,
$\sigma=0.0224$, $A=29.3743$ and $\beta=0$.

For calibration, encoder positions sampled at 1 kHz are filtered with a
fourth-order 100 Hz Butterworth zero-phase filter. Two numerical gradients
provide velocity and acceleration. The regression features and actuator force
are decimated tenfold with zero-phase filtering, and ten samples at each
decimated edge are removed. Bounded least squares imposes $m_{\mathrm{phys}}\geq1$ kg and
$b,F_c\geq0$. The known reference program defines interval-average velocity
targets $r_j$ by differencing its interpolated positions at the 20 ms clock and
dividing by the interval length and the 0.125 m/s velocity scale.
For $t\in[t_j,t_{j+1})$, let $r_j$ and $a_j$ denote the held target and
action, and write $r_T$ for the terminal target. Starting from rest,
the common expected total cost is
\[
 J=\E\left[\int_0^T\bigl\{(X_t-r_j)^2+0.01(a_j/A)^2\bigr\}dt
       +0.1(X_T-r_T)^2\right].
\]
The terminal target is the final interval-average velocity of the recorded
reference program, $-0.0421$ m/s, or $r_T=-0.3369$ in normalized units.
An initial terminal-rest mismatch was corrected after outcome inspection;
the full comparison was rerun and those superseded runs remain archived.
All DP methods receive the same known reference preview. Proportional feedback
uses tuned tracking gain and friction compensation with the same actuator bounds.
Let $K\geq0$ be the proportional tracking gain and $c\geq0$ the
friction-compensation multiplier. Before quantization to the common
81 actions, its control law is
\[
 a_j=\operatorname{clip}_{[-A,A]}\!\left[
 K(r_j-X_{t_j})+\gamma r_j+c\kappa\operatorname{sign}(r_j)\right].
\]
The 24 candidates combine $K\in\{2,5,10,20,40,80\}$ and
$c\in\{0,0.5,1,1.5\}$. Tuning selects $K=80$, $c=1$ using 128 independent
working-model paths with 20 integration substeps per interval and seed 7321,
driven by the reserved reference segment.

The primary numerical menu selects policies within 0.5\% of both FV-DP
reference values (801 and 1601 cells). The Joint menu was extended to
64 substeps after the original menu missed this threshold, before the initial
rollout outcomes. Three fresh,
interleaved serial builds measure each selected implementation.
The selected Joint configuration uses 201 state nodes, 21 optimization
actions and 64 microsteps per decision. Split uses 201 nodes, 21 actions
and two microsteps; FV-DP uses 401 cells and 21 actions. Each uses
parabolic action reconstruction followed by the common 81-action deployment
quantization. The numerical truncation interval is $X\in[-2,2]$,
corresponding to velocities in $[-0.25,0.25]$ m/s. The physical model has
state space $\R$.

\subsection{Original working-model results and their scope}
Table~\ref{tab:focused-emps} records the original 80-substep, 512-path
rollout. Joint and Split build policies $2.38$ and $2.97$ times faster than
FV-DP, with mean costs close to its evaluated cost. Their mean costs are
$15.25\%$ and $15.73\%$ below the originally tuned proportional policy.

\begin{table}[H]\centering\small

\begin{tabular}{lrrr}\toprule
Method & Mean control cost & Velocity RMSE (mm/s) & Build (s)\\\midrule
Joint & 0.0138 & 2.310 & 0.401\\
Split & 0.0137 & 2.289 & 0.322\\
FV-DP & 0.0138 & 2.300 & 0.956\\
Tuned proportional feedback & 0.0163 & 2.557 & --\\
\bottomrule\end{tabular}
\caption{EMPS working-model evaluation only: 512 shared paths.}
\label{tab:focused-emps}
\end{table}
Proportional tuning took
0.964 seconds and is separate from policy construction.
The absolute FV-DP/rollout discrepancy and its spatial sensitivity are reported
in Table~\ref{tab:round2-emps-levels}.
\subsection{Action normalization and tracking metric}
Let $v_s=0.125$ m/s. The exact transformation of the physical voltage interval is
\[
 a\in\left[\frac{-10g_\tau-F_0}{v_s m_{\mathrm{phys}}},
             \frac{10g_\tau-F_0}{v_s m_{\mathrm{phys}}}\right]
   =[-29.3743,\, 29.8841].
\]
The common symmetric menu $[-A,A]=[-29.3743, 29.3743]$ deliberately
restricts this feasible interval. It corresponds to approximately
$[-10, 9.8279]$ V.
All four competing controllers use this same restriction. The effort term
$(a/A)^2$ penalizes compensated normalized input.

For path $p=1,\ldots,P$, write $X^p_{j,k}$ for the normalized simulated
state at time $t_j+kh$, where $h=\delta/m$ and $k=0,\ldots,m$.
With $P=512$ paths, the reported physical-velocity root-mean-square
tracking error is
\[
 {\mathrm{RMSE}}_v=v_s\left\{\frac 1{PT}
 \sum_{p=1}^{P}\sum_{j=0}^{N-1}\sum_{k=0}^{m-1}
 \frac h 2\left[(X^p_{j,k}-r_j)^2+(X^p_{j,k+1}-r_j)^2\right]\right\}^{1/2}.
\]
The primary evaluation uses $m=80$, $h=0.25$ ms and $T=24.84$ s; the same
interval-average target $r_j$ is used at both endpoints of each contribution.
This is the square root of the pooled path/time squared tracking error.
Multiplication by $v_s$ gives m/s, and the
table reports $1000\,{\mathrm{RMSE}}_v$ in mm/s. Terminal tracking error is
included in the control objective but excluded from this time-averaged RMSE.

\subsection{Paired uncertainty, domains and calibration diagnostics}
Let $S$ and $F$ be the total costs of an SVI policy and the FV-DP policy on
the same simulated path. With $\epsilon=0.01$, the contrasts are $D^-=S-(1-\epsilon)F$
and $D^+=S-(1+\epsilon)F$. The margin was specified in the original rollout
protocol before its outcomes. All six method/resolution comparisons below
use the original 512 shared paths. The same conservative normal multiplier
$z=2.2414$ adjusts four one-sided conditions across the two methods at each
resolution. The additional resolution checks are descriptive follow-ups.
Table~\ref{tab:revision-emps-equivalence} reports the paired equivalence
bounds at each rollout resolution. Both SVI policies satisfy the declared
$\pm1\%$ criterion at 20, 40 and 80 substeps, supporting stable relative
policy quality under these tested refinements.

\begin{table}[H]\centering\scriptsize

\begin{tabular}{rlrrrrrrc}
\toprule
Steps & Method & $\overline D^-$ & SE & LB & $\overline D^+$ & SE & UB & Pass\\\midrule
20 & Joint & 183.592 & 0.984 & 181.385 & -92.411 & 0.992 & -90.188 & Yes\\
20 & Split & 105.637 & 0.876 & 103.674 & -170.366 & 0.886 & -168.380 & Yes\\
40 & Joint & 184.669 & 0.955 & 182.527 & -90.696 & 0.963 & -88.537 & Yes\\
40 & Split & 106.449 & 0.856 & 104.532 & -168.915 & 0.865 & -166.975 & Yes\\
80 & Joint & 185.000 & 0.960 & 182.847 & -90.186 & 0.969 & -88.015 & Yes\\
80 & Split & 106.752 & 0.865 & 104.813 & -168.434 & 0.876 & -166.470 & Yes\\
\bottomrule\end{tabular}
\caption{EMPS paired relative mean-cost equivalence at margin $\pm 1\%$; $n=512$, familywise $\alpha=0.05$ for the two comparisons at each resolution. All contrast quantities are multiplied by $10^6$. SE is paired standard error; LB and UB are adjusted one-sided bounds.}
\label{tab:revision-emps-equivalence}
\end{table}
Table~\ref{tab:revision-emps-refinement} gives the paired changes in these
contrasts under refinement. The estimated changes are smaller for the
40--80 refinement than for 20--40, and every displayed interval includes
zero. These intervals do not individually resolve a nonzero contrast change.

\begin{table}[H]\centering\scriptsize

\begin{tabular}{llrrlrr}
\toprule
Steps & Method & $\Delta\overline D^-$ & SE & Interval & $\Delta\overline D^+$ & SE\\\midrule
20--40 & Joint & 1.077 & 1.010 & [-1.187, 3.340] & 1.715 & 1.019\\
20--40 & Split & 0.812 & 0.919 & [-1.247, 2.871] & 1.451 & 0.929\\
40--80 & Joint & 0.331 & 0.802 & [-1.466, 2.128] & 0.510 & 0.810\\
40--80 & Split & 0.303 & 0.775 & [-1.436, 2.041] & 0.482 & 0.784\\
\bottomrule\end{tabular}
\caption{Changes in EMPS paired equivalence contrasts under coupled fine/coarse Brownian increments. Quantities are multiplied by $10^6$; Intervals retain the archived multiplier $z=2.2414$.}
\label{tab:revision-emps-refinement}
\end{table}
Table~\ref{tab:revision-emps-proportional} compares each planning method
with tuned proportional feedback. All three planning policies reduce mean
cost by approximately $15.2$--$15.7\%$, and every displayed paired interval
lies below zero. The comparison supports planning with reference preview in
this working-model simulation.

\begin{table}[H]\centering\scriptsize

\begin{tabular}{lrrrl}
\toprule
Method & Reduction(\%) & Mean difference & SE & Interval\\\midrule
prox & 15.249 & -2.4842 & $0.0034$ & [-2.4918,-2.4766]\\
split & 15.729 & -2.5624 & $0.0033$ & [-2.5697,-2.5551]\\
fv & 15.540 & -2.5316 & $0.0032$ & [-2.5388,-2.5243]\\
\bottomrule\end{tabular}
\caption{DP minus tuned proportional-feedback cost on the original 512 working-model paths. Negative contrasts favor DP. Intervals are descriptive paired simulation intervals using $z=2.2414$. Mean differences, standard errors and interval endpoints are multiplied by $10^3$.}
\label{tab:revision-emps-proportional}
\end{table}
An expanded, predeclared proportional menu uses gains
$\{40, 60, 80, 100, 120, 160, 240, 320\}$ and compensation values
$\{0, 0.5, 1, 1.5\}$ on the original reserved reference segment and tuning
paths. It retains $K=80,c=1$, now an interior gain selection. Repeating the
full 512-path experiment reproduces the original path costs to numerical precision.

EMPS construction uses upper-tie quantization, and rollout uses lower-tie
quantization.
For all three frozen policies, the two rules give identical actions at all
1242 decision times on both 801- and 1601-cell reference grids and at the
initial state zero.

The expanded-menu winner is identical to the original proportional controller,
so the rerun contains four distinct policies. These four controllers have zero observed exits from the
original velocity grid $[-0.25, 0.25]$ m/s; the maximum absolute simulated
velocity is below 0.131 m/s over all sampled integration substeps.
Expanding the construction
domain to $[-4, 4]$ in normalized units at comparable spacing gives the following
common widened-reference comparison. FV-DP exterior zero flux provides
artificial reflection at the numerical truncation boundary.
Table~\ref{tab:revision-emps-domain} compares policies constructed on the
original and expanded numerical domains. Expansion leaves the Joint and
Split policy costs unchanged on the common evaluator and changes the FV-DP
cost by only $4.151\times10^{-7}$. The constructed policies thus show little
sensitivity to this domain expansion at comparable grid spacing.

\begin{table}[H]\centering\scriptsize
\begin{tabular}{lrrrr}\toprule
Method & Narrow cost $\times10^6$ & Wide cost $\times10^6$ & Change $\times10^6$ & Wide gap (\%)\\\midrule
Joint & 15252.5117 & 15252.5117 & 0.0000 & 0.3387\\
Split & 15229.0389 & 15229.0389 & 0.0000 & 0.1842\\
FV-DP & 15222.0363 & 15222.4513 & 0.4151 & 0.1409\\
\bottomrule\end{tabular}
\caption{EMPS domain sensitivity on one common $[-4,4]$, 3201-cell,
81-action FV-DP reference. Costs and changes are multiplied by $10^6$;
changes and relative gaps are calculated before rounding. Narrow and wide
policies use the same reference evaluator. Joint/Split meshes expand
201 to 401 nodes; FV-DP expands 401 to 801 cells, with other settings fixed.}
\label{tab:revision-emps-domain}
\end{table}

The calibration and reserved segments are filtered separately; only the
raw sample at 16 seconds is shared, and the regression drops approximately
100 ms from each segment edge. The full control evaluation reuses the reserved
reference segment. The simulated controller observes ideal velocity, whereas
the real experimental data provide encoder signals processed offline.

\begin{figure}[htbp]\centering
\includegraphics[width=\linewidth]{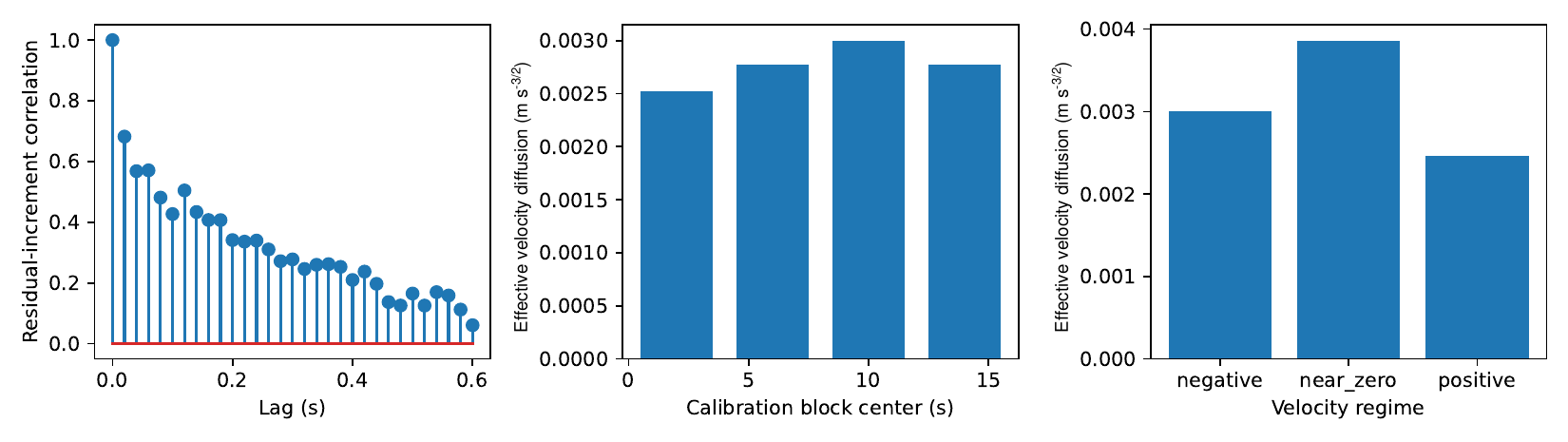}
\caption{Diagnostics of calibrated EMPS residual increments: autocorrelation
of nonoverlapping 20 ms velocity increments; effective diffusion scale in
four calibration-time blocks; and scale across filtered-velocity regimes
(near zero means $|v|\le 0.01$ m/s). These diagnostics describe dependence
and diffusion-scale variation in real experimental data.
Effective velocity-diffusion scales are in
$\mathrm{m}\,\mathrm{s}^{-3/2}$.}
\label{fig:revision-emps-residuals}
\end{figure}

Figure~\ref{fig:revision-emps-residuals} displays residual dependence and
diffusion-scale variation across time blocks and velocity regimes.
Residual diagnostics show correlation beyond a single 20 ms lag and substantial
scale dependence across velocity regimes. These features motivate treating
the constant-noise dynamics as a working model of the real data.
Four separately filtered 4-second fits
and a 200-repeat, 1-second moving-block bootstrap quantify calibration sensitivity.
The bootstrap percentile ranges for mass, viscous
friction, Coulomb friction and offset are respectively
$[94.473, 95.516]$, $[181.466, 215.370]$, $[19.357, 21.796]$, $[-3.664,-2.449]$.
These are dependence-aware calibration sensitivity intervals.
\subsection{Electromechanical positioning system frozen-policy audit and evaluator decomposition}
Forward expectation uses the same fitted held-action FV-DP matrices as the
original backward evaluator. It propagates the decision-time distribution,
accumulates tracking and effort separately, then adds terminal loss.
Probability below $10^{-25}$ is discarded without renormalization; the
resulting conservative total-loss bound is below $1.24\times10^{-19}$.
This is separate from the existing transition compression/Poisson budget,
floating-point error and unbounded spatial error. The maximum observed
mass-conservation residual is of order $10^{-13}$.

Table~\ref{tab:round2-emps-components} separates the evaluator discrepancy
into tracking, effort and terminal contributions. Running tracking loss
accounts for about $95.2\%$ of each discrepancy, with much smaller effort
and terminal contributions. The main evaluator difference therefore lies
in accumulated tracking loss.

\begin{table}[H]\centering\small

\begin{tabular}{lrrrrr}
\toprule
Policy & Tracking & Effort & Terminal & Total & Total(\%)\\\midrule
Joint & 1376.451 & 68.467 & 0.915 & 1445.833 & 10.472\\
Split & 1428.340 & 71.160 & 1.108 & 1500.608 & 10.931\\
FV-DP & 1392.507 & 69.455 & 0.803 & 1462.765 & 10.631\\
\bottomrule\end{tabular}
\caption{Widened FV-DP minus archived 80-step rollout, using identical frozen policies and objective. Additive differences are multiplied by $10^6$; the final column is the total relative discrepancy. About 95.2\% of each discrepancy is running tracking loss.}
\label{tab:round2-emps-components}
\end{table}
Table~\ref{tab:round2-emps-paired} reports the paired equivalence bounds
at 80 and 160 rollout substeps. Both SVI policies retain the required signs
of the adjusted bounds, so the finer frozen-policy evaluation preserves
the declared relative mean-cost equivalence.

\begin{table}[H]\centering\small

\begin{tabular}{rlrrl}
\toprule
Steps & Policy & $D^-$ lower bound & $D^+$ upper bound & Equivalence\\\midrule
80 & Joint & 182.847 & -88.015 & Established\\
80 & Split & 104.813 & -166.470 & Established\\
160 & Joint & 182.058 & -88.762 & Established\\
160 & Split & 103.990 & -166.997 & Established\\
\bottomrule\end{tabular}
\caption{EMPS per-resolution paired $\pm1\%$ equivalence. Bounds are multiplied by $10^6$, with $z=\mathsf\Phi^{-1}(1-0.05/4)=2.2414$ for four one-sided conditions. The 160-step check is a descriptive frozen-policy follow-up.}
\label{tab:round2-emps-paired}
\end{table}
Table~\ref{tab:round2-emps-first} compares first-interval moments and
tracking losses under the common initial action. FV-DP refinement from
801 to 3201 cells reduces endpoint variance substantially, but the finest
value remains about 32 times the rollout value. Because all policies use
the same initial action, this difference arises before their feedback
decisions diverge.

\begin{table}[H]\centering\small

\begin{tabular}{lrrr}
\toprule
Evaluator & Endpoint mean & Variance & Tracking loss\\\midrule
FV-DP (801 cells) & 0.2677 & 1282.461 & 165.228\\
FV-DP (1601 cells) & 0.2678 & 641.753 & 158.690\\
FV-DP (3201 cells) & 0.2678 & 321.007 & 155.417\\
Rollout80 & 0.2676 & 10.000 & 152.224\\
Rollout160 & 0.2677 & 10.003 & 152.194\\
\bottomrule\end{tabular}
\caption{The first EMPS interval isolates a common held action: every frozen controller selects $a=15.4215$ from $x_0=0$, and the interval target is $0.1752$. Endpoint variance and integrated tracking loss are multiplied by $10^6$. Rollout variance is the empirical population moment from 512 samples. FV-DP overdispersion is visible before policy feedback can differ.}
\label{tab:round2-emps-first}
\end{table}
Table~\ref{tab:round2-emps-intervals} localizes tracking-cost differences
to the selected decision intervals. FV-DP tracking contributions exceed
the rollout values in every displayed interval. The initial discrepancy
is identical across policies under their common action, while the later
probes show policy-dependent differences.

The friction-cusp length is $\sigma^2/(2\kappa)=1.4323\times10^{-4}$.
To examine variance generation away from the cusp, let $b_{\mathrm{loc}}$ be a
constant interior drift on a uniform grid of spacing $\Delta$, and let
$q_+$ and $q_-$ be the fitted jump rates to the right and left adjacent
cells. The fitted rates give
\[
\Delta^2(q_++q_-)=b_{\mathrm{loc}}\Delta\coth(b_{\mathrm{loc}}\Delta/\sigma^2),
\]
with the continuous value $\sigma^2$ recovered as $b_{\mathrm{loc}}\Delta/\sigma^2\to0$.
This follows directly from the two Bernoulli-function rates; for large
dimensionless drift ratio $|b_{\mathrm{loc}}|\Delta/\sigma^2$, the variance
rate approaches $|b_{\mathrm{loc}}|\Delta$.
In the actual generator at $a=1.4687$ and the node nearest $x=0.337$,
the variance-rate ratios to $\sigma^2$ are 9.683, 4.886 and 2.484 for
801, 1601 and 3201 cells on $[-2,2]$. The zero-action cusp shows a
different underresolved effect: the central jump variance is strongly
suppressed. The focused ladder was fixed before its new outcomes and
retains every point.

\begin{table}[H]\centering\small

\begin{tabular}{rrrlrrr}
\toprule
$j$ & Time(s) & Target & Policy & FV-DP tracking & Rollout tracking & Difference\\\midrule
0 & 0.00 & +0.1752 & Joint & 158.692 & 152.224 & 6.468\\
0 & 0.00 & +0.1752 & Split & 158.692 & 152.224 & 6.468\\
0 & 0.00 & +0.1752 & FV-DP & 158.692 & 152.224 & 6.468\\
25 & 0.50 & +0.4987 & Joint & 38.888 & 33.523 & 5.365\\
25 & 0.50 & +0.4987 & Split & 38.335 & 32.026 & 6.309\\
25 & 0.50 & +0.4987 & FV-DP & 39.033 & 33.236 & 5.797\\
600 & 12.00 & -0.0350 & Joint & 27.050 & 25.829 & 1.221\\
600 & 12.00 & -0.0350 & Split & 21.380 & 18.133 & 3.248\\
600 & 12.00 & -0.0350 & FV-DP & 25.200 & 23.794 & 1.406\\
\bottomrule\end{tabular}
\caption{Descriptive interval localization: initial departure, a target ramp and a near-zero regime. Tracking contributions are multiplied by $10^6$; FV-DP uses the widened 3201-cell reference and rollout uses 80 substeps.}
\label{tab:round2-emps-intervals}
\end{table}

\end{document}